\documentclass{article}

\usepackage{microtype}
\usepackage{graphicx}
\usepackage{subcaption}
\usepackage{booktabs}
\usepackage{hyperref}

\let\FPaddcontentsline\addcontentsline
\usepackage[preprint]{icml2027}

\usepackage{amsmath}
\usepackage{amssymb}
\usepackage{mathtools}
\usepackage{amsthm}
\usepackage{multirow,makecell,array,tabularx}
\usepackage{enumitem}
\usepackage{titletoc}
\usepackage[capitalize,noabbrev]{cleveref}

\newcommand{\Hz}{H_0}
\newcommand{\Ho}{H_1}
\newcommand{\He}{H_\eta}
\newcommand{\hHz}{\hat H_0}
\newcommand{\hHo}{\hat H_1}
\newcommand{\hHe}{\hat H_\eta}
\newcommand{\cfg}[1]{\{#1\}}
\DeclareRobustCommand{\Dev}{\textsf{Dev}}
\DeclareRobustCommand{\DevExtrap}{\mbox{\textsf{Dev-Extrap}}}
\DeclareRobustCommand{\DevMulti}{\mbox{\textsf{Dev-Multi}}}
\DeclareRobustCommand{\TestID}{\mbox{\textsf{Test-ID}}}
\DeclareRobustCommand{\TestFam}{\mbox{\textsf{Test-NewFamily}}}
\DeclareRobustCommand{\TestCoup}{\mbox{\textsf{Test-NewCoupling}}}

\DeclareRobustCommand{\armA}{\textsc{Joint+Learned}}
\DeclareRobustCommand{\armB}{\textsc{Joint+Law}}
\DeclareRobustCommand{\armC}{\textsc{Probe+Learned}}
\DeclareRobustCommand{\armD}{\textsc{Probe+Law}}
\DeclareRobustCommand{\armDs}{\textsc{Probe+Law} (same fields)}
\DeclareRobustCommand{\armBp}{\textsc{Continued}}
\DeclareRobustCommand{\NewSingle}{\mbox{\textsf{New-Single}}}
\DeclareRobustCommand{\NewMulti}{\mbox{\textsf{New-Multi}}}
\newcommand{\TDS}{\ensuremath{\mathrm{TDS}}}
\newcommand{\ADE}{\ensuremath{\mathrm{ADE}}}
\newcommand{\Cpred}{C_{\mathrm{pred}}}
\newcommand{\Cphys}{C_{\mathrm{phys}}}
\newcommand{\sig}{$^{*}$}
\newcommand{\na}{--}
\newcommand{\four}[4]{#1\,/\,#2\,/\,#3\,/\,#4}

\newcommand{\codeurl}{\url{https://github.com/2GyounnnG/fieldprobe}}

\newcommand{\answerYes}[1][]{\textcolor{blue}{[Yes] #1}}

\newcommand{\answerNA}[1][]{\textcolor{gray}{[NA] #1}}
\newcommand{\tdsOjA}{\ensuremath{0.028}}

\newcommand{\xtOjA}{\ensuremath{0.962}}

\newcommand{\peOjA}{\ensuremath{0.249}}

\newcommand{\utdsOjA}{\ensuremath{0.012}}

\newcommand{\tdsOjE}{\ensuremath{0.028}}

\newcommand{\xtOjE}{\ensuremath{0.945}}

\newcommand{\peOjE}{\ensuremath{0.253}}

\newcommand{\utdsOjE}{\ensuremath{-0.032}}

\newcommand{\tdsOjBf}{\ensuremath{0.773}}

\newcommand{\xtOjBf}{\ensuremath{0.093}}

\newcommand{\peOjBf}{\ensuremath{0.065}}
\newcommand{\tdsSeedsOjBf}{\ensuremath{0.776/0.774/0.770}}
\newcommand{\utdsOjBf}{\ensuremath{0.620}}

\newcommand{\tdsOjBr}{\ensuremath{0.658}}

\newcommand{\xtOjBr}{\ensuremath{0.090}}

\newcommand{\peOjBr}{\ensuremath{0.084}}

\newcommand{\tdsOjBs}{\ensuremath{0.506}}

\newcommand{\xtOjBs}{\ensuremath{0.087}}

\newcommand{\peOjBs}{\ensuremath{0.130}}

\newcommand{\tdsOjBt}{\ensuremath{0.788}}

\newcommand{\xtOjBt}{\ensuremath{0.093}}

\newcommand{\peOjBt}{\ensuremath{0.064}}

\newcommand{\utdsOjBt}{\ensuremath{0.651}}

\newcommand{\dOjBfA}{\ensuremath{0.745}}

\newcommand{\dOjBfAci}{\ensuremath{[0.714,0.775]}}

\newcommand{\udOjBfA}{\ensuremath{0.608}}
\newcommand{\udOjBfAci}{\ensuremath{[0.448,0.732]}}
\newcommand{\dOjBfE}{\ensuremath{0.746}}

\newcommand{\dOjBfEci}{\ensuremath{[0.714,0.776]}}

\newcommand{\udOjBfE}{\ensuremath{0.652}}
\newcommand{\udOjBfEci}{\ensuremath{[0.471,0.816]}}
\newcommand{\dOjEA}{\ensuremath{0.000}}

\newcommand{\dOjEAci}{\ensuremath{[-0.010,0.010]}}

\newcommand{\udOjEA}{\ensuremath{-0.044}}
\newcommand{\udOjEAci}{\ensuremath{[-0.124,0.003]}}
\newcommand{\dOjBrBs}{\ensuremath{0.152}}

\newcommand{\dOjBrBsci}{\ensuremath{[0.073,0.240]}}
\newcommand{\dpeOjBrBs}{\ensuremath{-0.046}}
\newcommand{\dpeOjBrBsci}{\ensuremath{[-0.061,-0.033]}}

\newcommand{\dOjBtBf}{\ensuremath{0.014}}

\newcommand{\dOjBtBfci}{\ensuremath{[0.001,0.028]}}

\newcommand{\udOjBtBf}{\ensuremath{0.031}}
\newcommand{\udOjBtBfci}{\ensuremath{[0.004,0.075]}}
\newcommand{\tdsCjA}{\ensuremath{-0.054}}

\newcommand{\xtCjA}{\ensuremath{1.808}}

\newcommand{\peCjA}{\ensuremath{0.294}}

\newcommand{\utdsCjA}{\ensuremath{-0.250}}

\newcommand{\tdsCjE}{\ensuremath{-0.053}}

\newcommand{\xtCjE}{\ensuremath{1.145}}

\newcommand{\peCjE}{\ensuremath{0.290}}

\newcommand{\utdsCjE}{\ensuremath{-0.189}}

\newcommand{\tdsCjBf}{\ensuremath{0.268}}

\newcommand{\xtCjBf}{\ensuremath{0.458}}

\newcommand{\peCjBf}{\ensuremath{0.227}}
\newcommand{\tdsSeedsCjBf}{\ensuremath{0.266/0.304/0.233}}
\newcommand{\utdsCjBf}{\ensuremath{0.048}}

\newcommand{\tdsCjBr}{\ensuremath{0.217}}

\newcommand{\xtCjBr}{\ensuremath{0.492}}

\newcommand{\peCjBr}{\ensuremath{0.235}}

\newcommand{\tdsCjBs}{\ensuremath{0.184}}

\newcommand{\xtCjBs}{\ensuremath{0.465}}

\newcommand{\peCjBs}{\ensuremath{0.253}}

\newcommand{\tdsCjBt}{\ensuremath{0.271}}

\newcommand{\xtCjBt}{\ensuremath{0.457}}

\newcommand{\peCjBt}{\ensuremath{0.227}}

\newcommand{\utdsCjBt}{\ensuremath{0.050}}

\newcommand{\dCjBfA}{\ensuremath{0.321}}

\newcommand{\dCjBfAci}{\ensuremath{[0.295,0.351]}}

\newcommand{\udCjBfA}{\ensuremath{0.298}}
\newcommand{\udCjBfAci}{\ensuremath{[0.172,0.407]}}
\newcommand{\dCjBfE}{\ensuremath{0.320}}

\newcommand{\dCjBfEci}{\ensuremath{[0.293,0.350]}}

\newcommand{\udCjBfE}{\ensuremath{0.237}}
\newcommand{\udCjBfEci}{\ensuremath{[0.146,0.313]}}
\newcommand{\dCjEA}{\ensuremath{0.001}}

\newcommand{\dCjEAci}{\ensuremath{[-0.027,0.033]}}

\newcommand{\udCjEA}{\ensuremath{0.061}}
\newcommand{\udCjEAci}{\ensuremath{[-0.021,0.162]}}
\newcommand{\dCjBrBs}{\ensuremath{0.034}}

\newcommand{\dCjBrBsci}{\ensuremath{[-0.005,0.078]}}
\newcommand{\dpeCjBrBs}{\ensuremath{-0.018}}
\newcommand{\dpeCjBrBsci}{\ensuremath{[-0.025,-0.012]}}

\newcommand{\dCjBtBf}{\ensuremath{0.004}}

\newcommand{\dCjBtBfci}{\ensuremath{[-0.001,0.008]}}

\newcommand{\udCjBtBf}{\ensuremath{0.002}}
\newcommand{\udCjBtBfci}{\ensuremath{[-0.002,0.006]}}
\newcommand{\tdsCV}{\ensuremath{0.035}}
\newcommand{\peCV}{\ensuremath{0.238}}
\newcommand{\etaextValid}{74}
\newcommand{\etaextKept}{30}
\newcommand{\etaextRedrawn}{44}
\newcommand{\etaextDropped}{46}
\newcommand{\cjnote}{}

\makeatletter\@secpenalty=0\makeatother
\graphicspath{{figures/}}

\icmltitlerunning{FieldProbe: Evidence-Grounded Composition of Hidden Force Fields}

\hypersetup{
  pdftitle={FieldProbe: Evidence-Grounded Composition of Hidden Force Fields in World Models},
  pdfauthor={Ruiqi Wang, Jingtong Hu},
  pdfsubject={}}
\renewcommand{\today}{January 2027}

\begin{document}

\twocolumn[
  \icmltitle{FieldProbe: Evidence-Grounded Composition of\\ Hidden Force Fields in World Models}

  \begin{icmlauthorlist}
    \icmlauthor{Ruiqi Wang}{ucsd}
    \icmlauthor{Jingtong Hu}{ucr}
  \end{icmlauthorlist}

  \icmlaffiliation{ucsd}{Department of Physics, University of California San Diego, La Jolla, CA, USA}
  \icmlaffiliation{ucr}{Department of Mathematics, University of California, Riverside, Riverside, CA, USA}

  \icmlcorrespondingauthor{Ruiqi Wang}{ruiqirichw@gmail.com}

  \icmlkeywords{world models, physical reasoning, compositional generalization, field inference, pre-registration}

  \vskip 0.3in
]

\printAffiliationsAndNotice{}

\begin{abstract}
World models that see only moving objects must read invisible fields from the motion of other objects, then combine what they read to predict an object whose coupling, the strength of its response, differs. Probe objects of two known couplings reveal two
acceleration maps, and query objects need a combination of both. We ask which step a prediction loss can teach, in a synthetic setting where an integrator can check the maps. In the training schemes we tested, it taught
combining, once the coupling could multiply the maps, but not physically valid reading. FieldProbe trains its reader
only on the probes' measurements, composes the two maps by the known physical law, and passes the result to a world model on
frozen V-JEPA 2.1 features. In a pre-registered evaluation on 805 new groups, all four primary tests passed. Outside the
training range of couplings, the law scored 0.42 higher in twin difference score (TDS; 1 for an exact change in motion,
0 for none) than a predictor given both maps and the coupling as input channels. With six probes per coupling, the
reader beat a spline by 0.37 TDS on new fields from the training families. Further training on the prediction loss alone
raised the integrator's error on the maps from 0.03 to 4.38 (0.42 after calibration), against 0.24 with no field. Post
hoc, at a tenth of the learning rate, the predictor scored the same with and without the reader's own loss, but the maps
closed 0.36 of the gap between no field and the true field without it and 0.74 with it (exploratory). Learned weights on
the maps, also post hoc, recovered the law up to a common scale and matched its scores. In development experiments, the
same reader and law raised TDS in two object-centric models: from 0.03 to 0.77 in ObjectJEPA and from $-0.05$ to 0.27 in
C-JEPA.
\end{abstract}

\section{Introduction}
\label{sec:intro}

\begin{figure*}[t]
\centering
\includegraphics[width=0.92\textwidth]{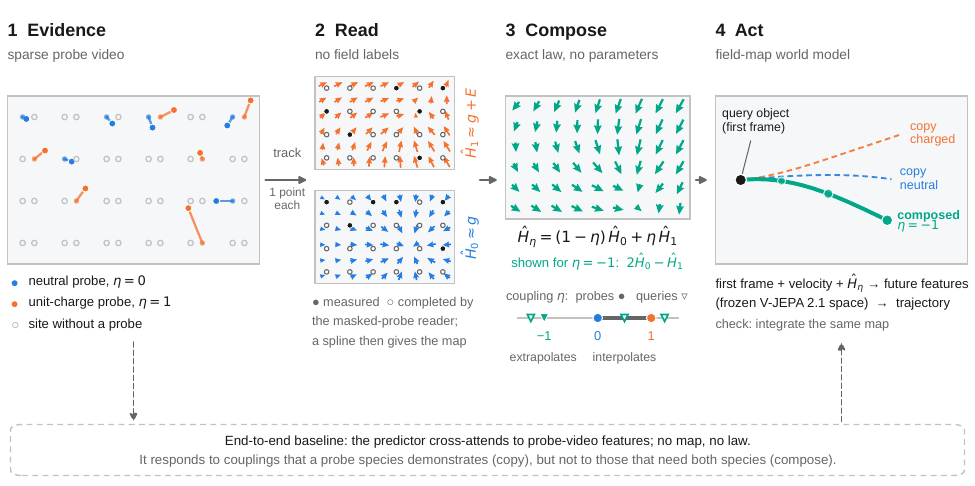}
\caption{\textbf{Read, compose, act.} (1) A probe video shows neutral and unit-charge probes (two probe species)
released from rest in hidden fields; a tracker gives one point measurement per probe. (2) A masked-probe reader, trained
without field labels, completes the unobserved lattice sites, and a spline turns each species' lattice into an
acceleration map. (3) The law composes the two maps for the query's coupling, here $\eta=-1$, which no probe
demonstrates. (4) A predictor forecasts the query's future features from its first frame, its initial velocity and the
composed map. An independent integrator can check the motion that the map implies. Schematic drawn from one example
world, not an experimental result.}
\label{fig:pipeline}
\end{figure*}

Video generators and world models learn to continue what they see, but many motions have causes that cannot be seen.
Gravity, electric and magnetic fields, wind and currents act without contact, and different objects respond to the same
cause differently: a charged and a neutral object at the same place can accelerate in opposite directions. To predict
such motion, a model has to read the invisible cause from the motion of other objects and transfer it to an object that
responds to it in a way nothing in the scene has shown.

In physics, fields are measured with probes, test masses and test charges whose motion reveals the field. We give a
world model the same evidence: a probe video in which a few probe objects move through the scene, before it predicts a
new object, the query. Let the acceleration at position $x$ be $a=g(x)+\eta E(x)$, where the field $g$ acts on every
object and the field $E$ in proportion to the object's coupling $\eta$. The $k$-th probe, with coupling $\eta_k$, then reveals only $g+\eta_kE$. A neutral
probe shows $g$ and a unit-charge probe $g+E$; we call these two kinds of probes the probe species. An object with
$\eta=-1$ accelerates as $2g-(g+E)$, a motion neither species shows, so copying a probe gives the wrong acceleration.

We ask which parts of this task a prediction loss teaches. In the training schemes we tested, it did not teach physically valid reading. Whether it taught combining depended on how the coupling entered the network.

FieldProbe separates the three jobs (\cref{fig:pipeline}). \emph{Reading}: a masked-probe reader, trained only to
predict hidden probes' measurements from visible ones, turns tracked probes into two acceleration maps without field
labels and without ever seeing a query. \emph{Composing}: the parameter-free coupling law combines the two maps for each
object. \emph{Acting}: a field-map predictor on frozen V-JEPA~2.1 features \citep{arxiv260314482} forecasts the query's
future features from its first frame, its initial velocity and the composed map. Because the interface is a map in
physical units, an independent integrator can test whether it moves objects correctly. In this controlled setting the
integrator is far more accurate than any learned predictor: given the true map, its average displacement error (ADE) is 0.008, against 0.16 for the predictor on our development set, in units in which the frame measures $3\times2$. We use it as the physical referee.

The setting is simple on purpose: two-dimensional scenes, static fields, and a linear law that is known. In natural video
one cannot check whether a field that a model has read is the true one. Here one can, and a failure cannot be blamed on
camera motion, three-dimensional geometry or an unknown law. We do not claim that the numbers carry over to natural video.

We tested the main claims in an evaluation whose protocol, code and checkpoints were frozen before its 805 groups of matched scenes were generated (\cref{sec:confirm}). All four primary tests passed; other numbers from this evaluation are secondary or
descriptive. Experiments that we added afterwards, on the same test sets and on two newly generated sets, are marked
\emph{post hoc} wherever they appear.

\paragraph{Contributions.}
\begin{enumerate}[leftmargin=*,itemsep=1pt,topsep=2pt]
  \item \textbf{Prediction supervision alone did not recover physically valid fields.} When reader and predictor are trained jointly, there is no field response on the confirmatory data: the prediction does not change with the field, with or without the law. Continuing FieldProbe's reader on the prediction
  loss alone raises the integrator's error on its maps from 0.033 to 4.38, against 0.243 with no field (pre-registered);
  after an affine correction of the maps it is still 0.420. At a tenth of the learning rate the predictor scores the same whether or
  not the reader keeps its own probe loss, but the maps' physical closure (0 for no field, 1 for the true map; \cref{sec:setting}) is 0.356 without that loss and 0.744 with it (post hoc, exploratory). Also post hoc, predictors given the tracked measurements instead of maps reach a twin difference score (TDS; 0 for no response, 1 for an exact one; \cref{sec:setting}) of 0.16--0.23, against 0.52 for FieldProbe. Maps from readers trained through our fixed predictor steer it but are no better than no
  field under the integrator (\cref{sec:confirm,sec:physics}).
  \item \textbf{How the coupling enters decides whether composition is learned and extrapolates.} At $\eta=\pm1.5$ the law scores 0.42 TDS above a predictor that receives both maps and the coupling as input channels (pre-registered). At $-0.5$, inside the training range, the gap is 0.47. Post hoc, letting the coupling scale and shift the network's features narrows the gap to 0.02 at the training
  couplings and 0.09 at $\pm1.5$, and one learned weight per map recovers the law's coefficients up to a common scale
  and matches its scores. An
  object-centric transformer shows the same pattern (\cref{sec:confirm,sec:transfer}).
  \item \textbf{A measurable interface between evidence and prediction.} A reader trained only on probe measurements
  beats a spline by 0.37 TDS with six probes per species on new fields of the kinds it was trained on, but not on unseen kinds (0.062 against 0.087). Our test scenes and measures separate a map that steers a predictor from a map that is physically valid (\cref{sec:setting}). The same read field and law condition two object-centric world
  models without retraining the reader (\cref{sec:transfer}).
\end{enumerate}

\section{Problem setting}
\label{sec:setting}

\paragraph{World and law.}
Objects move in a two-dimensional scene under two static external fields: $g$ acts on every object and $E$ in proportion
to a scalar coupling $\eta$ carried by the object,
\begin{equation}
  \ddot{x} = g(x) + \eta\,E(x).
  \label{eq:world}
\end{equation}
Neither field is rendered, objects exert no forces on one another, and $\eta$ may be positive, zero or negative. A neutral
probe ($\eta=0$) samples $\Hz=g$ and a unit-charge probe ($\eta=1$) samples $\Ho=g+E$; probes that share a coupling form a
probe species. For any coupling, exactly and pointwise,
\begin{equation}
  \He \;=\; g+\eta E \;=\; (1-\eta)\,\Hz + \eta\,\Ho .
  \label{eq:compose}
\end{equation}
The law has no free parameters; it interpolates the two probe readings for $\eta\in[0,1]$ and extrapolates them
otherwise.

\paragraph{Task and couplings.}
Given a probe video of the query scene, the first frame of a query clip, and each query object's initial velocity and
coupling, the task is to predict the query's future. A coupling is \emph{copyable} if a probe species carries it ($\eta\in\{0,1\}$) and
\emph{requires combination} otherwise. Training couplings are $\eta\in\{-1,0,0.5,1\}$. Development uses the untrained
couplings $\pm1.25$. The confirmatory evaluation uses $\pm1.5$ and $-0.5$, which lies inside the training range; none of
these three was simulated for evaluation during development (\cref{app:impl}).

\paragraph{Twin groups and the twin difference score.}
A \emph{field twin} contains the same object, initial state and coupling under two different non-zero fields and under
the zero field; a \emph{coupling twin} changes only one object's coupling in an otherwise identical scene. A frozen position head, fitted to simulated positions, reads trajectories from the predicted features. ADE is the mean distance between predicted and true positions. For the two members of twin $j$ that are compared (in a field twin, the two with a non-zero field), let $\Delta_{j,t}$ be the true and $\hat\Delta_{j,t}$ the predicted difference of their positions at frame $t$. The twin
difference score is
\begin{equation}
  \TDS = 1-\frac{\sum_j \operatorname{mean}_t\lVert\hat\Delta_{j,t}-\Delta_{j,t}\rVert}{\sum_j\operatorname{mean}_t\lVert\Delta_{j,t}\rVert}.
  \label{eq:tds}
\end{equation}
An exact response scores 1 and no response 0; a negative score means that the predicted change is farther from the
true change than no change at all.

\paragraph{Fields, probes and evaluation sets.}
The fields $g$ and $E$ are drawn independently from four training families: point sources, smooth random, uniform and shear fields; smooth and shear fields can be non-conservative. A probe video ($720\times480$ pixels, 49 frames) holds a
$6\times4$ lattice of neutral and of unit-charge probes released from rest; sparse videos render 12, 6 or 2 probes per
species. The development set \Dev{} has 120 single-object field-twin groups, \DevExtrap{} repeats them at $\eta=\pm1.25$, and \DevMulti{} has 120 coupling twins with two to four objects. The confirmatory test sets were generated after the
protocol was frozen, from fields never simulated during development. \TestID{} has new fields from the training families:
300 single-object field twins and 100 multi-object coupling twins. \TestFam{} has 180 field twins from three unseen
families, and \TestCoup{} has 225 field twins at $\eta=-1.5$, $-0.5$ and $+1.5$ (\cref{tab:sets}).
Two further sets were generated after the confirmatory evaluation for the post hoc experiments, with the settings of
\Dev{} and \DevMulti{} and new random seeds: \NewSingle{} (120 single-object field twins) and \NewMulti{} (120 coupling
twins).

\paragraph{Two closures.}
A map supplied by a reader can be judged inside the predictor or under physics. \emph{Closure inside the predictor} is
$\Cpred=(\ADE_{\text{masked}}-\ADE_{\text{map}})/(\ADE_{\text{masked}}-\ADE_{\text{true map}})$, where ``masked'' gives the same predictor no field. It is the share of the error gap between no field and the true map that the tested map recovers.
\emph{Physical closure} $\Cphys$ is the same ratio computed with an independent numerical integrator on the same
$24\times24$ grid instead of the predictor. A negative value means that the map does worse than no field at all. The two
closures can disagree (\cref{sec:physics}).

\paragraph{Reading errors and the design factor.}
\label{sec:design}
Composition amplifies reading errors. If the two read maps have independent errors of equal size, the error variance of the
composed map is proportional to $V(\eta)=2\big[(1-\eta)^2+\eta^2\big]$. Least squares on equal numbers of neutral and
unit-charge probes has the same factor \citep{pukelsheim1993optimal}. We call $V$ the \emph{design factor}; it is 5 at
$\eta=-0.5$ and $+1.5$ and 17 at $-1.5$ (\cref{app:design}).

\section{FieldProbe: read, compose, act}
\label{sec:method}

\paragraph{Reading.}
A hand-built colour tracker follows each probe; the probes are coloured discs, and a general point tracker is tested
in \cref{app:posthoc}. A least-squares fit over a probe's first 12 frames gives one point measurement: the release
position and the launch acceleration. With all 24 probes per species, a thin-plate spline through each species' measurements
gives accurate maps; with sparse probes it does not. The masked-probe reader is a transformer with 2.75M parameters in the spirit of attentive neural processes \citep{kim2019attentive}. Each visible probe becomes a token built from its position, measured acceleration and species. To read the field at a position, a query token built from that position and a species attends to the encoded probes. The reader is trained only on probe measurements, simulated for 64,000 training
fields with the same launch fit. At every step a random subset of each field's probes is hidden, so that 1 to 24 per species remain, and noise matched to the tracker is added. The reader predicts the measurements of all probes (the \emph{probe loss}). It never sees a field value or a query object. At test time it completes the missing sites of both lattices, and the same spline turns
each lattice into an acceleration map on a $24\times24$ grid; we write $\hHz$ and $\hHo$ for the two read maps. Two
safeguards were selected during development (\cref{app:impl}). A \emph{gate} chooses, per field and species, among the reader, a linear Gaussian prior and the spline: it takes the one that best predicts the visible probes from one another. \emph{Affine augmentation} adds random affine fields to the training measurements.

\paragraph{Composing.}
The two maps are composed by \cref{eq:compose} in physical units for each object, $\hHe=(1-\eta)\hHz+\eta\hHo$, and each component $a$ of the result is then compressed to $\operatorname{sign}(a)\log(1+|a|/f_0)$, with $f_0=0.0395$ the median field amplitude of the training split.

\paragraph{Acting.}
A frozen V-JEPA~2.1 ViT-L encoder \citep{arxiv260314482} maps a clip to a grid of features. The field-map predictor is a
convolutional residual network of about 10.6M parameters. It receives the features of the query's first frame and a
condition on the same grid, which carries each object's initial velocity at its cell and each object's composed map.
Both are projected linearly and added once at the input, and the network predicts the future features in one pass. The
map is the predictor's only input that depends on the coupling. The predictor is trained on 4,000 simulated twin groups
with true maps by feature regression, a twin-difference loss and an auxiliary position loss. Masking the field on some
examples gives a no-field reference within the same network. We use the exponential moving average of the weights
after 20k updates.

\paragraph{Controls.}
The controls change one component at a time. Two choices give four arms (\cref{tab:twobytwo}). The reader is trained on
the probes' own measurements (\textsc{Probe}) or only through the predictor's losses (\textsc{Joint}). The maps are
composed by the law (\textsc{Law}), or the predictor receives $\hHz$, $\hHo$ and $\eta$ as input channels and must
learn the combination (\textsc{Learned}). \armD{} is FieldProbe. \armC{} is the control for the law: it receives the same maps and the same coupling. In \armA{} and \armB{} a reader and a predictor are trained together from scratch for 20k updates; nothing in
their objective ties the maps to the field. \armDs{} retrains FieldProbe's reader on exactly the 4,929 fields that the
joint arms see. \armBp{} starts from the trained reader and predictor of \armD{} and continues both for 5,000 updates
with the predictor's losses alone, at a constant learning rate of $3\times10^{-4}$ and without the gate. The
\emph{end-to-end} baseline replaces the map by cross-attention from the predictor to frozen V-JEPA~2.1 features of the
probe video; it has no tracker and none of the reader's training fields. The classical readers are the spline, a
Gaussian process and a linear Gaussian prior fitted to training fields.

\section{Pre-registered evaluation}
\label{sec:confirm}

The reader, the safeguards and the comparisons were chosen on development data (\cref{app:dev}). To test the main claims
on data that played no part in those choices, we wrote a protocol. It fixes the hypotheses, the methods, four primary tests with their decision rules, the secondary analyses, and the sizes, settings and random seeds of the test data. We froze it, the code and every checkpoint before any of these data were generated (\cref{app:confirm}). The code, an English translation of the protocol and the result files behind the
tables are at \codeurl.

\begin{figure*}[t]
\centering
\includegraphics[width=0.94\textwidth]{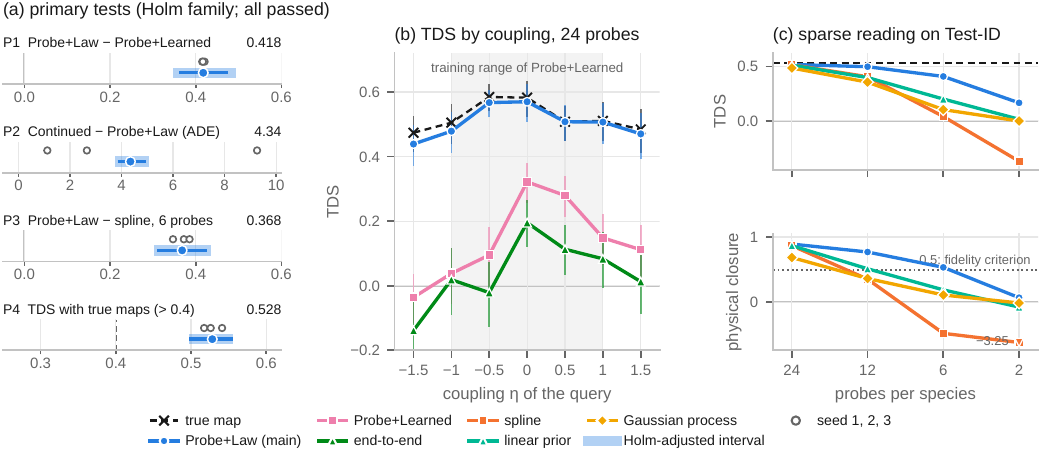}
\caption{\textbf{Confirmatory results} (805 new groups). \textbf{(a)} The four primary tests. P1 and P3 are TDS
differences, P2 is a difference in the integrator's ADE (\textsc{Continued}: \armD{} trained further on the prediction
loss alone), and P4 is a TDS with a threshold of 0.4 (dashed). Dot: estimate; line: 95\% bootstrap interval over fields; band: the same after Holm's correction for four tests; circles: the three same-seed estimates. \textbf{(b)} TDS by the query's coupling with 24
probes per species (75 groups each; bars: 95\% intervals; shaded: \armC{}'s training couplings). \textbf{(c)} Sparse
reading on the 300 single-object groups of \TestID{}: TDS (top; dashed: true maps) and physical closure (bottom; dotted:
the physical-fidelity threshold 0.5) against probes per species; the off-scale value is printed.}
\label{fig:confirm}
\end{figure*}

\begin{table*}[t]
\centering\footnotesize\setlength{\tabcolsep}{4.5pt}
\caption{\textbf{Confirmatory results by arm.} TDS unless marked, by probes per species or by the query's coupling.
\TestID{}: the 300 single-object field twins; \TestCoup{}: 75 groups per coupling; \TestFam{}: 180 groups. Physical closure
$\Cphys$ uses the independent integrator and not the predictor. $\dagger$: \armC{} uses \armD{}'s maps. $\ddagger$:
evaluated post hoc, with 24 probes per species only. --: not evaluated. Seed averages; 95\% intervals are in
\cref{app:confirm}.}
\label{tab:confirm}
\begin{tabular}{lccc@{\hskip 10pt}cc@{\hskip 10pt}ccc@{\hskip 10pt}cc}
\toprule
 & \multicolumn{3}{c}{\TestID{}} & \multicolumn{2}{c}{\TestID{}} & \multicolumn{3}{c}{\TestCoup{}} & \multicolumn{2}{c}{\TestFam{}} \\
 & \multicolumn{3}{c}{TDS} & \multicolumn{2}{c}{$\Cphys$} & \multicolumn{3}{c}{TDS, 24 probes} & \multicolumn{2}{c}{TDS} \\
\cmidrule(lr){2-4}\cmidrule(lr){5-6}\cmidrule(lr){7-9}\cmidrule(lr){10-11}
method & 24 & 6 & 2 & 24 & 6 & $-1.5$ & $-0.5$ & $+1.5$ & 24 & 6 \\
\midrule
true map & 0.528 & 0.528 & 0.528 & -- & -- & 0.474 & 0.585 & 0.484 & 0.498 & 0.498 \\
\midrule
\armD{} (main) & 0.517 & 0.407 & 0.165 & 0.893 & 0.535 & 0.439 & 0.567 & 0.470 & 0.449 & 0.062 \\
\armDs{} & 0.514 & 0.396 & 0.156 & 0.887 & 0.497 & 0.439 & 0.566 & 0.473 & 0.451 & 0.027 \\
\armC{} & 0.199 & 0.195 & 0.117 & $\dagger$ & $\dagger$ & $-$0.036 & 0.095 & 0.112 & 0.235 & 0.034 \\
\armA{} & $-$0.001 & $-$0.001 & $-$0.002 & $-$141.7 & $-$92.4 & 0.000 & 0.002 & $-$0.002 & $-$0.001 & $-$0.002 \\
\armB{}$^\ddagger$ & $-$0.001 & -- & -- & -- & -- & $-$0.001 & 0.000 & $-$0.001 & -- & -- \\
\midrule
spline & 0.514 & 0.039 & $-$0.372 & 0.868 & $-$0.479 & 0.439 & 0.567 & 0.472 & 0.447 & 0.087 \\
linear prior & 0.511 & 0.200 & 0.014 & 0.868 & 0.189 & 0.439 & 0.568 & 0.470 & 0.450 & $-$0.040 \\
Gaussian process & 0.485 & 0.103 & $-$0.002 & 0.686 & 0.110 & 0.349 & 0.511 & 0.448 & 0.456 & 0.076 \\
end-to-end & 0.105 & $-$0.056 & $-$0.041 & -- & -- & $-$0.139 & $-$0.021 & 0.013 & 0.003 & $-$0.135 \\
\bottomrule
\end{tabular}

\end{table*}

\paragraph{Protocol.}
\label{sec:confirm-protocol}
The protocol states four hypotheses, H1--H4 (not the maps $\Hz$ and $\Ho$), each with one primary test (P1--P4;
\cref{tab:primary}).
H1: given the same two read maps, the law outperforms a predictor that learns the combination, at couplings outside the
training range. H2: with the law fixed, a reader trained on the probes' own measurements gives physically valid maps,
and a reader trained only through the prediction loss does not. H3: with sparse probes, a learned prior keeps control
that interpolation loses. H4: given true maps, the predictor reproduces the motion difference between field twins.
\armD{} uses the reader with both safeguards, the law and the 20k-update predictor; reader seed $s$ is paired with predictor seed $s$, for $s=1,2,3$. TDS terms are averaged over seeds per group. The 10,000 bootstrap resamples draw fields, not groups, so that groups built on the same parent field stay together. The four tests are corrected together by Holm's method \citep{holm1979} at level 0.05. A test passes if its adjusted interval lies above the null value (0 for P1--P3, 0.4 for P4) and, for P1--P3, at least two of the three same-seed differences have the predicted sign.
P2 was written for \armB{}, with a rule fixed in advance: if at least two of \armB{}'s seeds scored below 0.2 TDS on
\Dev{}, P2 would use \armBp{}. All three did (at most 0.0011 in magnitude). The coupling $-0.5$ lies inside the training
range and belongs to the secondary analyses, which are not corrected for multiplicity. Deviations from the protocol
changed no hypothesis, method or decision rule (\cref{app:confirm}). Results marked \emph{post hoc} come from
experiments added after this evaluation, when the results on its test sets were already known (\cref{app:posthoc}). They are not tests.
Before we saw each result we wrote down which claim it bears on and how it would be read, and we say where such a rule was
not met.

\paragraph{Primary results.}
\label{sec:confirm-primary}
All four tests passed, and in every test all three seeds have the predicted sign (\cref{fig:confirm}a).
\textbf{P1:} at $\eta=\pm1.5$ (150 groups, 24 probes per species) the law scores 0.418 above \armC{}, which receives the
same maps; the Holm-adjusted interval is $[0.347,0.494]$. \armD{} reaches 0.439 and 0.470 at $-1.5$ and $+1.5$, close to the
0.474 and 0.484 of true maps.
\textbf{P2:} on \TestID{} (300 groups, 24 probes per species) the integrator's ADE is 4.38 on the maps of \armBp{} and
0.033 on those of \armD{}, a difference of 4.34 ($[3.75,5.07]$). Integrating no field gives 0.243 and the true map 0.008,
so 5,000 updates on the prediction loss made the maps much worse than no field. The protocol also specifies an affine correction of the maps. It removes most of this error, but 0.420 remains (\cref{app:continued}). P2 tests whether the prediction loss
keeps a trained reader's maps physical, which is narrower than H2; \cref{sec:physics} shows how the result depends on
the learning rate.
\textbf{P3:} with six probes per species on \TestID{}, \armD{} scores 0.368 above a spline through the tracked probes
($[0.303,0.437]$): 0.407 against 0.039. On unseen families it has no advantage (0.062
against 0.087; \cref{tab:confirm}).
\textbf{P4:} given true maps, the predictor scores 0.528 $[0.497,0.556]$, above the threshold of 0.4. \armD{} recovers
98\% of this level with 24 probes per species (0.517) and 77\% with six.

\paragraph{What makes the field readable.}
\label{sec:confirm-ab}
\armDs{}, whose reader sees only the 4,929 fields of the joint arms but learns from the probes' own measurements, scores
0.514 with 24 probes per species and 0.396 with six, against 0.517 and 0.407 for \armD{}. The number of fields is
therefore not what limits the joint arms. Their only training signal is the predictor's loss, and neither shows a field
response. \armA{} scores $-0.001$ $[-0.003,0.001]$ on \TestID{}, and the integrator's ADE on its maps is 33.5.
\armB{}, evaluated post hoc on the confirmatory sets, scores $-0.001$ $[-0.002,0.000]$ on \TestID{} and $0.000$
$[-0.002,0.001]$ on \TestCoup{}. A TDS of zero could also come from a response of twice the true size. We therefore also give the length of the predicted response relative to the true one (median over twins). It is 0.055 for \armA{} and at most 0.054 in each seed of \armB{}, against 0.831 for \armD{}.

Post hoc, we also trained predictors that receive the input of \armD{}'s reader, the tracked probe measurements, as
input channels together with the coupling, with no reader and no law (\cref{tab:posthoc-e2e}). After 40k updates, twice the budget of \armD{}'s predictor, this model
scores 0.155 on \TestID{} and 0.018 at $\eta=\pm1.5$; after 120k updates it scores 0.174 and $-0.035$.  With feature-wise modulation by the coupling the model reaches 0.228 and 0.044 after 40k updates,
not yet converged. \armD{} scores 0.517 and 0.454. The end-to-end baseline shows the same pattern
from video: it responds at $\eta=0$ (0.195) but not at $-1$ (0.019) or at the untrained couplings ($-0.139$ to $0.013$).
\label{sec:studyA}An earlier study, on trajectories instead of video, agrees (Study~A; \cref{app:studyA}).

\begin{table}[t]
\centering\footnotesize\setlength{\tabcolsep}{4pt}
\caption{\textbf{How the coupling enters the predictor} (post hoc). TDS with 24 probes per species; training couplings:
\TestID{}; $-0.5$ and $\pm1.5$: \TestCoup{}. Every row is trained on true maps for 20k updates with the same data and
losses and evaluated on \armD{}'s read maps. Intervals and single couplings: \cref{tab:posthoc-compose}.}
\label{tab:compose-forms}
\begin{tabular}{@{}lccc@{}}
\toprule
how the coupling enters & training & $-0.5$ & $\pm1.5$ \\
\midrule
input channels & 0.210 & 0.099 & 0.038 \\
feature-wise modulation & 0.496 & 0.503 & 0.360 \\
one weight per map, network of $\eta$ & 0.524 & 0.584 & 0.454 \\
one weight per map, affine in $\eta$ & 0.527 & 0.582 & 0.465 \\
law (\armD{}) & 0.517 & 0.567 & 0.454 \\
\bottomrule
\end{tabular}

\end{table}

\paragraph{The form of the combination (post hoc).}
\label{sec:confirm-forms}
Inside the training range \armC{} fails too. At the unseen coupling $-0.5$ the law's advantage is 0.472
$[0.391,0.555]$, as large as at $-1.5$ (0.475), and \armC{} scores 0.095 (\cref{fig:confirm}b). Doubling its updates
did not help on development data (\cref{fig:compose}). To find what
\armC{} lacks, we trained four more predictors that differ from \armD{}'s only in how the coupling and the two maps
enter (\cref{tab:compose-forms}). Retraining \armC{}'s network on true instead of measured maps changes nothing at
$\pm1.5$ (difference 0.001 $[-0.006,0.009]$), so noise in its training maps is not the cause. With feature-wise
modulation \citep{arxiv170907871}, the coupling scales and shifts features channel by channel. This predictor is 0.021 $[0.004,0.038]$ below the law at the training couplings and 0.094 $[0.062,0.127]$ below
it at $\pm1.5$. A third predictor receives the single map $w_0(\eta)\hHz+w_1(\eta)\hHo$, with both weights given by a
small network of $\eta$; it stays within 0.02 of the law at every coupling. In the fourth, the weights are affine in the
coupling, $w_0=a_0+a_1\eta$ and $w_1=b_0+b_1\eta$, and start at the plain average of the two maps. In all three seeds $(a_0,a_1,b_0,b_1)$ converge to the law's values $(1,-1,0,1)$ times a common factor of about 2, with deviations of at most
0.02 (\cref{tab:posthoc-coef}). A common factor only changes the scale of the composed map, and the
predictor adapts to it. The prediction loss thus found the law's relative coefficients from four
training couplings once the coupling could multiply the maps. It did not when the coupling was an input
channel, and generic modulation extrapolated less well.

\begin{figure}[t]
\centering\footnotesize\setlength{\tabcolsep}{1.5pt}
\newcommand{\qualpanel}[4]{\includegraphics[trim=#1 #2 #3 #4,clip,width=0.322\columnwidth]{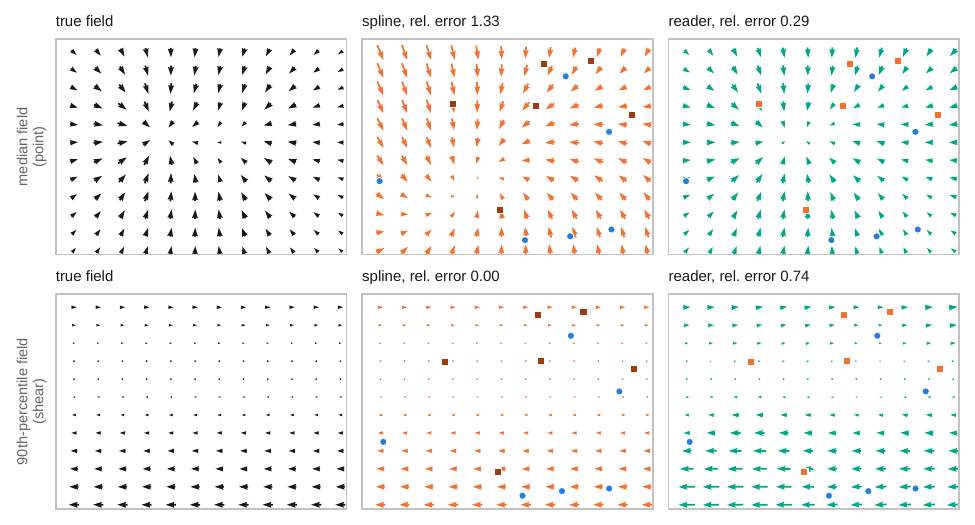}}
\begin{tabular}{@{}ccc@{}}
true field & spline, error 1.33 & reader, error 0.29 \\[1pt]
\qualpanel{26.2}{129.2}{301.1}{18.2} & \qualpanel{173.3}{129.2}{154.0}{18.2} & \qualpanel{320.3}{129.2}{7.0}{18.2} \\[3pt]
true field & spline, error 0.00 & reader, error 0.74 \\[1pt]
\qualpanel{26.2}{7.0}{301.1}{140.4} & \qualpanel{173.3}{7.0}{154.0}{140.4} & \qualpanel{320.3}{7.0}{7.0}{140.4}
\end{tabular}
\caption{\textbf{Maps from six probes per species}, composed at $\eta=-1$ (development fields, noise-free probes; circles:
neutral, squares: unit-charge). Rows are chosen by rule: the reader's median and 90th-percentile relative error over 240
fields. On the point source (top) the spline extrapolates wildly. On the shear field (bottom) it is exact and the reader is
not. Larger in \cref{fig:qual}.}
\label{fig:qual-main}
\end{figure}

\paragraph{Sparse reading and its limits.}
\Cref{fig:qual-main} shows maps read from six probes per species. On new fields from the training families the reader keeps
most of the control as probes are removed (\cref{fig:confirm}c). With six probes per species it scores 0.407, against 0.039 for the spline, 0.200 for the linear
prior and 0.103 for the Gaussian process. The physical closures are 0.535 against $-0.479$, 0.189 and 0.110. The
protocol calls maps physical where the lower bound of $\Cphys$ exceeds 0.5. By this criterion \armD{}'s maps are
physical with 24 probes per species (0.893 $[0.871,0.912]$) but not with six. Reading errors grow with the design
factor: with six probes per species, \armD{}'s physical closure is $-0.326$, 0.638 and 0.542 at $\eta=-1.5$, $-0.5$
and $+1.5$ ($V=17$, 5 and 5). On the three unseen families the learned prior gives no advantage, and at no density do
any reader's maps meet the physical criterion (\cref{tab:conf-u}).

\section{Control of the predictor is not physics}
\label{sec:physics}
\label{sec:inverse}

A map \emph{controls} the predictor if the prediction follows it, and it is \emph{physical} if the integrator moves objects correctly with it. A natural way to read fields without labels is to invert the world model: freeze the predictor and train a reader until the predictor, given its map, reproduces the query's observed future. We trained such inverse readers on frozen
V-JEPA~2.1 features of dense probe videos (\cref{tab:inverse}). On \Dev{} they close 0.52--0.59 of the gap inside the
predictor that trained them, and their physical closure is $-0.25$ to $-0.16$. On \NewSingle{} (post hoc) they close
0.58--0.67 of the gap inside the predictor, and their physical closures are $-0.065$, $0.022$ and $-0.286$: no better
than no field. \armD{}'s maps reach 0.96 on the same groups (\cref{tab:posthoc-inverse}). Adding a kinematic target,
the tracked probes' launch accelerations, to the inverse loss restores physical content ($\Cphys$ 0.50--0.55 at loss weight 1, 0.68 at weight 3).

\begin{table}[t]
\centering\footnotesize\setlength{\tabcolsep}{2pt}
\caption{\textbf{Same prediction, different physics} (post hoc, exploratory). \armD{} continued for 5,000 updates at a
learning rate of $3\times10^{-5}$ with different losses on the reader (\Dev{}, 24 probes per species, three seeds, no gate).
Query: the predictor's losses. Probe: the masked-probe loss. Probe error: the reader's squared error at its own probes,
relative to the squared measurements.}
\label{tab:continue-main}
\begin{tabular}{@{}lcccc@{}}
\toprule
loss on the reader & TDS & $\Cpred$ & $\Cphys$ & probe error \\
\midrule
query & 0.565 & 1.08 & 0.356 [0.221, 0.469] & 0.052 \\
probe & 0.566 & 0.97 & 0.744 [0.593, 0.846] & 0.010 \\
query and probe & 0.567 & 0.98 & 0.742 [0.588, 0.848] & 0.010 \\
\bottomrule
\end{tabular}

\end{table}

Continuing a trained reader shows the same split between control and physics, with a predictor that still works (post hoc; \cref{tab:continue-main}). At the learning rate of \armBp{}, $3\times10^{-4}$, the continued pipeline also loses its
prediction score (TDS 0.060 on \Dev{}, against 0.584 for \armD{}), and so does a continuation with the reader held fixed
(0.319). At a tenth of that rate the three continuations predict equally well, and all their maps close the gap inside
the predictor. Their physical closure differs by a factor of two, depending on whether the reader's probe loss is
present. The reader's error at its own probes, which needs no field labels, separates them too (0.052 against 0.010). Two of
the three probe-loss seeds missed the closure of 0.77 that we had required in advance, so this comparison is exploratory
(\cref{tab:posthoc-continue}).

\begin{figure}[t]
\centering
\includegraphics[width=\columnwidth]{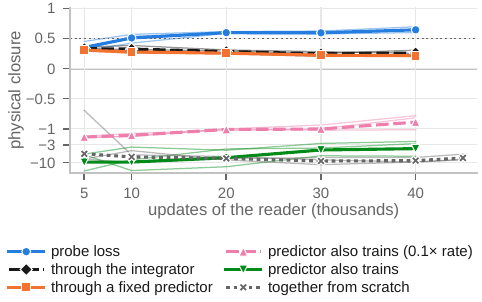}
\caption{\textbf{What teaches the reader} (post hoc, version without video). Physical closure of the maps during training
(\Dev{}, 24 probes per species; thin: seeds, thick: mean; logarithmic below $-1$). All arms but the probe loss train the
reader on the prediction loss alone. Dotted: the protocol's criterion, 0.5. More in \cref{fig:order}.}
\label{fig:order-main}
\end{figure}

\paragraph{Does the order of training matter?}
In joint training the predictor may learn to ignore the maps before the reader is useful \citep[compare][]{arxiv190105534}. We varied the order post hoc in a version without video, in which a small network predicts positions (\cref{fig:order-main}; \cref{app:order}). Trained together from scratch, the pair barely responds (TDS 0.06--0.07). Through
a predictor that was trained first, on true maps, and then fixed, the reader learns part of the field: physical closure
0.20--0.24, against 0.22--0.31 through the integrator and 0.60--0.70 with the probe loss. A predictor that keeps
training, at a tenth of the reader's learning rate, predicts better than the fixed one (TDS 0.26--0.40 against 0.18--0.22),
but the maps end up worse than no field. Even with the integrator inside the prediction loss, the reader learned far less than with the probe loss.

\begin{figure}[t]
\centering
\includegraphics[width=0.86\columnwidth]{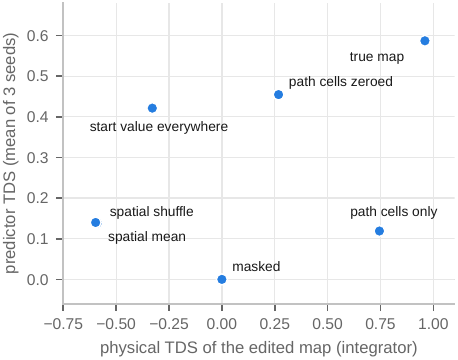}
\caption{\textbf{A wrong map can steer the predictor.} Each point is an edit of the true map at evaluation time
(\Dev{}, 120 groups). Horizontal: its TDS under the integrator. Vertical: the predictor's TDS, mean of three seeds. A map filled with its value at the object's starting cell is physically wrong but steers the predictor. A map kept only on the path retains most of the
physical response but steers it little.}
\label{fig:fielduse}
\end{figure}

\paragraph{Why can a wrong map steer the predictor?}
Edits of the true map at evaluation time show what the predictor uses (\cref{fig:fielduse}; \cref{app:use}). Shuffling
the map's cells, or replacing the map by its spatial mean, lowers TDS from 0.59 to about 0.14. Filling the whole map with its value at the object's starting cell keeps 0.42, although that map is physically misleading ($-0.33$ under the integrator). Keeping
only the cells that the path crosses leaves 0.12, although most of the physical response remains (0.75). The
predictor relies on the field near the start of the path and on large-scale structure, and makes little use of the cells along the path.
Control and physical validity therefore have to be measured separately.

\section{Several objects: the read field in object-centric world models}
\label{sec:transfer}

Our predictor does not learn which map belongs to which object. On the 100 multi-object coupling twins of \TestID{}, even with true maps for every object, TDS over all objects is $-0.324$. The coupling of one object, the target, changes, yet the predictions of 80\% of the other objects change too. The composed maps are physically valid there ($\Cphys=0.930$; \cref{app:confirm}). Object-centric world models give every object its own token.
In a development experiment we gave two of them the parts of FieldProbe that do not depend on our predictor, the read
field and the law, without retraining the reader (\cref{app:transfer}). C-JEPA \citep{nam2026cjepa} finds the objects itself with a VideoSAUR encoder \citep{zadaianchuk2023videosaur}, which assigns objects to a fixed number of tokens (slots) and which we fine-tuned on our clips. ObjectJEPA
\citeyearpar{objectjepa2026}, a 2026 hackathon project without a paper or peer review,
averages frozen V-JEPA~2 features \citep{arxiv250609985} inside object masks, which we took from the simulator. Every
token of an object receives a zero-initialised linear embedding of the object's coupling and of its composed
acceleration $\He$ at its position. Each model is trained with true fields on 10,000 clips with two to four discs, which
can collide, in three arms: as published (\emph{plain}), with the couplings only, and with couplings and field. It then
sees only the first two frames of each coupling twin of \DevMulti{} and predicts frames 2--47.

\begin{table}[t]
\centering\footnotesize\setlength{\tabcolsep}{4pt}
\caption{\textbf{Object-centric world models} (development experiment; target-object TDS on \DevMulti{}, 120 coupling
twins; untrained couplings: 74 re-simulated groups). Field arm: three seeds; plain: one. Cross-talk:
the other objects' predicted separation over the target's (truth 0).}
\label{tab:transfer-main}
\begin{tabular}{lcc}
\toprule
arm & ObjectJEPA & C-JEPA \\
\midrule
plain (as published) & \tdsOjA & \tdsCjA \\
field read from probe video, 24 probes & \tdsOjBf & \tdsCjBf \\
field read, 6 probes, reader & \tdsOjBr & \tdsCjBr \\
field read, 6 probes, spline only & \tdsOjBs & \tdsCjBs \\
true field & \tdsOjBt & \tdsCjBt \\
\midrule
untrained couplings: plain & \utdsOjA & \utdsCjA \\
untrained couplings: read, 24 probes & \utdsOjBf & \utdsCjBf \\
untrained couplings: true field & \utdsOjBt & \utdsCjBt \\
\midrule
cross-talk, read, 24 probes & \xtOjBf & \xtCjBf \\
\bottomrule
\end{tabular}
\end{table}

\paragraph{Results.}
Without the field neither model tells the twins apart from a two-frame start, and the couplings alone do not help
(\cref{tab:transfer-main,tab:transfer}). The read field and the law supply what is missing. With maps read
from probe videos with 24 probes per species, target TDS rises from \tdsOjA{} to \tdsOjBf{} in ObjectJEPA and from
\tdsCjA{} to \tdsCjBf{} in C-JEPA. The true field gives \tdsOjBt{} and \tdsCjBt{}, so with this many probes the read maps
are not what limits either model. At untrained
couplings ObjectJEPA keeps most of this (\utdsOjBf{}), whereas C-JEPA responds little even to the true field
(\utdsCjBt{}). With six probes per species, the reader's completion beats a spline through the six probes by
\dOjBrBs{}~\dOjBrBsci{} in ObjectJEPA; in C-JEPA the interval of the gain, \dCjBrBs{}~\dCjBrBsci{}, includes zero. In ObjectJEPA,
which is given object identity by the masks, the other objects' predictions barely change (cross-talk \xtOjBf{}); in C-JEPA,
which must find the objects, they still do (\xtCjBf{}).

\paragraph{Post hoc checks.}
On \NewMulti{}, with the same frozen models and one seed per arm, the read field raises target TDS from 0.033 to 0.764 in
ObjectJEPA and from $-0.025$ to 0.292 in C-JEPA (\cref{tab:posthoc-objects}). Giving C-JEPA the field only at
each object's starting position, instead of along the predicted path, does not lower its score (0.271 to 0.288 on
\DevMulti{}). We also retrained ObjectJEPA with a learned combination, in which each token
receives the coupling and the values of both maps at the object's position instead of the composed field. This costs
0.028 $[0.014,0.042]$ at the training couplings and 0.115 $[0.037,0.184]$ at untrained ones (0.505 against 0.620).
Adding the products of the coupling with each map as inputs recovers most of the loss (0.589;
\cref{tab:posthoc-objects-compose}). As in our predictor, the combination extrapolates when the coupling can
multiply the maps.

\section{Related work}
\label{sec:related}

\paragraph{Physical conditioning and calibration of world models.}
Force-conditioned video models take the force to apply as an input
\citep{arxiv250519386,arxiv260105848,arxiv260428169,arxiv261127164,arxiv260607508}. World models can also be calibrated to a scene's physics. Some encode an exploratory interaction into a descriptor \citep{arxiv261030125,arxiv261023968} or require futures under different actions to imply the same physics \citep{arxiv260930946}. Others use adaptation at test time \citep{arxiv260632026} or reference videos of the same objects as a prompt \citep{arxiv261234022}. DyAd inferred time-invariant task features such as an external force
\citep{arxiv210210271}, and counterfactual JEPA world models reuse a hidden disturbance's observed effect to predict
another action's outcome \citep{balestriero2026counterfactual}. Here the force is a spatial field that has to be read from other objects.

\paragraph{Structure and what predictive models learn.}
On simulator states, a model that multiplies by a given coupling constant transfers to flipped signs and unseen magnitudes, and one that learns the coupling does not \citep{wang2026stable}. This is a counterpart of our composition result. Feature-wise modulation lets a condition scale features \citep{arxiv170907871}, and bilinear latent dynamics,
in which actions multiply the state, make planning and control in world models efficient
\citep{arxiv260936305,arxiv261111521}; we test such paths at couplings outside the training range. Inductive biases
can move a transformer toward a force-based model \citep{arxiv260206923}. Video models trained without a physics loss
can reproduce laws of forced motion when the driving force is an input \citep{arxiv261125626}; here it has to be read. Accurate prediction alone does not establish that a law was recovered \citep{yuan2026when}, and probes of
learned models find predictive heuristics where a law was expected \citep{arxiv250706952,arxiv241102385}. Forward
prediction leaves some of a robot's state unreadable in the latents of a JEPA world model \citep{arxiv260806799}, and
what can be read from a latent world model need not be what its forecasts use \citep{tan2026what}. Tandem networks and the neural adjoint method invert frozen forward models \citep{arxiv171004724,arxiv200912919}; we invert a world model.

\paragraph{Inferring and reconstructing fields.}
Motion provides observations for inverse problems in fluids, materials and forces
\citep{raissi2020hidden,arxiv240413026,arxiv251200762,arxiv250208987}. Latent fields can be discovered from interacting
systems \citep{kofinas2023latent}, and Neural Gaussian Force Fields predict object-centric force fields from images
\citep{arxiv260200148}. Hidden-property benchmarks ask what can be inferred about mass, charge or friction from motion
\citep{arxiv220501089,arxiv230615668,ullman2018learning}. Our reader belongs to learned reconstruction from sparse
sensors \citep{fukami2021global,santos2023senseiver}, neural processes \citep{garnelo2018conditional,kim2019attentive}
and masked training \citep{he2022masked}; the classical tools are splines and Gaussian processes \citep{wahba1990spline,rasmussen2006gaussian}.

\section{Discussion}
\label{sec:discussion}

In the training schemes we tested, prediction supervision taught combining but not physically valid reading. Training the predictor first helped only in part. Given readable maps, the
combination was learned when the coupling could multiply them, and with one weight per map the learned coefficients
were the law's. The law remains useful where it is known: it needs no training couplings, and the design factor says
where composition amplifies reading errors. Our predictor and C-JEPA rely on the field near the start of the path, and of the two object-centric models only the one given object identity leaves the other objects' predictions nearly unchanged. Next steps are to use the map along the predicted
path and to bind fields to objects that a model must find itself.

\paragraph{Limitations.}
The scenes are synthetic and two-dimensional, the fields are static and external, the coupling law is known, and
objects exert no forces on one another. The probes are coloured
discs followed by a hand-built tracker; with CoTracker3 \citep{arxiv241011831} after the first frame (post hoc, \Dev{}),
\armD{}'s TDS falls from 0.584 to 0.562 and its physical closure from 0.945 to 0.808 (\cref{tab:posthoc-tracker}). The
predictor is trained with true maps (training it on maps measured from simulated probes costs at most 0.021 TDS on
development data; \cref{sec:labelfree}), and the position head was fitted to positions from the simulator. The learned prior helps
only on fields like those it was trained on, and in strong fields the tracker loses the probes that would carry the
strongest evidence (\cref{app:strong}). The order of training was varied only without video. Only the four
primary tests are confirmatory; all other results are secondary, post hoc or from development.

\section*{AI Disclosure Statement}
The research idea and the method design are the authors' own. One author read the code of the method and of the
confirmatory evaluation, the authors read the mathematics, and each cited reference was checked against its source. The
authors reviewed all experiments and conclusions reported here and take full responsibility for the content of the paper.
AI assistants (Claude and Codex) worked under the authors' direction. They wrote and ran experimental and analysis code,
including the scripts that generate the figures and tables from output files. They searched the literature, drafted the
protocol of the confirmatory evaluation and translated it into English, and drafted much of the text. They also designed the
control experiments added after that evaluation (\cref{app:posthoc}) and ran them with the authors' prior approval.

\paragraph{Funding and competing interests.}
This work received no funding. The authors declare no competing interests.

\bibliography{refs}
\bibliographystyle{icml2027}

\newpage
\appendix
\onecolumn
\pdfbookmark[0]{Appendix}{supplementary}
\begin{center}
  {\LARGE\bfseries Appendix}\label{supp:start}\par\vspace{6pt}
  {\large FieldProbe: Evidence-Grounded Composition of Hidden Force Fields in World Models}\par
\end{center}
\vspace{10pt}
\noindent Section numbers 1--8 refer to the main paper; figure, table and equation numbers continue from it.\par
\vspace{6pt}
\let\addcontentsline\FPaddcontentsline
\startcontents[supplementary]
\printcontents[supplementary]{l}{1}{\setcounter{tocdepth}{2}}
\newpage

\section{Study A: in-context readers in trajectory space}
\label{app:studyA}

Study A works with trajectories instead of video. It asks what learned in-context readers do with a set of probes when the fields are made of point sources and the evidence is clean. Study B is the study of the main paper. The probes' couplings form a \emph{design}, the set of probe couplings
in an episode. Its tests were fixed in advance; we report all of them below, including those that failed.

\paragraph{Readers.}
The \textbf{neural-ODE reader} is a conditional neural ODE in the spirit of neural ODE processes
\citep{norcliffe2021neural}: an acceleration network that attends over the probes' states and couplings and the query's
prefix is integrated forward from the prefix state. Its loss is the trajectory error plus an auxiliary loss that predicts a
held-out probe's accelerations from the rest of the context. The \textbf{transformer reader} is an in-context transformer
without a dynamics prior. The \textbf{law-aware reader} knows \cref{eq:world} but not the number or positions of the sources. It fits a sparse non-negative combination of candidate sources to the probes and the query prefix and integrates
the query in the fitted field, a reachable reference with its own priors rather than an information bound. Readers are
compared by ADE over the 44 predicted frames, paired by query; the \emph{blank} is the neural-ODE reader trained and
evaluated without probes, and an asterisk marks an interval that excludes zero.

\begin{figure}[t]
\centering
\includegraphics[width=\linewidth]{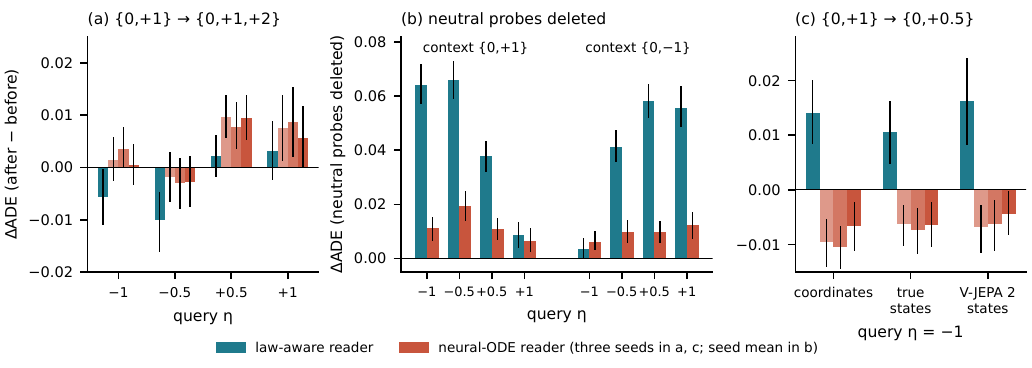}
\caption{\textbf{Three interventions on fixed checkpoints, same queries} (Study A). (a) The neural-ODE reader trained on $\cfg{0,+1,+2}$, test
context changed from $\cfg{0,+1}$ to $\cfg{0,+1,+2}$: the law-aware reader improves on opposite-sign queries, the learned
reader does not. (b) Default checkpoints with the neutral probes deleted: the law-aware reader loses up to 0.066 ADE on the
couplings it must extrapolate to, the learned reader 0.006--0.019. (c) The neural-ODE reader trained on $\cfg{0,+0.5}$, context changed from
$\cfg{0,+1}$ to $\cfg{0,+0.5}$ ($-1$ queries), in coordinates and on two state interfaces: the law-aware reader worsens, the learned reader improves. Whiskers: 95\% field-bootstrap intervals.}
\label{fig:fp1int}
\end{figure}

\paragraph{The learned readers use the evidence differently from the law.}
Paired interventions on fixed checkpoints compare the readers on the same queries (\cref{fig:fp1int}). Deleting the neutral
probes, the evidence the law needs most for opposite-sign queries, raises the law-aware reader's error on $-1$ queries by
0.064 ADE but the neural-ODE reader's by only 0.011 on the same episodes. Lowering the probes' coupling from $\cfg{0,+1}$
to $\cfg{0,+0.5}$, a design fixed in advance that lengthens the extrapolation lever without deleting probes, worsens the
reference by $+0.014$\sig{} and improves the learner by $-0.009$\sig{}. The paired difference, $-0.023$ $[-0.030,-0.016]$, is negative in every seed and is the one test of the pre-registered family that survives Holm correction \citep{holm1979}. Here and below, the reference is the law-aware reader and the learner is the neural-ODE reader. The design factor of \cref{sec:design} describes the reference's errors across designs better than the learner's. Seeds of the transformer reader differ widely in how much they depend on the neutral probes. A checkpoint's sensitivity to mismatched probes predicts this dependence on new seeds and fields (\cref{app:studyA-more}).

\paragraph{What carries over.}
Study A is a diagnosis of how learned readers use the evidence, not a claim that learned readers cannot work; it motivates
separating reading from composition in Study B. A learned reader trained on query trajectories need not use the probe
evidence the way the law requires, and building the
factorisation $\hat a=\hat g+\eta\hat E$ into its output (the affine-head variant below) does not change this.
Study B therefore separates the two jobs: the reader is trained on the probes' own measurements rather than on the query's
future, and the law that combines its outputs is fixed rather than learned.

\paragraph{Fields, episodes and pools.}
A scene is a field in $[-1,1]^2$ built from one or two softened point sources of gravity and one or two point charges (in the
magnetic instance, one or two Gaussian patches of out-of-plane magnetic field instead of the charges). Trajectories are
integrated with a symplectic scheme at 24 frames per second for 49 frames, with unit mass. Scenes are filtered so that a
constant-acceleration extrapolation of the query's prefix has an end-point error of at least 0.08, which removes queries a
kinematic baseline solves. An episode holds 5--10 probes and one query whose first five frames are given. Probe couplings
are drawn from a design at the same nominal budget; the realised number of valid probes is 6.35--6.68 on average, and
the probes' coverage changes with their couplings, so a design change is a change of the whole context. Probe
selection depends only on the field, the probes' initial states and the query's prefix. Each design has a training
pool of 16,384 fields with 16 episodes each and a test pool of about 2,000 queries over 1,000 fields. Training, validation and test fields come from independent random streams. Test pools of different designs share fields and the query
sampler, so 1,948--1,993 of 2,000 queries match across any two pools.

\paragraph{Readers.}
The neural-ODE reader's context points are, for every probe and frame, its position, finite-difference velocity and acceleration and its
coupling, plus one point holding the query's state at its last given frame and the query's coupling. Points pass through a
shared encoder of width 128, and the field network reads a query embedding, a four-head cross-attention over the context and
a set summary. Training runs 20k steps of batch 256 with three seeds per design. The affine-head variant replaces this reader's output by an affine
head $\hat a=\hat g+\eta\hat E$ in physical units. The transformer reader applies four layers of self-attention to one token per probe frame, the
prefix frames and a readout token, and an MLP predicts the future positions; it is trained on trajectories only (65,536 training fields, 40k steps). The law-aware reader fits a sparse non-negative combination of candidate gravity and charge sources on a $25\times25$ grid with FISTA \citep{beck2009fista}. It is fitted to the query prefix and to the probes' positions, velocities and accelerations at the frames the learned reader sees. Its settings were chosen once on an electric validation pool.

\paragraph{Visual states.}
Each probe is rendered alone (48 frames at $256^2$), encoded by a frozen V-JEPA~2 ViT-L \citep{arxiv250609985}; tokens of
layer 18 are reduced to 128 dimensions, and an attentive readout over a seven-step window predicts position, velocity and
acceleration. The readout is trained on single-probe videos of fields disjoint from the test pools. On the test pools it
reaches a position error of 4.2--4.4 pixels, velocity $R^2=0.995$ and acceleration $R^2=0.97$. Probe couplings are given and
the query prefix uses true coordinates; this tests whether the design effects survive a visual state interface, not
whether a video model finds the objects.

\paragraph{Calibration hold-out.}
For the law-aware reader, the frozen calibration $0.040+0.0110\sqrt{Z}$, where $Z$ is the rescaled design factor defined in \cref{app:studyA-more}, has a held-out mean absolute error of 0.0061
($R^2=0.53$), against 0.012 ($R^2=-0.82$) for the distance to the nearest probe coupling and 0.0083 ($R^2=0.10$) for
$|\eta|$ alone. For the neural-ODE reader ($0.066+0.0145\sqrt{Z}$) the values are 0.0097 ($R^2=0.25$), 0.014 and 0.0094: for the learner the
design factor does not beat $|\eta|$ alone.

\paragraph{Pre-registered tests.}
After the main analyses, four new designs ($\cfg{0,+2}$, $\cfg{0,+0.5}$, $\cfg{0,+0.5,+1}$, $\cfg{-1,0,+2}$) and a
reduced-electric instance were generated. Predictions, statistics, pass criteria and a family of seven primary tests,
Holm-corrected at $\alpha=0.05$, were written down before any reader was evaluated on them. One test passed after correction:
the opposite responses of the learner and the reference to $\cfg{0,+0.5}$ (paired difference $D=-0.0230$ $[-0.0300,-0.0161]$, Holm-adjusted
$p<0.007$). The design factor's prospective prediction ranked first but did not survive correction, and the difference in
asymmetry between the reduced-electric and the magnetic instances ($+0.019$ $[+0.003,+0.035]$, nominal $p=0.018$) did not
survive correction either.

\paragraph{The magnetic instance.}
With $a=g+\eta\,v\times B\,\hat z$, two probes with the same non-zero coupling moving in different directions constrain $B$ as
two probes of opposite couplings would. We therefore use a regularised design metric that knows the velocities, $\ell=\tfrac12\operatorname{tr}(X_qM^{-1} X_q^{\top})$. Here $X_q$ holds the query's regressors and $M$ is a kernel-weighted sum of the probes' regressors; the settings were frozen on the electric pools. The metric gives near-symmetric scores in the magnetic pools: the ratio of opposite- to same-sign scores is 1.06 in both designs, against 7.4 and 6.6 for the metric that uses only the couplings. The learned reader shows no asymmetry either: DID, the excess error on opposite-sign queries defined in \cref{tab:fp1scale}, is $+0.000$ to $+0.003$. One
clause of the stricter pre-registered test failed on $+1$ queries, so the instance is reported as a boundary. The absence of
asymmetry was known before the metric was defined.

\paragraph{Component diagnostics and language-vision models.}
The affine-head variant reproduces the neural-ODE reader's asymmetry (DID $+0.046$ to $+0.052$). Its effective-field errors along $-1$ query paths are strongly aligned
($+0.67$ to $+0.69$), which cannot separate stored coupling-conditioned fields from a decomposition, and supervising the components with their true values does not clearly reduce the error of $E$. In a separate check, open vision-language models \citep{bai2025qwen3vl,zhu2025internvl3}
answering 196 four-way questions gained nothing detectable from the probes (Qwen3-VL 32B: $-0.010$ $[-0.066,+0.046]$;
Qwen3-VL 8B: $+0.054$ $[-0.010,+0.121]$; InternVL3 8B failed the positive control and is not interpreted).

\subsection{Further results of Study A}
\label{app:studyA-more}

\begin{table}[t]
\centering\small
\caption{\textbf{Design dependence on a common scale} (Study A, coordinates; about 2,000 test queries per
design over the same 1,000 fields). ODE: the neural-ODE reader, range over three seeds. DID is the excess error on queries whose coupling
sign is opposite to the charged probes' over those with the same sign, relative to the blank.}
\label{tab:fp1scale}
\begin{tabular}{llccccc}
\toprule
design & query & $\ADE_{\text{blank}}$ & $\ADE_{\text{ODE}}$ & $\ADE_{\text{law-aware}}$ & $G_{\text{ODE}}$ & $G_{\text{law-aware}}$ \\
\midrule
$\cfg{0,+1}$    & $-1$ & 0.151 & 0.128 & 0.081 & 0.13--0.17 & 0.46 \\
                & $+1$ & 0.158 & 0.085 & 0.058 & 0.46--0.47 & 0.63 \\
$\cfg{0,-1}$    & $-1$ & 0.150 & 0.085 & 0.059 & 0.42--0.45 & 0.61 \\
                & $+1$ & 0.159 & 0.123 & 0.086 & 0.21--0.23 & 0.46 \\
$\cfg{-1,0,+1}$ & $-1$ & 0.150 & 0.096 & 0.060 & 0.36--0.37 & 0.60 \\
                & $+1$ & 0.159 & 0.107 & 0.067 & 0.32--0.33 & 0.58 \\
$\cfg{0,+1,+2}$ & $-1$ & 0.148 & 0.130 & 0.074 & 0.12 & 0.50 \\
                & $+1$ & 0.158 & 0.095 & 0.062 & 0.40 & 0.61 \\
\midrule
\multicolumn{2}{l}{DID in $\cfg{0,+1}$} & \multicolumn{5}{l}{ODE $+0.050$\sig; law-aware $+0.030$\sig; difference $+0.021$\sig} \\
\multicolumn{2}{l}{DID in $\cfg{-1,0,+1}$} & \multicolumn{5}{l}{ODE $-0.003$; law-aware $+0.001$} \\
\bottomrule
\end{tabular}
\end{table}

\begin{figure}[t]
\centering
\begin{subfigure}[t]{0.49\linewidth}\centering
\includegraphics[width=\linewidth]{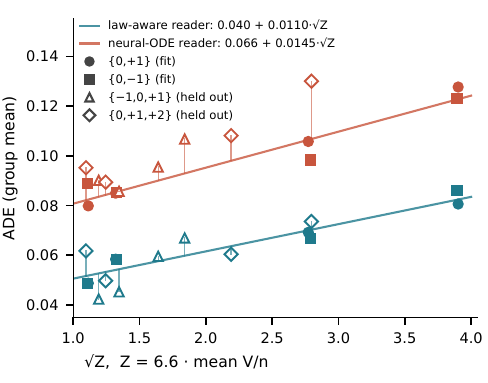}
\caption{Group-mean error against the design factor $\sqrt{Z}$.}
\end{subfigure}\hfill
\begin{subfigure}[t]{0.49\linewidth}\centering
\includegraphics[width=\linewidth]{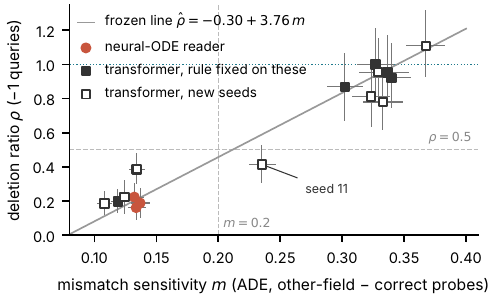}
\caption{Mismatch sensitivity predicts the deletion cost.}
\end{subfigure}
\caption{\textbf{Study A.} (a) One marker per cell (design by query coupling); lines $a+b\sqrt{Z}$ fitted on the
filled cells ($\cfg{0,+1}$, $\cfg{0,-1}$), hollow cells held out post hoc, residuals as vertical ticks. (b) One marker per
fixed checkpoint: $x$, ADE increase when the probes are replaced by another field's; $y$, cost of deleting the neutral probes
on $-1$ queries relative to the law-aware reader's (dotted: $\rho=1$, equal to the law-aware reader). Threshold and line were fixed on the filled markers before the hollow
ones (eight new seeds of the transformer reader, the prospective test) were trained.}
\label{fig:fp1}
\end{figure}

\paragraph{The design factor describes the reference, less so the learner.}
In the default design $\cfg{0,+1}$ the learned reader gains 0.46--0.47 of the blank's error on $+1$ queries but only
0.13--0.17 on $-1$ queries; the mirror design flips the pattern and the two-sided design nearly equalises it
(\cref{tab:fp1scale}). The law-aware reader shows the same dependence with a smaller amplitude, so part of it is a property
of the evidence; the learner's excess over the reference is $+0.021$\sig{} ADE in the default design. Per episode we
compute the design factor of \cref{eq:V} from the episode's own probes and summarise each cell (design by query
coupling) by $Z=6.6\cdot\operatorname{mean}_iV_i/n_i$, where 6.6 is the mean probe count. A calibration
$\ADE\approx a+b\sqrt{Z}$ fitted on the default and mirror designs describes the law-aware reader's errors on the
eight held-out cells of the other two designs with a mean absolute error of 0.0061 ADE, better than two design-free
predictors fitted by the same rule (\cref{fig:fp1}a). This hold-out was post hoc. In a test on four designs
generated afterwards and fixed in advance, the frozen design factor again ranked first (mean absolute error 0.0070 against
0.0099; nominal $p\approx0.02$) but did not pass the correction over the family of seven pre-registered tests, so its
prospective support is limited. For the learned reader the same calibration is less accurate (0.0097), its residuals are
almost all positive, and in the prospective test its errors follow the distance to the nearest probe coupling better than
the design factor. This is a first sign that it responds to a design differently from the reference.

\paragraph{The learned reader responds to interventions differently.}
Three paired interventions on fixed checkpoints compare the readers on the same queries (\cref{fig:fp1int}).
\emph{Deleting the neutral probes} from the default context raises the law-aware reader's errors by 0.064, 0.066 and 0.038
on $-1$, $-0.5$ and $+0.5$ queries, which the remaining unit-charge probes no longer identify, and by 0.009 on $+1$, as
\cref{sec:design} predicts. It raises the learned reader's errors by only 0.006--0.019. On $-1$ queries the costs are 0.011
against 0.064 on the same episodes. The evidence the law needs most
matters little to the learner. \emph{Lowering the probes' coupling} from $\cfg{0,+1}$ to $\cfg{0,+0.5}$, a design fixed
in advance, lengthens the extrapolation lever without deleting probes ($Z$ at $\eta=-1$ rises from 15.2 to 36.7). The
law-aware reader's $-1$ error rises by $+0.014$\sig{} while the learner's falls by $-0.009$\sig. The paired difference,
$-0.023$ $[-0.030,-0.016]$, is negative in every seed and is the one test of the pre-registered family that survives Holm
correction. The pre-registered hypothesis was only that the learner would worsen less; opposite directions rule out reading
the learner as a noisier version of the reference. Repeated with criteria fixed in advance on states read out of frozen
V-JEPA~2 features \citep{arxiv250609985}, where each probe is rendered alone and an attentive readout predicts its position,
velocity and acceleration, the reference worsens by $+0.016$\sig{} and the learner improves by $-0.006$\sig{}
($D=-0.022$ $[-0.031,-0.013]$, every seed). \emph{Widening the same-sign range} to $\cfg{0,+1,+2}$ helps the reference
($Z$ at $-1$ from 15.2 to 7.8) but not the learner; a pre-registered reproduction with $\cfg{0,+2}$ did not succeed, so we do
not claim that this response generalises.

\paragraph{Seeds differ in how they depend on the evidence, and mismatch sensitivity predicts how.}
The thirteen seeds of the transformer reader (65,536 training fields) differ widely: deleting the neutral probes costs the first five between 0.20 and 1.00 of the reference's loss on $-1$ queries. Let
the deletion ratio $\rho$ be a checkpoint's deletion cost on $-1$ queries over the reference's, and the mismatch sensitivity
$m$ its ADE increase when every episode's probes are replaced by those of another field. On eight checkpoints (three of the neural-ODE reader,
five of the transformer reader) we fixed a two-way classification rule with threshold $m=0.2$ (predict $\rho<0.5$ when $m<0.2$ and $\rho\ge 0.5$ when $m\ge 0.2$) and the line $\hat\rho=-0.30+3.76\,m$, then trained eight new seeds of the transformer reader
(\cref{fig:fp1}b). The frozen rule classifies seven of eight and predicts $\rho$ with a mean absolute error of 0.10
($r=0.955$); the misclassified seed lies at the threshold ($m=0.235$, $\rho=0.41$ $[0.31,0.53]$). On 1,000 newly generated
fields it classifies all eight (error 0.069, $r=0.99$). Decomposing $m$ shows what it measures: the gain from correct probes is
similar across checkpoints (0.04--0.08 ADE), while the cost of wrong probes varies (0.04--0.31) and carries the relation.
Checkpoints that wrong probes mislead less are on average more accurate. In an equal-count control fixed in advance, deleting
as many random probes also costs high-$m$ checkpoints more, but the slope with $m$ is about twice as large for the neutral
probes (0.21 against 0.10; difference $+0.113$ $[0.068,0.160]$): $m$ has a component specific to the evidence the law needs.
Why a seed lands where it does is open.

\paragraph{A prescription and a boundary.}
The design view suggests placing probe couplings on both sides of the query couplings. At the same nominal budget,
$\cfg{-1,0,+1}$ lowers the learned reader's $-1$ error from 0.128 to 0.096 and raises its $+1$ error from 0.085 to 0.107; on
V-JEPA~2 states its $-1$ gain rises from 0.02--0.04 to 0.15--0.16. The mean over $\pm1$ queries barely changes (0.106 to
0.101): the prescription trades the best case for the worst. In a gravitational--magnetic variant, where the hidden component
enters through $\eta\,v\times B$ and velocity diversity also constrains $B$, no asymmetry appears; a velocity-aware design
metric is consistent with this, but a stricter pre-registered test passed only in part, so we treat it as a boundary
(\cref{app:studyA}).

\section{Study B: implementation}
\label{app:impl}

\begin{table}[h]
\centering\small
\caption{\textbf{The two instantiations of the problem.}}
\label{tab:settings}
\begin{tabularx}{\linewidth}{>{\raggedright\arraybackslash}p{2.6cm}>{\raggedright\arraybackslash}X>{\raggedright\arraybackslash}X}
\toprule
 & Study A: in-context readers (\cref{app:studyA}) & Study B: latent world model (\cref{sec:method,sec:confirm,app:dev}) \\
\midrule
fields & 1--2 softened point masses and 1--2 point charges in $[-1,1]^2$ (a magnetic variant in \cref{app:studyA}) &
$g$ and $E$ drawn independently from point-source, smooth random, uniform and shear families; smooth and shear fields can
be non-conservative \\
probes & 5--10 per episode; couplings from a design such as $\cfg{0,+1}$, $\cfg{0,-1}$, $\cfg{-1,0,+1}$ at the same
nominal budget & a $6\times4$ lattice of neutral and of unit-charge probes released from rest; sparse variants keep 12, 6
or 2 per species \\
evidence & probe trajectories, or states read out of frozen V-JEPA~2 features of single-probe videos & rendered probe video
($720\times480$, 49 frames); tracked probes give one point measurement each \\
query & first 5 of 49 frames given; $\eta\in\{-1,-0.5,+0.5,+1\}$, $-0.5$ never in training & first frame, initial velocity
and coupling given; future in frozen V-JEPA~2.1 ViT-L feature space \\
predictors & neural-ODE reader, transformer reader, law-aware reference (knows \cref{eq:world}, not the field's sources) & field-map predictor with reader and law;
end-to-end and learned-composition baselines \\
metrics & ADE; gain over a no-probe model & twin difference score; closure inside the predictor and physical closure \\
status & tests fixed in advance & development results; pre-registered confirmatory evaluation (\cref{sec:confirm}) \\
\bottomrule
\end{tabularx}
\end{table}

\begin{table}[h]
\centering\footnotesize
\caption{\textbf{Evaluation sets.} Field twins differ only in the field, coupling twins only in a target object's coupling.
The training field families are point sources, smooth random, uniform and shear fields; the training couplings are $-1$, 0,
0.5 and 1. The test sets are evaluated at 24, 12, 6 and 2 probes per species (nested subsets). The last two sets were generated
after the confirmatory evaluation for the post hoc experiments of \cref{app:posthoc}.}
\label{tab:sets}
\begin{tabularx}{\linewidth}{@{}l>{\raggedright\arraybackslash}Xl@{}}
\toprule
name & contents & groups \\
\midrule
\Dev & single-object field twins from the training families at the training couplings & 120 (30 per family) \\
\DevExtrap & the fields, initial states and first frames of \Dev{}, re-integrated at $\eta=\pm1.25$; groups whose three members
pass the generator's physical filter (the same groups at their original couplings serve as a control) & 31 at $+1.25$, 29 at
$-1.25$ \\
\DevMulti & coupling twins with two to four objects; the target's coupling changes among $+1$, 0 and $-1$ & 120 (30 per
family) \\
\midrule
\TestID & new fields from the training families: single-object field twins at the training couplings, and coupling twins
with two to four objects & 300 (75 per coupling) and 100 \\
\TestFam & field twins from three families never seen in training: vortex, saddle and high-frequency smooth fields & 180 (60
per family) \\
\TestCoup & single-object field twins at the untrained couplings $\eta=-1.5$, $-0.5$ and $+1.5$ & 225 (75 per coupling) \\
\midrule
\NewSingle & single-object field twins, generated like \Dev{} with a new random seed & 120 \\
\NewMulti & coupling twins with two to four objects, generated like \DevMulti{} with a new random seed & 120 \\
\bottomrule
\end{tabularx}
\end{table}

\paragraph{Data.}
Scenes are rendered at $720\times480$ pixels, 49 frames at 8 frames per second. Fields $g$ and $E$ are drawn independently
from four training families (softened point sources, smooth random fields, uniform fields, shear fields); vortex, saddle and
high-frequency smooth fields are reserved for the confirmatory evaluation. The predictor is trained on 4,000 simulated twin
groups (field twins and coupling twins, with one to four objects); the readers are trained on the probe measurements of
64,000 training fields from the same generator. The development set \Dev{} has 120 single-object field-twin groups, 30 per family, with fields
disjoint from all training fields by hash. Couplings $\pm1.5$ and $-0.5$ were reserved for the confirmatory evaluation and
were not simulated for evaluation during the development of Study B; an older sealed set at $-0.5$ from an earlier pilot
was not opened (\cref{app:confirm}). The object-centric experiment of \cref{sec:transfer}, which re-simulates development
groups at these couplings, was run after the confirmatory evaluation.

\paragraph{Probes and tracking.}
Each probe video holds a $6\times4$ lattice of neutral and a $6\times4$ lattice of unit-charge probes released from rest in the
query scene's fields. Sparse videos render only 12, 6 or 2 probes per species and are then tracked; probes are not removed after
rendering. A colour tracker follows each probe, and a constant-acceleration least-squares fit over its first 12 frames gives
its release position and launch acceleration. The standard deviation of the difference between tracked and simulated
measurements on the same fields is 0.070 in the compressed acceleration units used for maps.

\paragraph{Predictor.}
The predictor is a one-shot residual network of about 10.6M parameters: eight blocks of width 384, each a depthwise
three-dimensional convolution (dilations 1, 2, 4, 8, repeated) followed by an MLP. It has two inputs. One is the frozen V-JEPA~2.1 ViT-L features of the query's first frame, encoded on its own. The other is the condition on the $24\times24$ grid: each object's initial velocity at its cell (the mean where two objects share a cell) and the composed map of each object slot. Both are projected linearly and added once at the input, together with learned space and time embeddings. No later block sees the map directly. The output is the full grid of future features in one pass. Members of a twin group share the first frame and the
initial state, so their inputs differ only in the map; with the map masked their predictions coincide, and the twin
difference score is exactly zero (\cref{tab:edits}). The independent integrator starts from the same true initial position
and velocity.
The loss combines feature regression, a twin-difference term over twin members with the same first frame and initial state,
and an auxiliary position term; the field is masked on some training examples. We use the exponential moving average of the
weights after 20k updates (40k where stated). A frozen position head fitted to simulated positions decodes trajectories.

\paragraph{Masked-probe reader.}
Each visible probe becomes a token from Fourier features of its position (four frequencies), its measured acceleration and a
one-hot species code, embedded by a two-layer MLP; a learned null token is added so that an empty context is valid. A
transformer encoder of four layers and width 192 processes the tokens. Query tokens, built from Fourier features of a position and a species code, read the encoded set through two cross-attention blocks. They do not attend to one another, so a prediction does not depend on what else is queried. A linear layer outputs the two acceleration components. The reader has 2.75M parameters and is trained
with AdamW \citep{loshchilov2019adamw} (learning rate $5\times10^{-4}$, weight decay 0.05, 500 warm-up steps, cosine decay), batch 512, for 24k steps. At
each step, each field's probes are ranked by a random score and between 1 and 24 per species are kept; Gaussian noise of
standard deviation 0.070 is added to the kept measurements; the loss is the error on all probes' measurements in compressed
units. Model selection uses 1,970 of the 64,000 training fields, held out by hash; \Dev{} is report-only. The free-coupling
variant replaces the species code of queries by a continuous coupling; the own-species variant reads each species only from
probes of that species.

\paragraph{Classical readers and the gate.}
The thin-plate spline, with a linear polynomial term, interpolates each species' measurements \citep{wahba1990spline}.
With fewer than three visible probes of a species, or collinear ones, it is replaced by a radial interpolant with a linear
kernel and a constant term; with two probes per species this is always the case. The Gaussian process
\citep{rasmussen2006gaussian} is zero-mean in compressed units with kernel $k((x,s),(x',t))=\big(\exp(-\lVert x-x'\rVert^2/2\ell^2)+c\big)\,\rho^{[s\neq t]}$ plus a noise term, shared by both vector components. Here $s$ and $t$ are the species of the two probes, and $[s\neq t]$ is 1 if they differ and 0 otherwise. The linear Gaussian prior completes the 96 lattice measurements (two species, 24 sites, two components) by
Gaussian conditioning on their mean and covariance over the 62,030 reader-training fields, with a ridge of $\lambda$ times
the mean variance. Hyperparameters are selected once, without field labels, by the mean relative error on hidden probes over
four masking levels on the 1,970 selection fields (the same held-out slice used to select the reader). A first selection
ended on the edges of its grids ($\lambda=0.1$; $\ell=0.35$, $\rho=0.5$, noise $10^{-3}$), so both were re-selected on wider
grids: $\lambda\in\{0.01,0.03,0.1,0.3,1,3,10,30\}$ gives $\lambda=0.3$, inside the grid; $\ell\in\{0.08,0.12,0.18,0.25,
0.35,0.5\}$, $\rho\in\{0,0.25,0.5,0.8\}$ and noise $\in\{10^{-5},10^{-4},10^{-3},10^{-2}\}$ give $\ell=0.35$,
$\rho=0.5$ and noise $10^{-5}$, with $c=0$. The noise level is again at the edge of its grid, but the selection error changes
by less than 0.002 across all four noise levels. All Gaussian-process and linear-prior results in this paper use the
re-selected values, except the linear-prior column of \cref{tab:lofo}, which was computed with the first selection
($\lambda=0.1$); on all of \Dev{}, re-selection changed the linear prior's TDS by at most 0.04
(0.58\,/\,0.52\,/\,0.30\,/\,0.10 before and 0.59\,/\,0.50\,/\,0.26\,/\,0.09 after, mean over three predictors). The gate hides each visible probe in turn and predicts it from the others, with the learned completion, the linear prior and the spline (which needs at least three remaining probes). For each species it uses the method with the lowest error. With nothing to check it uses the learned completion.

\paragraph{End-to-end baselines.}
The cross-attention baseline encodes the probe video with the frozen encoder, and the predictor attends to these features;
it is trained with the same losses and update budget on the 1,252
training groups that have cached probe features. Variants: an auxiliary head with the reader's architecture supervised by the
true maps, which the predictor is free to ignore; a 40k-update schedule (stopped early, validation 0.146, 0.137 and 0.142 at
32k, 34k and 36k updates); 800 of the training groups with sparse probe videos; and tracked measurement tokens instead of video
features, with and without a distance prior on the attention logits, $-(d^2-d^2_{\text{nearest}})/(2\sigma^2)$ with one
learnable $\sigma$ per head initialised at 0.1, 0.2, 0.4 and 0.8.

\paragraph{Metrics.}
For field twins, TDS uses only the two non-zero members (\cref{eq:tds}). Direction cosine and length ratio exclude pairs whose
true response is very small; the length ratio is a median over pairs. A negative TDS means that the predicted change is farther from the true change than no change at all, which can
happen because it points the wrong way or because it overshoots in the right direction; TDS alone does not tell
which. ADE is the average displacement error of individual trajectories. All distances are in scene units: the frame measures $3\times2$ and a disc has radius 0.05. Outside the confirmatory tests,
intervals are 95\% percentile intervals over 2,000 bootstrap resamples of complete groups, computed per method;
they are not paired between methods. For coupling twins with several objects, the target TDS is computed on the target
object only, and cross-talk is the mean predicted separation of the other objects divided by that of the target.

\paragraph{Local interventions.}
For the push, the bump's width is the first feasible of 0.15, 0.12 and 0.09. Its centre lies on the original path at least
three widths after the start. Its direction is perpendicular to the velocity there. Its amplitude is the first feasible of 2,
4 and 1 times the mean acceleration along the path. Trajectories are re-integrated with the generator's scheme; recomputing
an unchanged member reproduces it to $8\times10^{-7}$. The decoy moves the same bump at least four widths from both paths.
The vortex is $|v|\exp(-r^2/2\sigma^2)\,(x-c)^{\perp}/\sigma$, where $c$ is the centre, $r$ the distance from it, $\sigma$ the width, $|v|$ the amplitude and $(\cdot)^{\perp}$ a rotation by $90^\circ$. It is otherwise constructed like the push; its value at the start is at
most 7.5\% of the starting force (median 4\%). The intervened worlds are not rendered; the predictor's decoded trajectories are
scored against the re-integrated truth, as for \DevExtrap{}. The training interventions of \cref{sec:a1} use random
widths, strengths, directions, timings and centre jitter, unlike the fixed development settings; their features were
extracted with the query pipeline, and unchanged members reproduce the cached features exactly.

\paragraph{Multi-object groups.}
The 120 coupling-twin groups have 2, 3 and 4 objects in 62, 28 and 30 groups; 17 three-object groups carry positive, zero and
negative couplings at once. The sampler accepted 1.4\% of 8,799 candidates, mostly to keep objects inside the scene. With maps
from simulated probes instead of true maps, the 20k predictor of seed 1 scores 0.111 with 24 and 0.094 with 6 probes per
species, with cross-talk 0.94.

\subsection{What a probe context can support}
\label{app:design}

\paragraph{A least-squares reference.}
Fix a location and one acceleration component, and suppose each probe $k$ gives one observation
$y_k=g+\eta_kE+\epsilon_k$ with independent zero-mean noise of variance $\sigma^2$. Ordinary least squares over $n$ probes
estimates $(g,E)$, and its prediction for an object with coupling $\eta$ has variance
\begin{equation}
  \operatorname{Var}\big[\hat a(\eta)\big] = \frac{\sigma^2}{n}\,V(\eta),\qquad V(\eta)=1+\frac{(\eta-\bar\eta)^2}{s^2},
  \label{eq:V}
\end{equation}
where $\bar\eta$ and $s^2$ are the mean and variance of the probe couplings. This is the textbook prediction variance of
linear regression \citep{pukelsheim1993optimal}; we use it as a reference for what a probe context supports and call $V$
the \emph{design factor}.

\paragraph{Composition amplifies reading errors.}
With two species at couplings 0 and 1, the prediction is the composed map of \cref{eq:compose},
$\hHe=(1-\eta)\hHz+\eta\hHo$, and its error is $(1-\eta)\varepsilon_0+\eta\varepsilon_1$, where $\varepsilon_0$ and
$\varepsilon_1$ are the errors of the two maps. Inside $[0,1]$ the two errors are averaged; outside they are amplified.
At $\eta=-1.25$ the neutral map's error enters with weight $2.25$ and the charged map's with $-1.25$; at $\eta=+1.25$ the
weights are $-0.25$ and $1.25$. For equal numbers of probes per species, $\bar\eta=\tfrac12$ and $s^2=\tfrac14$, and
\cref{eq:V} becomes $V(\eta)=2\big[(1-\eta)^2+\eta^2\big]$, which is exactly the variance factor of the composed map when the
two maps have independent errors of equal size. The design factor and the composition law are therefore two views of the
same arithmetic. Without the equal-variance and independence assumptions, the error of the composed map decomposes exactly as
\begin{equation}
  \mathbb{E}\lVert\varepsilon_\eta\rVert^2 = (1-\eta)^2\,\mathbb{E}\lVert\varepsilon_0\rVert^2
  + \eta^2\,\mathbb{E}\lVert\varepsilon_1\rVert^2 + 2\eta(1-\eta)\,\mathbb{E}\big[\varepsilon_0^{\top}\varepsilon_1\big].
  \label{eq:decomp}
\end{equation}
Measured against the reference coupling $\eta=0.5$, a charged map that is harder to read than the neutral one raises the
error ratio at couplings above $0.5$, where $\eta^2$ dominates, and lowers it at negative couplings, where $(1-\eta)^2$
dominates. Positively correlated errors reduce the error outside $[0,1]$, where the cross term is negative, and increase it
inside. \Cref{sec:design-wm} uses \cref{eq:decomp} with measured variances and correlations. \Cref{tab:V} lists $V$ for the designs used in Study B, where a design $\cfg{\cdot,\cdot}$ is the set of probe couplings. With the design $\cfg{0,1}$, the extrapolation to
$-1.25$ is about four times as demanding as to $+1.25$ ($13.25$ against $3.25$); a two-sided design $\cfg{-1,1}$ flattens
the profile; lowering the charged coupling to $0.5$ lengthens the lever and makes every query outside $[0,0.5]$ harder.

\begin{table}[t]
\centering\small
\caption{\textbf{Design factor $V(\eta)$ for three two-species designs}, relative to $V=1$ for the design $\cfg{0,1}$ at
$\eta=0.5$. Equal probe counts per species.}
\label{tab:V}
\begin{tabular}{lcccccl}
\toprule
design & $\eta=-1.25$ & $-1$ & $+0.5$ & $+1$ & $+1.25$ & $V(\eta)$ \\
\midrule
$\cfg{0,1}$   & 13.25 & 10 & 1    & 2  & 3.25 & $1+4(\eta-\tfrac12)^2$ \\
$\cfg{-1,1}$  & 2.56  & 2  & 1.25 & 2  & 2.56 & $1+\eta^2$ \\
$\cfg{0,0.5}$ & 37    & 26 & 2    & 10 & 17   & $1+16(\eta-\tfrac14)^2$ \\
\bottomrule
\end{tabular}
\end{table}

\paragraph{What the reference leaves out.}
\Cref{eq:V} holds for this estimator only. Real readers interpolate between probe locations, carry priors over fields, make
correlated and unequal errors on the two maps, and use the query's own prefix; all of this changes the actual error. With
sparse probes, the $1/n$ term is joined by interpolation error, which grows with the distance to the nearest probes and
with the roughness of the field; this is the part a learned prior can reduce, while the composition step still amplifies
whatever error remains. Two qualitative consequences hold regardless: if the neutral probes are deleted, the remaining
species identifies only its own coupling, and $g$ and $E$ can no longer be separated from the probes alone. Moving probe couplings to both sides of the query couplings at a fixed budget lowers the largest $V$ over the queries and raises the
smallest. We therefore use $V$ as a reference and ask, in both studies, which behaviours it describes.

\paragraph{Gauge.}
Couplings are meaningful only relative to the probes: without probes of known coupling, a common rescaling and shift of
all couplings could be absorbed by the fields. Formally, if the probes' couplings were unknown, $(g,E,\eta)$ would be identifiable only up to an affine reparametrisation
$\eta\mapsto\alpha\eta+\beta$ with $E\mapsto E/\alpha$ and $g\mapsto g-\beta E/\alpha$, under which every trajectory is
unchanged. Probes of known coupling fix the gauge; in our setting the neutral and unit-charge species play this role, and the
query's coupling is given in the same units.

\subsection{True maps as the oracle reference}
\label{app:oracle}
True maps are what perfect reading would deliver. Whether they also bound prediction is a statistical question. Let $X$ be
the input shared by the compared predictors (the query's first-frame features and initial velocity), $Y$ the target (the query's future
positions), $P$ the probe evidence, $\eta$ the query's coupling, $T$ the true map composed for $\eta$ in the compressed
representation of \cref{sec:method}, and $U$ a read map composed for $\eta$, computed from $(X,P,\eta)$ and possibly
independent randomness. For a loss $\ell$, let $R^*(S)=\inf_h\mathbb{E}\,\ell(Y,h(X,S))$ be the best achievable risk with
input $(X,S)$, and $r_f(S)=\mathbb{E}\,\ell(Y,f(X,S))$ the risk of a fixed predictor $f$.

\paragraph{Proposition.} If $Y\perp(P,\eta)\mid(X,T)$, then (i) $R^*(T)\le R^*(U)$ for every read map $U$, and (ii) for
every fixed predictor $f$, $r_f(T)-r_f(U)\le r_f(T)-R^*(T)$: inside $f$, a read map can beat the true map by at most $f$'s
excess risk on true maps.

\emph{Proof.} Given $(X,T)$, draw $U'$ from the conditional law of $U$ given $(X,T)$. By the conditional independence,
$(Y,X,U')$ has the same law as $(Y,X,U)$, so any rule applied to $(X,U)$ has the risk of a randomised rule applied to
$(X,T)$, which is at least $R^*(T)$. This gives (i); (ii) follows from $r_f(U)\ge R^*(U)\ge R^*(T)$.

The condition is not automatic. A continuous field and the full initial state determine the trajectory, but the
$24\times24$ map records the field only at grid points, so probe evidence could in principle carry information between
them; the compression is invertible and loses nothing. Nor is the true map the best input for every trained predictor: a
distorted map can compensate for the predictor's own bias, so $\Cpred$ is not bounded by 1, and maps are also judged under
an independent integrator (\cref{sec:inverse}). The statement concerns expected losses such as ADE; TDS, a ratio over twin
groups, would need its own treatment.

\section{Study B: development results}
\label{app:dev}
\label{sec:results}

This section reports the development work from which the methods of the pre-registered evaluation (\cref{sec:confirm}) were chosen, and analyses that the
confirmatory evaluation does not repeat. Unless stated otherwise, results are on the development set \Dev{} with the
predictor and the reader of seed 1 at 20k updates; ``24 / 12 / 6 / 2'' gives a quantity at 24, 12, 6 and 2 probes per
species. All numbers in this section are development results.

\subsection{The field-map predictor responds to general fields}
\label{sec:predictor}

Given the true map, the predictor reproduces the change between field twins across all four training families
(\cref{tab:predictor}). Over three seeds the twin difference score is 0.574--0.596 (lower 95\% bounds 0.530--0.551), the
predicted response points in the right direction (cosine 0.85--0.88) and is somewhat short (length ratio 0.81--0.84), and the
trajectory error is 0.161--0.164 against 0.224 for integrating the zero field. Point and uniform fields are easiest
(0.64--0.68 by family), smooth and shear fields hardest (0.50--0.55). The response appears late in training (about 0.2 at
10k updates, 0.35 at 14k, 0.57 at 18k), with uniform and shear fields last, and continues to improve with longer training
(0.662 at 40k updates). Scaling the map shows a graded response below the training scale and saturation above it. For
scales 0.25, 0.5, 1, 1.5, 2 and 4 the length of the predicted response, relative to the true response at scale 1, is 0.28,
0.53, 0.84, 0.99, 1.06 and 1.22, and closure inside the predictor is 0.39, 0.75, 1.00, 0.95, 0.83 and 0.44. A map twice as
strong lengthens the response by a quarter and one four times as strong by less than half, so the predictor does not
follow maps scaled well beyond the training scale.

\subsection{Without the law, models copy but do not compose}
\label{sec:copy}

\Cref{tab:copy} splits \Dev{} into queries whose coupling a probe species carries and queries that require combining both
species. With dense probes and the fixed law, the masked-probe reader and the tracked spline both control the two groups
(seed 1: 0.592 $[0.548,0.631]$ overall; 0.468 $[0.370,0.553]$ on the couplings that require combination). That group is
harder, consistent with the design factor at $\eta=-1$, which is 10 against 2 for both copyable couplings; the group's other
coupling, $+0.5$, has the smallest design factor, 1. Per-coupling scores on the confirmatory data are in \cref{tab:conf-coupling}.

\paragraph{The controlled comparison: the same maps without the law.}
The control receives the same information as our model, the reader's two maps and the coupling, but must learn how to combine them. It is trained in the same way and differs only in that the law is removed. After the same 20k
updates it reaches 0.290 $[0.227,0.348]$ overall, 0.336 on copyable couplings and 0.162 $[-0.030,0.301]$ on those that
require combination, whose interval includes zero. A predictor that receives rasterised measurements with neither reader nor
law reaches 0.091 and $-0.009$.

\paragraph{End-to-end conditioning.}
The end-to-end cross-attention baseline, the kind of conditioning used in practice, has positive scores on copyable
couplings in all three seeds (0.18--0.21) and scores near zero on the couplings that require combination. Auxiliary field
supervision raises the copyable score (0.234) and lowers the other ($-0.087$); a mixture of dense and sparse probe videos, or
a 40k-update schedule whose validation score was flat from 32k to 36k updates, does not change the pattern. The baseline does
use the probe video: replacing the probes by those of another group makes its scores negative (\cref{sec:evidence}). It
shows copy-like behaviour: it uses the probe species that demonstrates a coupling but does not combine the two. In this comparison the models do not receive the same information; predictors
that receive the tracked measurements themselves are in \cref{app:posthoc}. The baseline reads
video features rather than tracked measurements and never sees the 62,030 fields whose probe measurements train the reader. A field-map predictor trained only on the baseline's 1,252 groups gives the same results as one trained on all 4,000
(\cref{app:more}), so the number of predictor-training groups is not the cause, but the other differences remain. An
end-to-end model with the same input as our reader, cross-attention over tracked measurement tokens, did not train within
the same budget (validation score $-0.008$ at 20k updates; with a distance prior on the attention, 0.037). Attention diagnostics show that it never learned to attend to nearby probes, so we report it as an optimisation failure, not as
evidence about end-to-end models (\cref{app:more}). The comparison with equal information isolates the effect of explicit composition: given the same maps, learning the combination is worse than fixing it, in range and, as shown next, beyond it.

\begin{table}[t]
\centering\footnotesize\setlength{\tabcolsep}{4pt}
\caption{\textbf{Copy versus compose with dense probes} (\Dev, TDS, 20k updates unless noted). Three numbers are predictor
seeds 1, 2 and 3; single numbers are seed 1. The masked-probe reader with the law is the method of this paper; the block
below it removes only the law.}
\label{tab:copy}
\begin{tabular}{lccc}
\toprule
method & all groups & copyable $\cfg{0,+1}$ & combination $\cfg{-1,+0.5}$ \\
\midrule
\multicolumn{4}{l}{\emph{Maps composed by the fixed law}} \\
\quad true map (oracle) & 0.596\,/\,0.591\,/\,0.574 & \na & \na \\
\quad tracked probes and spline & 0.589\,/\,0.588\,/\,0.569 & 0.634\,/\,0.628\,/\,0.605 & 0.466\,/\,0.480\,/\,0.470 \\
\quad tracked probes and masked-probe reader & 0.592\,/\,0.589\,/\,0.569 & 0.637\,/\,0.628\,/\,0.609 & 0.468\,/\,0.480\,/\,0.461 \\
\midrule
\multicolumn{4}{l}{\emph{Same evidence, combination learned by the predictor}} \\
\quad reader maps $\hHz,\hHo$ and $\eta$ & 0.290 & 0.336 & 0.162 \\
\quad rasterised measurements, no reader & 0.091 & 0.127 & $-0.009$ \\
\midrule
\multicolumn{4}{l}{\emph{End-to-end cross-attention to probe features (not information-matched)}} \\
\quad video features & 0.145\,/\,0.144\,/\,0.128 & 0.196\,/\,0.208\,/\,0.179 & 0.007\,/\,$-0.031$\,/\,$-0.010$ \\
\quad + auxiliary field supervision & 0.148 & 0.234 & $-0.087$ \\
\quad + dense and sparse probe videos & 0.116 & 0.176 & $-0.046$ \\
\quad 40k-update schedule & 0.148 & 0.221 & $-0.054$ \\
\quad measurement tokens, distance prior & 0.037 & 0.043 & 0.021 \\
\bottomrule
\end{tabular}
\end{table}

\subsection{The fixed law extrapolates; composition learned from input channels does not}
\label{sec:law}

Couplings outside the training range separate composition from copying more sharply (\cref{tab:extrap}). At $+1.25$,
copying the unit-charge map is already a fair approximation, and most methods that use the probes score above zero. At
$-1.25$ the object accelerates against the charged probes, and, of the methods tested during development, only the fixed law works (forms of composition tested later: \cref{app:posthoc-forms}). Composing the reader's maps gives
0.552 $[0.459,0.625]$ with dense probes, close to its in-range score (0.592). A reader with a free coupling head gives
0.061 $[-0.111,0.205]$ (0.06--0.11 over three reader seeds), copying the nearer species' map gives $-0.034$
$[-0.253,0.147]$, the learned-composition predictor $-0.100$ $[-0.275,0.042]$, and every end-to-end variant is negative
($-0.28$ to $-0.38$; dense-probe training $-0.307$ $[-0.544,-0.094]$). The extrapolation sets have 31 and 29 groups, so the
intervals are wide, but those of the alternatives lie entirely below the law's. Given the true map, the predictor scores 0.56 on the pooled extrapolation set, against 0.61 for the
same groups at their original couplings.

\begin{figure}[t]
\centering
\begin{subfigure}[t]{0.49\linewidth}\centering
\includegraphics[width=\linewidth]{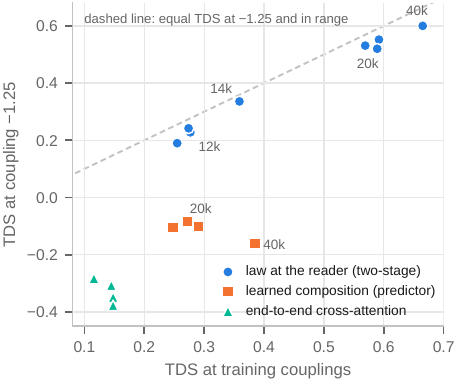}
\caption{Composition at $\eta=-1.25$, dense probes.}
\label{fig:compose}
\end{subfigure}\hfill
\begin{subfigure}[t]{0.49\linewidth}\centering
\includegraphics[width=\linewidth]{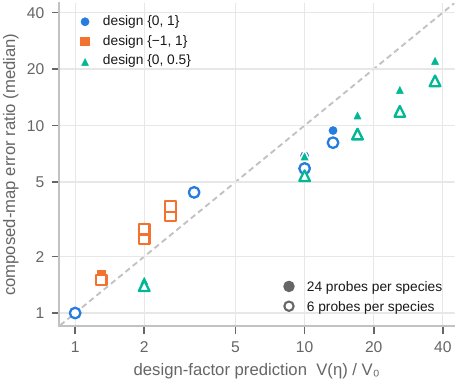}
\caption{Design factor and composed-map error.}
\label{fig:design-wm}
\end{subfigure}
\caption{\textbf{(a)} Each marker is one predictor checkpoint. Blue: the standard predictor with the reader's maps composed
by the law, at 12k (three seeds), 14k, 20k (three seeds) and 40k updates. Orange: a predictor that receives both maps and
the coupling and learns the combination (20k, three seeds; 40k). Green: end-to-end cross-attention variants. At matched
in-range accuracy the law extrapolates and the learned composition does not. \textbf{(b)} Median ratio of the composed map's
error to that of design $\cfg{0,1}$ at $\eta=0.5$, against the design factor's prediction $V(\eta)/V_0$, where $V_0=1$ is the
design factor of that reference (\cref{tab:V}); simulated
measurements with tracker-level noise, spline reading, 240 fields. Filled: 24 probes per species; hollow: 6.}
\label{fig:compose-design}
\end{figure}

A predictor that receives both maps and the coupling must learn the combination. After the same 20k updates it reaches only about half of the standard predictor's in-range score, so its extrapolation failure could be a matter of training. Two
controls rule this out (\cref{fig:compose}). First, at matched in-range accuracy: early checkpoints of the standard
predictor (12k updates, in-range 0.255--0.277 over three seeds) still score 0.190--0.242 at $-1.25$, whereas the
learned-composition predictor at a similar in-range score (0.248--0.290) scores $-0.084$ to $-0.104$. Second, with more
training: doubling its updates to 40k raises its in-range score from 0.29 to 0.39 and \emph{lowers} its $-1.25$ score from
$-0.10$ to $-0.16$. The standard predictor at 14k updates, with an in-range score of 0.36, scores 0.34 at $-1.25$. Learning to
combine the maps from data drives the model towards the training couplings; fixing the law keeps the extrapolation at the
level of the in-range control.

\begin{table}[t]
\centering\footnotesize
\caption{\textbf{Composition outside the training couplings} (TDS at $\eta=+1.25$, 31 groups, and $-1.25$, 29 groups;
24\,/\,12\,/\,6\,/\,2 probes per species; predictor seed 1). For reference, the fixed law at the training couplings scores
0.592\,/\,0.588\,/\,0.547\,/\,0.390.}
\label{tab:extrap}
\begin{tabular}{lcc}
\toprule
method & $\eta=+1.25$ & $\eta=-1.25$ \\
\midrule
\multicolumn{3}{l}{\emph{Combination at the reader}} \\
\quad fixed law & \four{0.543}{0.548}{0.499}{0.132} & \four{0.552}{0.533}{0.471}{0.127} \\
\quad free coupling head & \four{0.54}{0.54}{0.46}{0.12} & \four{0.061}{0.057}{0.046}{$-0.007$} \\
\quad copy the nearer species' map & \four{0.48}{0.49}{0.45}{0.14} & \four{$-0.03$}{$-0.05$}{$-0.08$}{$-0.13$} \\
\midrule
\multicolumn{3}{l}{\emph{Combination learned by the predictor}} \\
\quad reader maps and $\eta$, 20k & \four{0.135}{0.132}{0.136}{0.066} & \four{$-0.100$}{$-0.107$}{$-0.116$}{$-0.109$} \\
\quad reader maps and $\eta$, 40k & \four{0.227}{0.217}{0.208}{0.050} & \four{$-0.160$}{$-0.175$}{$-0.178$}{$-0.184$} \\
\quad rasterised measurements, 20k & \four{$-0.002$}{0.026}{0.015}{$-0.016$} & \four{$-0.079$}{$-0.070$}{$-0.004$}{$-0.057$} \\
\midrule
\multicolumn{3}{l}{\emph{End-to-end cross-attention to probe-video features}} \\
\quad dense-probe training & \four{0.045}{$-0.013$}{$-0.054$}{$-0.075$} & \four{$-0.307$}{$-0.368$}{$-0.316$}{$-0.169$} \\
\quad + auxiliary field supervision & \four{0.058}{0.090}{0.039}{0.015} & \four{$-0.349$}{$-0.506$}{$-0.511$}{$-0.055$} \\
\quad dense and sparse probe videos & \four{0.094}{0.090}{0.090}{0.006} & \four{$-0.283$}{$-0.302$}{$-0.298$}{$-0.183$} \\
\quad 40k-update schedule & \four{0.085}{0.004}{$-0.197$}{$-0.347$} & \four{$-0.377$}{$-0.449$}{$-0.546$}{$-0.484$} \\
\bottomrule
\end{tabular}
\end{table}

The pattern holds across predictor seeds: with the dense reader maps, the law gives 0.552, 0.520 and 0.531 at $-1.25$ for
predictor seeds 1--3, the free coupling head 0.061, 0.080 and 0.056, and copying $-0.03$, $-0.026$ and $-0.018$
(\cref{app:more}). Once probes are sparse, $-1.25$ becomes harder than $+1.25$, as the design factor predicts
($V=13.25$ against 3.25 for the design $\cfg{0,1}$): with six simulated probes per species and spline reading, the design
$\cfg{0,1}$ gives 0.008 at $-1.25$ against 0.462 at $+1.25$. A reader trained for this design gives 0.476 against 0.509,
and with two probes per species 0.047 against 0.124 (\cref{sec:design-wm}).

\subsection{Reading under sparse probes}
\label{sec:sparse}

\begin{figure}[t]
\centering
\includegraphics[width=\linewidth]{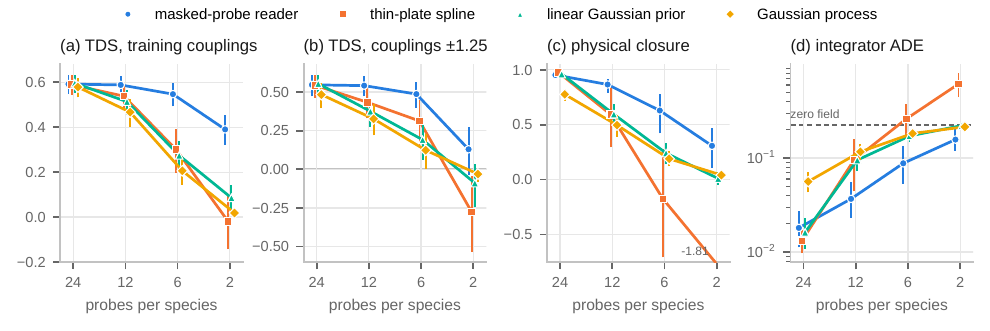}
\caption{\textbf{Reading under sparse probes} (\Dev, predictor seed 1; bars are 95\% group-bootstrap intervals, per method).
(a) TDS at the training couplings; (b) TDS pooled over $\eta=\pm1.25$ (60 group--coupling pairs); (c) physical closure of the
maps under the independent integrator, which does not involve the predictor; the spline's value with two probes per species,
$-1.81$, is off scale; (d) the integrator's ADE with the same maps (log scale; dashed: zero field).}
\label{fig:density}
\end{figure}

With dense probes, tracking and interpolation are nearly perfect, and learning adds nothing: the spline's physical closure is
0.975, the reader's 0.952 (\cref{fig:density}). As probes are removed, the classical readers fail quickly. With six probes per
species the spline's twin difference score drops to 0.300 $[0.198,0.392]$ and its maps become worse than no field under the
integrator ($\Cphys=-0.175$ $[-0.707,0.275]$; ADE 0.262 against 0.224 for the zero field). A Gaussian process and a linear Gaussian prior fitted to training fields degrade more gracefully but reach only 0.206 and 0.274. The masked-probe reader
keeps most of the control: 0.547 $[0.492,0.596]$ at six probes per species and 0.390 $[0.322,0.452]$ at two, with physical
closures of 0.629 $[0.422,0.779]$ and 0.308 $[0.107,0.468]$ (integrator ADE 0.088 and 0.157), where the classical readers
are at or below 0.241 and 0.041. The intervals are per method and wide for physical closure, which a few fields can dominate;
the integrator's ADE, less sensitive to them, shows the same ordering (\cref{fig:density}d). The same ordering holds for all three predictor seeds (0.547, 0.542 and 0.523 at six probes per species, against 0.300, 0.284 and 0.279 for the spline). It also holds at the extrapolation couplings (0.487 $[0.398,0.563]$ at six per species, against 0.313 $[0.150,0.448]$ for the best classical reader), although the reader's interval there includes zero with two probes per species (0.130 $[-0.037,0.272]$). With
a 40k-update predictor the reader gives 0.665\,/\,0.652\,/\,0.616\,/\,0.422 against the spline's
0.663\,/\,0.590\,/\,0.325\,/\,$-0.057$.

\begin{figure}[t]
\centering
\includegraphics[width=0.92\linewidth]{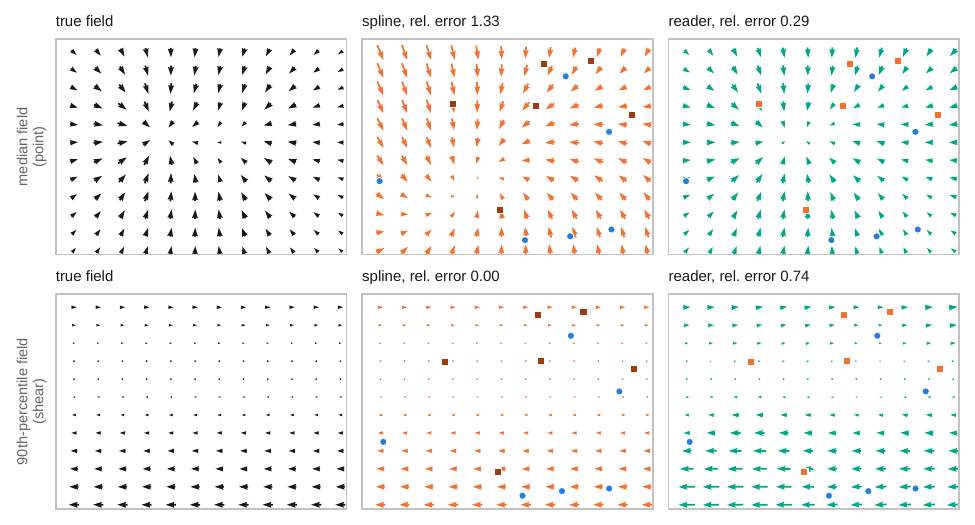}
\caption{\textbf{Composed maps at $\eta=-1$ from six probes per species} (development fields; noise-free simulated launch
measurements; markers are the visible neutral (circles) and unit-charge (squares) probes). Rows are chosen by rule, not by
eye: the fields with the median and the 90th-percentile relative map error of the reader among the 240 fields (ranks 121 and
217). The errors printed above the panels are those of these two fields; the text quotes the median and the 90th percentile
over all 240 fields (0.28 and 0.73). Arrow lengths
are compressed and scaled per row. Top: a point-source field, where the spline extrapolates wildly from six probes. Bottom: a
weak shear field, which the spline reproduces exactly and the reader does not.}
\label{fig:qual}
\end{figure}

\paragraph{What the maps look like.}
\Cref{fig:qual} shows composed maps for two development fields, and the per-family errors behind them explain the curves of
\cref{fig:density}. With noise-free simulated measurements from six probes per species, the relative error of the composed
map at $\eta=-1$ has nearly the same median for the reader and the spline over the 240 fields (0.28 and 0.31), and the reader
is the better of the two on exactly half of them. The halves are the field families. On uniform and shear fields, which are
affine, the spline is exact and the reader is not (median error 0.14 for both families). On point-source and smooth fields the spline is worse than a zero map (1.12 and 1.50) while the reader's error is 0.31 and 0.60. The reader's advantage in
control and closure is therefore the absence of catastrophic errors (90th percentile 0.73 against 1.75), not uniformly better
maps. With tracking noise the spline is no longer exact on affine fields, but the asymmetry is the reason a label-free
choice between the two can help (the gate below).

\paragraph{Where the advantage comes from.}
Three ablations locate it. (i) It is not information shared between the two probe species. A reader that sees only the
probes of the species it completes scores the same as the main reader in twin difference score over three reader seeds
(0.376, 0.395, 0.371 against 0.382, 0.406, 0.376 at two probes per species, mean over three predictors). It has, if anything,
higher physical closure at two probes per species (0.449, 0.443, 0.443 against 0.308, 0.375, 0.347). The gain comes from
the prior each map learns, not from one species informing the other, and we do not claim the latter. (ii) It needs many
training fields: at six probes per species, 500 training fields give 0.353 (physical closure 0.173), 8,000 give 0.521
(0.554), 32,000 give 0.530 (0.679) and 62,030 give 0.537 (0.629). (iii) It needs training masks that reach the sparse
regime: a reader trained with only light masking (16 or 24 probes kept) gives a twin difference score of 0.483 and a physical closure of 0.294 at six per species. The gate switches, per field and species, to the linear prior or the spline when they predict the visible probes better. It raises physical closure at 12 and 6 probes per species (0.935 and 0.758 against 0.866 and 0.629; reader seed 1) and lowers it at two (0.247 against 0.308).

\paragraph{Unseen field families.}
A reader trained without any field of one family is a test of its prior (\cref{tab:lofo}). For uniform fields the
held-out reader fails badly once probes are sparse ($-0.059$ at six per species, where the spline, which reproduces affine
fields exactly, scores 0.682), and for smooth fields it falls below the classical readers. Affine augmentation repairs the uniform family down to six probes
per species (0.679) and partly repairs shear fields (0.364); with the gate, shear fields reach 0.522. Point-source and
smooth fields are not affine, so augmentation does not help, and the gate falls back to near the best classical method.
With 12 probes per species the gated reader is within 0.02 of the best classical method on every unseen family. With six it is within 0.03 on three families and 0.08 below on smooth fields. With two per species nothing works reliably (uniform:
0.33 against 0.68 for the spline). A learned prior therefore
helps exactly where the probes leave the field undetermined and the field resembles the training distribution, and it can
hurt elsewhere; the gate limits the damage at moderate sparsity but not at extreme sparsity. On the training families,
affine augmentation leaves the twin difference score on \Dev{} unchanged (0.537 at six per species), raises its physical
closure slightly (0.671 against 0.629) and raises the physical closure of extrapolation (0.676 against 0.506 at six per
species for reader seed 1).

\begin{table}[t]
\centering\footnotesize
\caption{\textbf{Leave-one-family-out reading} (TDS on the 30 \Dev{} groups of the held-out family, predictor seed 1). At 24
probes per species all methods are within 0.03 of each other. ``Seen'': the augmented reader trained on all families. The
linear-prior column uses the prior's first hyperparameter selection (\cref{app:impl}).}
\label{tab:lofo}
\begin{tabular}{llcccccc}
\toprule
held-out family & probes & reader & + affine aug. & + aug. and gate & spline & linear prior & seen \\
\midrule
uniform & 12 & 0.498 & 0.679 & 0.683 & 0.683 & 0.624 & 0.688 \\
        & 6  & $-0.059$ & 0.679 & 0.682 & 0.682 & 0.371 & 0.694 \\
        & 2  & $-0.155$ & 0.344 & 0.332 & 0.680 & 0.032 & 0.507 \\
shear   & 12 & 0.414 & 0.483 & 0.532 & 0.532 & 0.507 & 0.534 \\
        & 6  & 0.270 & 0.364 & 0.522 & 0.510 & 0.327 & 0.510 \\
        & 2  & 0.010 & 0.074 & 0.118 & $-0.168$ & 0.182 & 0.459 \\
point   & 12 & 0.607 & 0.598 & 0.595 & 0.545 & 0.615 & 0.649 \\
        & 6  & 0.412 & 0.430 & 0.366 & 0.164 & 0.389 & 0.608 \\
        & 2  & 0.078 & 0.095 & 0.178 & $-0.182$ & 0.158 & 0.517 \\
smooth  & 12 & 0.256 & 0.338 & 0.413 & 0.421 & 0.404 & 0.495 \\
        & 6  & $-0.122$ & $-0.046$ & 0.100 & $-0.090$ & 0.176 & 0.397 \\
        & 2  & $-0.205$ & $-0.145$ & 0.006 & $-0.292$ & 0.018 & 0.161 \\
\bottomrule
\end{tabular}
\end{table}

\paragraph{One strong field.}
With dense probes at $+1.25$, the reader's physical closure is 0.328 for reader seed 1 but 0.949 and 0.948 for seeds 2 and 3.
The difference comes from one smooth field in which the colour tracker lost most of the probes in a strong-field region,
and there the 12-frame launch fit underestimates the field even with perfect tracking (\cref{app:strong}).

\subsection{Probe design in the world model}
\label{sec:design-wm}

The design factor of \cref{sec:design} predicts the error of the composed map across designs and couplings
(\cref{fig:design-wm}). With simulated measurements at the tracker's noise level and spline reading on 240 fields, the
median error ratios follow the predicted ordering in every case; over the 30 combinations of design, coupling and density
the Spearman correlation between observed and predicted ratios is 0.98. The equal-noise reference misses
in a systematic direction: it overpredicts the amplification at negative couplings and underpredicts it at positive ones
(for $\cfg{0,1}$ with all probes, 13.25 against an observed 9.4 at $-1.25$ and 3.25 against 4.3 at $+1.25$). The full
decomposition of \cref{eq:decomp} explains this. With all probes the charged map's error variance is 3.0 times the neutral
map's and the two errors are correlated at 0.04; with six probes per species the ratio is 14.3 and the correlation 0.09.
Plugging the measured median variances and correlations of each design and density into \cref{eq:decomp} predicts 9.0 and
4.5 for the two cells above, and over the 30 cells it lowers the mean absolute log error of the predicted ratios from 0.36
to 0.15 while keeping the ordering (Spearman 0.98; \cref{tab:decomp}). With six probes per species it over-corrects at
negative couplings (6.4 against 8.1 at $-1.25$), as medians of variances and correlations do not combine exactly.

The same ordering reaches the world model (\cref{tab:design-wm}). With a reader trained separately for each design, the
two-sided design $\cfg{-1,1}$ is best at $-1.25$ at every density (0.574 against 0.505 and 0.383 with 12 probes per species)
and $\cfg{0,0.5}$ is worst, as $V$ predicts. At the training couplings the two designs with neutral probes are better than $\cfg{-1,1}$ (0.541 and 0.539 against
0.473 at six per species), because most development groups have $\eta=0$, which neutral probes measure directly. The learned
prior narrows the gaps under sparsity but does not remove them, and physical closure is noisier: at six probes per species
it is 0.456 for $\cfg{-1,1}$, 0.139 for $\cfg{0,1}$ and 0.257 for $\cfg{0,0.5}$ at $-1.25$. The design factor thus says where probes should be placed and which queries a given context supports, in the world
model as in Study A.

\begin{table}[t]
\centering\footnotesize\setlength{\tabcolsep}{3pt}
\caption{\textbf{Probe designs in the world model.} A masked-probe reader is trained separately for each design on simulated
measurements with tracker-level noise; predictor seed 1; 24\,/\,12\,/\,6\,/\,2 probes per species. TDS unless marked
$\Cphys$.}
\label{tab:design-wm}
\begin{tabular}{lcccc}
\toprule
design & $\eta=-1.25$ & $\eta=-1.25$, $\Cphys$ & $\eta=+1.25$ & training couplings \\
\midrule
$\cfg{0,1}$   & \four{0.527}{0.505}{0.476}{0.047} & \four{0.622}{0.656}{0.139}{$-0.180$} & \four{0.521}{0.535}{0.509}{0.124} & \four{0.590}{0.594}{0.541}{0.357} \\
$\cfg{-1,1}$  & \four{0.582}{0.574}{0.487}{0.171} & \four{0.829}{0.813}{0.456}{0.085} & \four{0.527}{0.525}{0.481}{0.167} & \four{0.566}{0.555}{0.473}{0.216} \\
$\cfg{0,0.5}$ & \four{0.459}{0.383}{0.395}{$-0.046$} & \four{0.376}{0.422}{0.257}{$-0.102$} & \four{0.494}{0.491}{0.371}{0.155} & \four{0.588}{0.579}{0.539}{0.402} \\
\bottomrule
\end{tabular}
\end{table}

\subsection{Training the predictor without field labels}
\label{sec:labelfree}

The predictor so far was trained with true maps. Replacing them by maps measured from simulated dense probes with
tracker-level noise (median relative error 0.26 and cosine 0.97 against the true maps) costs little. On validation with true
maps the measured-map predictors score 0.578, 0.571 and 0.569 over three seeds, against 0.596, 0.591 and 0.574 for true-map
training. Chained with the reader, they score 0.571\,/\,0.575\,/\,0.533\,/\,0.377 for seed 1 against
0.592\,/\,0.588\,/\,0.547\,/\,0.390. Over three seeds, four densities and the extrapolation couplings the measured-map
predictor is never more than 0.021 below the true-map predictor with the reader's maps. With spline maps, reported at the training couplings, it is up to 0.041 below (\cref{tab:predvariants}). The whole map pathway, reader and predictor, can thus be trained without field labels at a
small cost. Two qualifications remain: the training maps came from simulated rather than tracked measurements, and the
position head that decodes trajectories was fitted to annotated positions.

\subsection{The two-stage model uses the probes the law needs}
\label{sec:evidence}

Study A found that a learned reader barely suffered when the neutral probes were deleted. We ran the corresponding test in Study B with the \emph{kinematic reader}, not with the masked-probe reader. The kinematic reader works on features of dense probe videos. It is trained, without field labels, to predict the tracked probes' launch accelerations in the cells they visit (\cref{sec:inverse}). In the two-stage model the law makes both species necessary for composition (\cref{tab:evidence}). With the kinematic reader,
removing either species lowers the overall score (to 0.393 without unit-charge probes and 0.167 without neutral probes)
and collapses the score on couplings that require combination, from 0.456 to 0.114 and 0.097. Static probes give no response,
and probes from another group give strongly negative scores, so the predictor's response follows the probes rather than a
prior. The end-to-end baseline also uses the probe video (negative with another group's probes), but it has nothing to lose
on the combination couplings, where its intact score is already zero.

\begin{table}[t]
\centering\footnotesize
\caption{\textbf{Changing the probe evidence} (\Dev, dense probes, seed 1; TDS on all groups\,/\,requires-combination groups). The kinematic reader is trained on the tracked probes' launch accelerations, without field labels (\cref{sec:inverse}).}
\label{tab:evidence}
\begin{tabular}{lcc}
\toprule
probe evidence & kinematic reader, law, predictor & end-to-end cross-attention \\
\midrule
intact & 0.546\,/\,0.456 & 0.145\,/\,0.007 \\
probes from another group & $-0.323$\,/\,$-0.434$ & $-0.241$\,/\,$-0.286$ \\
static probes & $-0.003$\,/\,$-0.001$ & $-0.003$\,/\,0.002 \\
neutral probes only & 0.393\,/\,0.114 & 0.125\,/\,$-0.011$ \\
unit-charge probes only & 0.167\,/\,0.097 & $-0.024$\,/\,$-0.061$ \\
\bottomrule
\end{tabular}
\end{table}

\subsection{Additional development results}
\label{app:more}

\begin{table}[h]
\centering\footnotesize
\caption{\textbf{The field-map predictor with true maps} (\Dev, 20k updates). Interval: lower bound of the 95\% group
bootstrap interval. Zero-field integration has ADE 0.224; integrating the true map, 0.0079.}
\label{tab:predictor}
\begin{tabular}{lccccc}
\toprule
seed & TDS (lower bound) & direction cosine & length ratio & ADE \\
\midrule
1 & 0.596 (0.551) & 0.852 & 0.836 & 0.161 \\
2 & 0.591 (0.545) & 0.875 & 0.814 & 0.163 \\
3 & 0.574 (0.530) & 0.864 & 0.825 & 0.164 \\
\bottomrule
\end{tabular}
\end{table}

\begin{table}[h]
\centering\scriptsize\setlength{\tabcolsep}{3pt}
\caption{\textbf{Predictor seeds} (reader seed 1; TDS, 24\,/\,12\,/\,6\,/\,2 probes per species).}
\label{tab:predseeds}
\begin{tabular}{lccc}
\toprule
 & predictor seed 1 & seed 2 & seed 3 \\
\midrule
training couplings, reader & \four{0.592}{0.588}{0.547}{0.390} & \four{0.589}{0.585}{0.542}{0.381} & \four{0.569}{0.566}{0.523}{0.375} \\
training couplings, gate & -- & \four{0.589}{0.587}{0.530}{0.348} & \four{0.572}{0.568}{0.512}{0.342} \\
training couplings, spline & \four{0.589}{0.538}{0.300}{$-0.020$} & \four{0.588}{0.526}{0.284}{$-0.061$} & \four{0.569}{0.507}{0.279}{$-0.042$} \\
$+1.25$, law & \four{0.543}{0.548}{0.499}{0.132} & \four{0.551}{0.568}{0.538}{0.127} & \four{0.513}{0.524}{0.487}{0.151} \\
$-1.25$, law & \four{0.552}{0.533}{0.471}{0.127} & \four{0.520}{0.501}{0.430}{0.132} & \four{0.531}{0.513}{0.453}{0.134} \\
$-1.25$, spline & -- & \four{0.520}{0.338}{0.062}{$-0.555$} & \four{0.531}{0.335}{0.056}{$-0.405$} \\
$-1.25$, free coupling head & \four{0.061}{0.057}{0.046}{$-0.007$} & \four{0.080}{0.080}{0.051}{0.004} & \four{0.056}{0.062}{0.035}{$-0.007$} \\
$-1.25$, copy nearer species & \four{$-0.03$}{$-0.05$}{$-0.08$}{$-0.13$} & \four{$-0.026$}{$-0.043$}{$-0.074$}{$-0.121$} & \four{$-0.018$}{$-0.034$}{$-0.075$}{$-0.112$} \\
\bottomrule
\end{tabular}
\end{table}

\begin{table}[h]
\centering\footnotesize
\caption{\textbf{Reader variants} (reader seed 1 unless noted; TDS averaged over three predictor seeds; physical closure does
not involve the predictor).}
\label{tab:readerablate}
\begin{tabular}{lcc}
\toprule
reader & TDS & physical closure \\
\midrule
spline & \four{0.582}{0.523}{0.288}{$-0.041$} & \four{0.975}{0.592}{$-0.175$}{$-1.811$} \\
500 training fields & \four{0.590}{0.522}{0.353}{0.194} & \four{0.932}{0.564}{0.173}{$-0.158$} \\
8,000 training fields & \four{0.585}{0.572}{0.521}{0.355} & \four{0.954}{0.766}{0.554}{0.182} \\
32,000 training fields & \four{0.584}{0.581}{0.530}{0.351} & \four{0.966}{0.882}{0.679}{0.268} \\
62,030 training fields (main) & \four{0.583}{0.580}{0.537}{0.382} & \four{0.952}{0.866}{0.629}{0.308} \\
\quad seed 2 & \four{0.583}{0.576}{0.545}{0.406} & \four{0.963}{0.888}{0.680}{0.375} \\
\quad seed 3 & \four{0.583}{0.581}{0.540}{0.376} & \four{0.971}{0.878}{0.670}{0.347} \\
light masking only (16 or 24 kept) & \four{0.586}{0.581}{0.483}{0.190} & \four{0.800}{0.861}{0.294}{$-0.402$} \\
own species only, seed 1 & \four{0.582}{0.583}{0.525}{0.376} & \four{0.961}{0.886}{0.624}{0.449} \\
own species only, seed 2 & \four{0.581}{0.575}{0.534}{0.395} & \four{0.968}{0.892}{0.603}{0.443} \\
own species only, seed 3 & \four{0.582}{0.583}{0.534}{0.371} & \four{0.971}{0.908}{0.681}{0.443} \\
affine augmentation, seed 1 & \four{0.583}{0.577}{0.537}{0.392} & \four{0.958}{0.856}{0.671}{0.299} \\
affine augmentation, seed 2 & \four{0.583}{0.575}{0.528}{0.378} & \four{0.919}{0.858}{0.646}{0.302} \\
affine augmentation, seed 3 & \four{0.586}{0.578}{0.538}{0.393} & \four{0.920}{0.872}{0.683}{0.332} \\
gate, seed 1 & \four{0.584}{0.582}{0.527}{0.346} & \four{0.966}{0.935}{0.758}{0.247} \\
gate, seed 2 & \four{0.583}{0.581}{0.540}{0.368} & \four{0.974}{0.948}{0.782}{0.375} \\
affine augmentation and gate & \four{0.584}{0.577}{0.535}{0.339} & \four{0.974}{0.912}{0.796}{0.257} \\
\bottomrule
\end{tabular}
\end{table}

\begin{table}[h]
\centering\footnotesize
\caption{\textbf{Physical closure at the extrapolation couplings} (pooled $\pm1.25$; 24\,/\,12\,/\,6\,/\,2 probes per species).
The dense value of reader seed 1 is lowered by the strong field discussed in \cref{sec:sparse}.}
\label{tab:extphys}
\begin{tabular}{lcc}
\toprule
reader & TDS (predictor seed 1) & physical closure \\
\midrule
reader, seed 1 & \four{0.547}{0.542}{0.487}{0.130} & \four{0.588}{0.798}{0.506}{0.133} \\
reader, seed 2 & \four{0.544}{0.520}{0.511}{0.162} & \four{0.927}{0.814}{0.662}{0.127} \\
reader, seed 3 & \four{0.546}{0.545}{0.487}{0.146} & \four{0.926}{0.828}{0.640}{0.161} \\
affine augmentation, seed 1 & \four{0.545}{0.526}{0.510}{0.162} & \four{0.927}{0.811}{0.676}{0.199} \\
affine augmentation, seed 2 & \four{0.547}{0.521}{0.471}{0.153} & \four{0.772}{0.779}{0.520}{0.179} \\
affine augmentation, seed 3 & \four{0.550}{0.528}{0.477}{0.187} & \four{0.752}{0.809}{0.635}{0.204} \\
spline & \four{0.544}{0.434}{0.313}{$-0.276$} & \four{0.931}{0.236}{$-0.330$}{$-3.275$} \\
linear Gaussian prior & \four{0.554}{0.376}{0.191}{$-0.089$} & \four{0.923}{0.532}{0.187}{$-0.199$} \\
Gaussian process & \four{0.483}{0.326}{0.123}{$-0.031$} & \four{0.697}{0.417}{0.176}{$-0.022$} \\
\bottomrule
\end{tabular}
\end{table}

\begin{table}[h]
\centering\footnotesize\setlength{\tabcolsep}{3pt}
\caption{\textbf{Predictor variants} (reader seed 1; TDS, 24\,/\,12\,/\,6\,/\,2 probes per species).}
\label{tab:predvariants}
\begin{tabular}{lccc}
\toprule
predictor & training couplings, reader & training couplings, spline & $\pm1.25$ pooled, reader \\
\midrule
true maps, 4,000 groups, seed 1 & \four{0.592}{0.588}{0.547}{0.390} & \four{0.589}{0.538}{0.300}{$-0.020$} & \four{0.547}{0.542}{0.487}{0.130} \\
true maps, 1,252 groups & \four{0.597}{0.588}{0.555}{0.382} & \four{0.593}{0.540}{0.290}{$-0.034$} & \four{0.528}{0.522}{0.455}{0.101} \\
measured maps, seed 1 & \four{0.571}{0.575}{0.533}{0.377} & \four{0.572}{0.525}{0.288}{$-0.009$} & \four{0.529}{0.535}{0.482}{0.125} \\
true maps, seed 2 & \four{0.589}{0.585}{0.542}{0.381} & \four{0.588}{0.526}{0.284}{$-0.061$} & \four{0.538}{0.539}{0.492}{0.129} \\
measured maps, seed 2 & \four{0.568}{0.571}{0.523}{0.370} & \four{0.566}{0.534}{0.301}{$-0.026$} & \four{0.527}{0.538}{0.488}{0.113} \\
true maps, seed 3 & \four{0.569}{0.566}{0.523}{0.375} & \four{0.569}{0.507}{0.279}{$-0.042$} & \four{0.521}{0.519}{0.472}{0.144} \\
measured maps, seed 3 & \four{0.567}{0.558}{0.524}{0.379} & \four{0.568}{0.493}{0.249}{$-0.083$} & \four{0.501}{0.509}{0.470}{0.143} \\
true maps, 40k updates & \four{0.665}{0.652}{0.616}{0.422} & \four{0.663}{0.590}{0.325}{$-0.057$} & \four{0.612}{0.597}{0.524}{0.125} \\
\bottomrule
\end{tabular}
\end{table}

\begin{table}[h]
\centering\footnotesize
\caption{\textbf{Map edits per predictor} (\Dev, 120 groups; TDS with closure inside the predictor in parentheses). Last
column: the edited map under the independent integrator (physical TDS / physical closure).}
\label{tab:edits}
\begin{tabular}{lccccc}
\toprule
map given & 20k, seed 1 & 20k, seed 2 & 20k, seed 3 & 40k, seed 1 & integrator \\
\midrule
true map & 0.596 (1.00) & 0.591 (1.00) & 0.574 (1.00) & 0.662 (1.00) & 0.960 / 1.000 \\
cells shuffled & 0.148 (0.16) & 0.131 (0.14) & 0.137 (0.15) & 0.160 (0.16) & $-0.589$ / $-0.458$ \\
spatial mean & 0.153 (0.15) & 0.138 (0.13) & 0.129 (0.12) & 0.141 (0.12) & $-0.597$ / $-0.470$ \\
start value everywhere & 0.431 (0.68) & 0.409 (0.65) & 0.424 (0.70) & 0.458 (0.64) & $-0.329$ / $-0.186$ \\
path cells only & 0.118 (0.20) & 0.138 (0.25) & 0.101 (0.18) & 0.133 (0.20) & 0.745 / 0.794 \\
path cells zeroed & 0.468 (0.84) & 0.462 (0.84) & 0.434 (0.82) & 0.516 (0.84) & 0.268 / 0.289 \\
masked & 0 (0) & 0 (0) & 0 (0) & 0 (0) & 0 / 0 \\
\bottomrule
\end{tabular}
\end{table}

\begin{table}[h]
\centering\footnotesize
\caption{\textbf{Composed-map error against two predictions} (spline reading of simulated measurements with tracker-level
noise, 240 \Dev{} fields, interior cells). Each entry is a median error ratio to design $\cfg{0,1}$ at $\eta=0.5$, same density.
``Equal'': the design factor, which assumes equal, independent map errors. ``Decomp.'': \cref{eq:decomp} with the measured
median error variances and correlations of the two maps (variance ratio of second to first species and correlation:
$\cfg{0,1}$ 3.0 and $0.04$ with all probes, 14.3 and $0.09$ with six per species; $\cfg{-1,1}$ 1.0 and
$-0.01$, 1.2 and $-0.07$; $\cfg{0,0.5}$ 1.6 and $0.05$, 6.0 and $0.13$). Mean absolute log error over the
30 cells: 0.36 for ``equal'', 0.15 for ``decomp.''.}
\label{tab:decomp}
\begin{tabular}{llccccc}
\toprule
 & & & \multicolumn{2}{c}{24 probes per species} & \multicolumn{2}{c}{6 probes per species} \\
\cmidrule(lr){4-5}\cmidrule(lr){6-7}
design & $\eta$ & equal & observed & decomp. & observed & decomp. \\
\midrule
$\cfg{0,1}$ & $-1.25$ & 13.25 & 9.42 & 9.01 & 8.13 & 6.38 \\
 & $-1$ & 10.00 & 6.92 & 6.48 & 5.88 & 4.24 \\
 & $+0.5$ & 1.00 & 1.00 & 1.00 & 1.00 & 1.00 \\
 & $+1$ & 2.00 & 2.67 & 2.89 & 2.79 & 3.58 \\
 & $+1.25$ & 3.25 & 4.25 & 4.53 & 4.42 & 5.55 \\
\addlinespace
$\cfg{-1,1}$ & $-1.25$ & 2.56 & 3.36 & 3.89 & 3.28 & 3.91 \\
 & $-1$ & 2.00 & 2.58 & 3.03 & 2.53 & 2.99 \\
 & $+0.5$ & 1.25 & 1.58 & 1.81 & 1.54 & 2.11 \\
 & $+1$ & 2.00 & 2.67 & 2.89 & 2.79 & 3.58 \\
 & $+1.25$ & 2.56 & 3.43 & 3.71 & 3.67 & 4.64 \\
\addlinespace
$\cfg{0,0.5}$ & $-1.25$ & 37.00 & 22.29 & 20.59 & 17.27 & 11.06 \\
 & $-1$ & 26.00 & 15.61 & 14.25 & 11.94 & 7.31 \\
 & $+0.5$ & 2.00 & 1.49 & 1.58 & 1.35 & 1.50 \\
 & $+1$ & 10.00 & 6.92 & 7.03 & 5.43 & 5.93 \\
 & $+1.25$ & 17.00 & 11.41 & 11.56 & 8.98 & 9.34 \\
\bottomrule
\end{tabular}
\end{table}

\begin{table}[h]
\centering\footnotesize
\caption{\textbf{Launch-fit window} (integrator only; dense simulated probes with perfect tracking; spline maps; physical
closure with 95\% group-bootstrap intervals). The true-map reference of this rerun is the exact field at the cell centres, so
values are not numerically comparable with the tracked-probe closures elsewhere. Last row: standard deviation of the fitted
launch acceleration under independent position noise, relative to the 12-frame fit.}
\label{tab:window}
\begin{tabular}{lcccc}
\toprule
set & 12 frames & 7 frames & 5 frames & adaptive \\
\midrule
\Dev{} (120 groups) & 0.948 [0.931, 0.962] & 0.947 [0.931, 0.961] & 0.947 [0.930, 0.961] & 0.947 [0.931, 0.961] \\
$\eta=+1.25$ (31 groups) & 0.931 [0.901, 0.963] & 0.939 [0.911, 0.969] & 0.939 [0.911, 0.969] & 0.939 [0.911, 0.969] \\
$\eta=-1.25$ (29 groups) & 0.887 [0.818, 0.949] & 0.884 [0.816, 0.948] & 0.884 [0.816, 0.947] & 0.885 [0.816, 0.948] \\
\midrule
noise amplification & 1 & 4.3 & 11.6 & -- \\
\bottomrule
\end{tabular}
\end{table}

\paragraph{End-to-end baselines in more detail.}
The video-feature baseline starts to respond only after about 10k updates (seed 1: 0.038, 0.091 and 0.121 at 10k, 12k and
14k). With dense probes its four-density scores on all groups are 0.148\,/\,0.000\,/\,$-0.209$\,/\,$-0.228$ for the 40k
schedule and 0.116\,/\,0.103\,/\,0.044\,/\,0.030 when trained with dense and sparse videos; with auxiliary field supervision,
0.148\,/\,0.059\,/\,$-0.022$\,/\,0.000. The measurement-token baseline without a distance prior stayed at
$-0.008$\,/\,$-0.006$\,/\,$-0.009$\,/\,$-0.003$ after 20k updates (seed 2: $-0.001$) with a length ratio of 0.05--0.07 at 16k
updates. On 40 development clips, its attention was unrelated to distance. The mean distance from a cell to the probes it
attended to was 0.94, 0.88 and 0.90 in its three layers, against 0.895 for uniform attention and 0.098 for the nearest probe. Replacing the probe measurements changed its output features by only 4.8\%. With the distance prior, the learnable widths
stayed near their initial values, the attended distance was 0.71, 0.72 and 0.68, and replacing the measurements changed the
output by 4.3\%. We read this as a failure to learn to look at nearby probes within the budget, not as a limit of end-to-end
models.

\paragraph{Other readers.}
A student reader on video features, trained on 800 groups of mixed-density probe videos to match dense kinematic targets,
reached a physical closure of only 0.09, 0.12 and 0.09 with six probes per species over three seeds. Tracking the visible probes and completing them with the masked-probe reader is far better. A first version of the masked-probe reader trained on
the probe measurements of 2,751 tracked training fields scored 0.48 (requires combination 0.36) with physical closure 0.55 at
six probes per species.

\paragraph{One strong field.}\label{app:strong}
With dense probes at $+1.25$, the reader's physical closure is 0.328 for reader seed 1 but 0.949 and 0.948 for seeds 2 and 3
(pooled over $\pm1.25$: 0.588 against 0.927 and 0.926). The difference comes from a single smooth field in which the colour
tracker lost 18 of the 24 unit-charge probes and 4 neutral ones, all in a strong-field region. A diagnostic over the nine
development fields with lost probes shows that the losses are not at random. The simulated launch accelerations at lost
sites have a median magnitude of 5.7, against 1.1 at the kept sites, and magnitudes above 5 occur in only 0.23\% of the
training measurements. In this field the true field at the lost sites has a median magnitude of 14.2, but the launch fit
reports a median of only 1.1 there even from a perfect tracker. The reader's completions follow those measurements in
size and direction (median ratio 0.92 and cosine 0.98 against the simulated measurements when the reader is given the tracked
probes). The maps therefore underestimate the field in that region by about an order of magnitude; with all 48 simulated
measurements present, the relative error of the composed map near the query paths at $+1.25$ is still 0.94, for the reader
and the spline alike. The problem is thus not only a learned prior filling a gap; the measurement itself is also wrong there, because of the
length of the launch fit. With perfect tracking on all 240 development fields, the 12-frame fit used throughout recovers the field at
the release site accurately when its magnitude is below 6 (median ratio 1.00). At the 27 of 11,520 sites where it is 10
or more, the median ratio is 0.16 and more than half of the fits return less than half the true magnitude. A probe in such a field leaves the region within the fit window. A 5-frame fit on the same simulated tracks has a median ratio of 1.00, a
tenth percentile of 0.87 and no fit below half. Shortening the window is nevertheless not the remedy. We reran the integrator with spline maps from all 48 simulated probes
and launch fits of 12, 7 and 5 frames, and with an adaptive window that ends when a probe has moved half a lattice pitch.
Physical closure is unchanged: 0.948, 0.947, 0.947 and 0.947 on \Dev, 0.931, 0.939, 0.939 and 0.939 at $+1.25$, and 0.887,
0.884, 0.884 and 0.885 at $-1.25$ (\cref{tab:window}). The affected sites are too few to matter when every probe is measured,
while for independent position noise a 5-frame fit has 11.6 times the standard deviation of the 12-frame fit (7 frames: 4.3
times). What matters in this field is therefore the missing probes: the probes that would carry the strongest evidence are
the ones the tracker loses, and the completion has nothing nearby to anchor it. Why the integrated
trajectory fails for reader seed 1 but not for seeds 2 and 3 or for the spline is not resolved. Affine augmentation removes
the seed-1 outlier for one reader seed but not reliably (0.949, 0.665 and 0.629 over three seeds on the same set), and the
gate does not change it. Informative loss of probes in strong fields is a limit of the pipeline as it stands.

\paragraph{Why the tracker loses fast probes.}
The tracker predicts the next position of each disc by constant-velocity extrapolation and accepts a match within one
disc diameter (0.1 in scene units, in which the frame measures $3\times2$), and the launch fit needs three consecutive
frames from release. A probe released from rest with acceleration $a$ lies $|a|h^2$ from the predicted position at
the third frame, where $h=1/8$\,s is the frame interval, and this exceeds one diameter when $|a|>6.4$. A post-hoc
replay of the tracker on simulated disc centres reproduces all 61 probes lost on the 240 development fields and none
of the other 11,459; 50 of the 52 probes released where the field exceeds 6.4 are lost. On the 1,510 fields of the
three confirmatory sets, which played no part in finding this cause, 280 of the 302 such probes are lost, against 39
of the other 72,178. The replay reproduces 316 of the 319 losses while marking 3 of the 72,161 kept probes as
lost. Losses are rare: with 24 probes per species they affect 0.44\% of the probes, in 23 of the 1,510 fields, and
with 12, 6 and 2 probes per species the rate is 0.39--0.41\%. No evaluation metric was recomputed for these counts.

\section{How the predictor uses the field}
\label{app:use}
\label{sec:use}

The read--compose--act model supplies the right field to the predictor. This section asks what the predictor does with it.
All tests use existing checkpoints except the data-only arm in \cref{sec:a1}.

\subsection{Which parts of the map the predictor uses}
\label{sec:edits}

We replace each twin member's map by an edited map at evaluation time, keep the true trajectories, and score the predictor. The same edited map is also given to the integrator, which says how much control information it still carries physically
(\cref{fig:fielduse}; per-seed values in \cref{app:more}). The true path crosses a median of 11 of the $24\times24$ cells.
Shuffling the map's cells, which keeps its distribution of values but destroys its spatial structure, or replacing it by
its spatial mean, lowers the score from 0.59 to about 0.14 over three seeds (0.16 and 0.14 at 40k updates). The predictor uses spatial structure, not just the strength of the field. But it uses mostly the field near the start of the path and at
large scale. Filling the whole map with the value at the start cell keeps 0.42 (closure inside the predictor 0.64--0.70),
although that map is physically misleading ($-0.33$ under the integrator). Zeroing the cells the true path crosses keeps 0.45
(closure 0.82--0.84). Keeping \emph{only} those cells, which is physically sufficient (0.75 under the integrator), leaves the
predictor at 0.12. Such maps are far from the training distribution of maps, so this last number mixes non-local use with
distribution shift, but together the edits show that the predictor does not read the field cell by cell along the object's
position.

\subsection{Local changes on and off the path}
\label{sec:local}

Map edits change the input but not the world. A local intervention changes the world. For each \Dev{} group we keep one
member's field, coupling, initial state and first frame, and add to $g$ a Gaussian bump centred on the original path at least
three widths after the start and pointing across the direction of motion. The true trajectory is re-integrated with the
generator's scheme. A decoy world moves the same bump at least four widths away from both paths. In 69 of the 120 groups both
worlds are feasible. The bump is negligible at the start (median 1.3\% of the starting force) and the true trajectories do not
separate before the object reaches it (mean separation 0.0001, afterwards 0.174); in the decoy world the true trajectories
barely change (0.0003 of the intervention's separation). A second variant replaces the bump by a local vortex, a structure
that never occurs in training (64 feasible groups).

\begin{table}[t]
\centering\footnotesize
\caption{\textbf{Local interventions} (no training; push: 69 groups, vortex: 64 groups). ``Twin'': field-twin TDS on the
same groups. ``Size'': predicted over true separation between the intervened and original worlds. ``Decoy'': predicted
separation in the decoy world over the true separation in the intervened world (the truth is 0.0003).}
\label{tab:local}
\begin{tabular}{llccccc}
\toprule
perturbation & predictor & twin & local TDS & size & direction cosine at the last frame & decoy \\
\midrule
push   & 20k, seed 1 & 0.602 & 0.128 & 0.57 & 0.30 & 0.20 \\
       & 20k, seed 2 & 0.607 & 0.106 & 0.55 & 0.29 & 0.14 \\
       & 20k, seed 3 & 0.584 & 0.097 & 0.57 & 0.46 & 0.17 \\
       & 40k, seed 1 & 0.662 & 0.208 & 0.68 & 0.41 & 0.15 \\
vortex & 20k, seed 1 & 0.590 & $-0.037$ & 0.47 & 0.07 & 0.14 \\
       & 20k, seed 2 & 0.596 & $-0.029$ & 0.42 & 0.22 & 0.15 \\
       & 40k, seed 1 & 0.653 & 0.003 & 0.49 & 0.11 & 0.13 \\
\bottomrule
\end{tabular}
\end{table}

The predictor does respond to a local change on the path, and not before the object gets there (predicted separation before
the bump 0.0014--0.0020), but the response is 55--68\% of the true size, poorly aligned with it, and scores 0.10--0.21 against
about 0.6 for swapping the whole map (\cref{tab:local}). Moving the bump off the path, where it changes nothing, still
produces 14--20\% of the true intervention's separation. For the vortex the direction is essentially unrelated to the truth.
Bumped and vortex fields lie outside the training families, so distribution shift may contribute to all of these errors,
including the decoy response. What the decoy response does show is that the predictor is not invariant to field changes that
are physically irrelevant to the query trajectory.

\subsection{Training on local interventions did not resolve the failure}
\label{sec:a1}

The simplest fix is data. We generated 399 local-intervention groups from 500 training fields. Each group has the original world, an on-path push and an off-path decoy, with random widths (0.08--0.20), strengths (1--4 times the mean acceleration along the path), directions and timings. We then retrained the predictor from scratch with the same training settings and 20k updates. Each group was repeated twice, so about one update in six used them. Before training we wrote down four criteria: local TDS at
least 0.35, predicted-to-true size between 0.75 and 1.25, decoy response at most 0.10, and no clear loss of full-field or
sparse control. None was met (\cref{tab:a1}). The only improvements are the direction cosine for pushes (0.30 to 0.53
and 0.29 to 0.38) and a slightly higher score when only the path cells are kept (0.12 to 0.15 and 0.14 to 0.17); full-field and
sparse control fall by about 0.03--0.05. With 399 unique groups, a fixed 20k updates and unchanged loss weights we cannot
exclude that more data, longer training or reweighting would help, and the result does not prove an architectural limit.
It does indicate that the current way of injecting the field, a map supplied once at the input alongside the first-frame
features, does not by itself lead the predictor to use the field along the trajectory.

\begin{table}[t]
\centering\footnotesize
\caption{\textbf{A data-only attempt} (seeds 1\,/\,2). The predictor is retrained with local-intervention twins; same training settings and updates. The criteria were fixed before training.}
\label{tab:a1}
\begin{tabular}{lccc}
\toprule
measure & original predictor & with local-intervention data & criterion \\
\midrule
validation TDS, true maps & 0.596\,/\,0.591 & 0.545\,/\,0.558 & no loss \\
push: local TDS & 0.128\,/\,0.106 & 0.083\,/\,0.099 & $\ge0.35$ \\
push: predicted over true size & 0.57\,/\,0.55 & 0.60\,/\,0.57 & 0.75--1.25 \\
push: decoy response & 0.198\,/\,0.144 & 0.173\,/\,0.149 & $\le0.10$ \\
push: direction cosine at the last frame & 0.30\,/\,0.29 & 0.53\,/\,0.38 & -- \\
vortex: local TDS & $-0.037$\,/\,$-0.029$ & $-0.054$\,/\,$-0.071$ & -- \\
map with path cells only & 0.118\,/\,0.138 & 0.153\,/\,0.168 & -- \\
reader maps, 6 probes per species & 0.547\,/\,0.542 & 0.505\,/\,0.519 & no clear loss \\
reader maps, $\pm1.25$, 6 probes per species & 0.487\,/\,0.492 & 0.431\,/\,0.482 & -- \\
\bottomrule
\end{tabular}
\end{table}

\subsection{Several objects in one scene}
\label{sec:multi}

The predictor's condition has one map per object slot, and its training data contain scenes with up to four objects. On
\DevMulti{} (\cref{tab:sets}), 120 coupling-twin groups with two to four objects in which only a target object's coupling
changes, we first checked the evaluation wiring by decoding the true future features (target separation 0.552
against 0.549 in the simulator; other objects 0.007). Given the correct map in every slot, the predicted target separation
is about a fifth of the truth (0.10 against 0.55) and the other objects' predictions change almost as much as the target's, although they
should be the same in both members (cross-talk 0.93--0.99 for the 20k predictors; \cref{tab:multi}). Swapping the maps between slots
changes nothing, and writing the target's map into every slot \emph{improves} the target's score. The same holds on
multi-object groups from the predictor's own training set, so this is not a failure to generalise: the current injection and
training objective do not make the predictor bind each map to its object. The claims about our predictor are
therefore limited to single-object field control; object-level control will need a different injection or an object-level
training signal. The confirmatory evaluation repeated this test on 100 new multi-object coupling twins with the same
outcome (\cref{sec:confirm-secondary}). \Cref{sec:transfer} gives the probe-video field and the law to world
models that give every object its own token.

\begin{table}[t]
\centering\footnotesize
\caption{\textbf{Several objects} (coupling twins, 120 groups each; true maps). TDS and predicted separation of the target
object (its true separation is about 0.55); cross-talk is the other objects' predicted separation over the target's (truth 0).}
\label{tab:multi}
\begin{tabular}{llccccccc}
\toprule
 & & \multicolumn{3}{c}{correct map in each slot} & \multicolumn{2}{c}{target's map in all slots} & \multicolumn{2}{c}{maps swapped between slots} \\
\cmidrule(lr){3-5}\cmidrule(lr){6-7}\cmidrule(lr){8-9}
groups & predictor & TDS & separation & cross-talk & TDS & cross-talk & TDS & cross-talk \\
\midrule
new      & 20k, seed 1 & 0.117 & 0.100 & 0.93 & 0.194 & 1.01 & 0.118 & 0.92 \\
         & 20k, seed 2 & 0.137 & 0.102 & 0.99 & 0.211 & 1.03 & 0.140 & 0.98 \\
         & 20k, seed 3 & 0.137 & 0.105 & 0.97 & 0.207 & 1.00 & 0.137 & 0.97 \\
         & 40k, seed 1 & 0.190 & 0.137 & 0.88 & 0.300 & 0.93 & 0.191 & 0.87 \\
training & 20k, seed 1 & 0.130 & 0.130 & 0.89 & 0.180 & 0.96 & 0.133 & 0.91 \\
         & 20k, seed 2 & 0.129 & 0.133 & 0.89 & 0.179 & 0.99 & 0.132 & 0.89 \\
         & 40k, seed 1 & 0.207 & 0.155 & 0.89 & 0.310 & 0.97 & 0.206 & 0.88 \\
\bottomrule
\end{tabular}
\end{table}

\subsection{Inverse readers in more detail}
\label{app:inverse}
The readers of \cref{tab:inverse} work on frozen V-JEPA~2.1 features of dense probe videos. Chained into the predictor with
the law, the kinematic reader scores 0.546, 0.534 and 0.509 over three seeds (0.456, 0.458 and 0.429 on couplings that
require combination) and the supervised reader 0.550 (0.447). In the earlier experiment with a point-source predictor, even on
cells visited by both probe species the direction of the inferred $E$ agreed with the truth only with cosine 0.57. These
dense readers were superseded by tracking and the masked-probe reader in the main results.

\begin{table}[h]
\centering\footnotesize
\caption{\textbf{Two closures of the same map, per seed} (dense probe video, \Dev; seeds 1\,/\,2\,/\,3 where given).}
\label{tab:inverse}\label{tab:inverse-full}
\begin{tabular}{lccc}
\toprule
source of the map & field labels & closure inside the predictor & physical closure \\
\midrule
tracked probes and spline, no learning & no & 0.99 & 0.98 \\
kinematic reader & no & 0.93\,/\,0.92\,/\,0.91 & 0.67\,/\,0.61\,/\,0.66 \\
supervised reader (6k updates) & yes & 0.90 & 0.43 \\
inverse reader through the predictor & no & 0.52\,/\,0.56\,/\,0.59 & $-0.25$\,/\,$-0.16$\,/\,$-0.24$ \\
inverse + kinematic term, weight 1 & no & -- & 0.50\,/\,0.55\,/\,0.53 \\
inverse + kinematic term, weight 3 & no & -- & 0.68 \\
\midrule
inverse, earlier point-source predictor (30 groups) & no & 0.95 & $-0.04$ \\
\bottomrule
\end{tabular}
\end{table}

\section{Object-centric world models: details}
\label{app:transfer}

Our predictor holds one map per slot but no object tokens, so binding each map to its object is left to training, and
training did not do it (\cref{sec:multi}). Object-centric world models give every object its own token by construction. To
extend the method to scenes with several objects, we gave the parts of it that do not depend on our predictor, the field
read from probe videos and the fixed law, to two such models, without retraining the reader. This is a development
experiment, not pre-registered; questions (iii) and (iv) and the second and third seeds of the field arm were added
after the first results.

\paragraph{Questions.}
(i) Is the probe evidence needed? Each model sees only the first two frames of a coupling twin. The members are identical
at frame 0 and differ at frame 1 only through the change in acceleration over one eighth of a second, so a model without the
field has almost nothing from which to tell them apart. (ii) Do maps read from probe videos work as
well as the true field? With 24 probes per species every site of the probe lattice is measured, so (ii) tests
the probe video and the interpolation of the map, not the reader. (iii) Does the reader help when probes are sparse? With 6
probes per species the reader fills the other 18 sites of each species; we compare it with a spline through the 6 probes
alone. (iv) Does the law carry over to couplings outside the training values in these models?

\paragraph{Models.}
C-JEPA \citep{nam2026cjepa} encodes every frame into seven 128-dimensional slots with VideoSAUR
\citep{zadaianchuk2023videosaur} on DINOv2 ViT-S/14 features \citep{oquab2024dinov2} and predicts future slots with a
transformer that attends over all slots and time steps. In training, two slots are hidden after the first history frame and
must be inferred from the others. We used the authors' code and their slot encoder trained on CLEVRER \citep{yi2020clevrer}.
That encoder did not separate our discs: over the 360 videos of the coupling twins, an object kept its first-frame slot in
37\% of later frames, and all objects were in different slots in 58\% of frames. We therefore trained it further with the
objective of the authors' CLEVRER configuration for 10{,}000 updates (batches of 32 six-frame chunks) on the training clips
described below, which raised the two figures to 81\% and 97.5\%, and froze it. A position head, a small perceptron from a
slot to its object's position, was fitted on 4{,}000 training clips, with objects matched to slots in every frame by the
decoder masks near their true positions. Its median error on held-out clips is 0.024, about half a disc radius. ObjectJEPA
\citeyearpar{objectjepa2026}, an open-source object-level world model written for a 2026 developer hackathon and released
on GitHub without a paper or peer review, averages the patch tokens of a frozen V-JEPA~2 ViT-L encoder
\citep{arxiv250609985} inside each object's mask into one token per object and two-frame step. It predicts future object tokens and positions with a transformer of width 512 and depth 8. Its released pipeline obtains the masks from a segmentation
model; we gave it the simulator's object masks instead. ObjectJEPA thus receives object identity from the masks, while C-JEPA
has to find and track the objects itself. Neither model uses V-JEPA~2.1, the encoder of our predictor.

\paragraph{Interface.}
Both models receive the same addition. Every token of an object gets a learned linear embedding of four numbers: the
object's coupling $\eta$; the two components of its acceleration under the fixed law, $\He(x)=\Hz(x)+\eta\,(\Ho(x)-\Hz(x))$,
at its current position $x$, compressed with the same signed logarithm as our maps; and a flag marking object tokens (other
slots receive zeros). The embedding is added to history and query tokens alike and is initialised at zero, so the field arm
starts as the unmodified model. In C-JEPA, objects are matched to slots in the first frame, and each slot then keeps its object's coupling. The position head reads the position from the slot. During a roll-out the acceleration is evaluated afresh at the predicted positions after every step. ObjectJEPA predicts all future steps in one
pass, and its queries carry the values of the last observed step. Training uses the true field, as for our predictor. At
evaluation the field arm receives either the true field or maps read from rendered and tracked probe videos by the pipeline
of \cref{sec:method} up to the predictor. Each species' probes are measured at their sites of a lattice of 24, sites without
a probe are filled by the reader of \armD{} (without its per-species gate, so that every fill is the reader's; one reader seed
per predictor seed). A thin-plate spline through the 24 sites gives the map on the grid. With 24 probes per species every
site is measured, so the map does not depend on the reader; the maps of the three reader seeds are identical. With 6 per
species the reader fills 18 sites of each species; as the comparison without the reader, the spline is fitted to the 6
probes alone. Values at an object's position are interpolated bilinearly from the map. The reader is neither retrained nor
fine-tuned.

\paragraph{Arms.}
For each model, the plain arm is the model as published, with neither coupling nor field. The coupling-only arm is the
interface with its field channels set to zero, so the model knows every object's coupling but not the field. The field arm is the full interface, evaluated with the true field and with maps read from probe videos. All arms share data,
schedule and number of updates; the plain and coupling-only arms were trained with one seed, the field arm with three. The
coupling-only baseline isolates the contribution of the field from that of the couplings: every scene has its own field,
so a coupling alone does not say where an object will be pushed.

\paragraph{Data and training.}
Both models are trained on the same 10{,}000 clips (49 frames at eight frames per second, two to four discs) with fields
from our training split, so no evaluation field is seen in training, and couplings drawn from the training values
$\{-1,0,0.5,1\}$. Unlike our other data, discs collide elastically (in half of the clips one disc is aimed at another, and
42\% of the clips contain a contact), because both models are built for interacting objects; the evaluation scenes contain
no contacts. C-JEPA is trained with its published recipe (AdamW \citep{loshchilov2019adamw}, learning rate $5\times10^{-4}$, batch 256, 100 epochs;
here 174{,}400 updates on 9{,}500 clips, with 500 held out), with a history of two consecutive frames instead of three and
one frame predicted per step. ObjectJEPA is trained with the recipe and size of its released object predictor (L1 loss on
normalised object tokens plus ten times an L1 position loss, AdamW at $3\times10^{-4}$ with weight decay 0.05, cosine
schedule, 60 epochs, batch 64), with frames 0--1 as context and frames 2--47 as targets. Two frames are the shortest input
that both models accept; they show position and velocity but almost nothing of the acceleration, and they correspond to what
our own predictor is given, the first frame and the initial velocity. In an earlier C-JEPA run with its default history of three
frames, two apart, starting 1.5 seconds into the clip, the unmodified model recovered part of the twin difference from the
observed motion, which is why all models here are restricted to the first two frames.

\paragraph{Evaluation.}
We use \DevMulti{} (\cref{sec:multi,tab:sets}): two to four objects, the target's coupling $+1$, $0$ or $-1$.
For couplings outside the training values we re-simulated every group with the target's coupling set to $0$, $-1.5$,
$-0.5$ and $+1.5$ and the other objects unchanged. When an object left the frame at one of these couplings, new initial
positions and velocities were drawn for the same objects in the same field, up to 400 times. \etaextKept{} groups kept
their original start, \etaextRedrawn{} were redrawn and \etaextDropped{} were dropped, leaving \etaextValid. Every model
observes frames 0--1 and predicts at least to frame 47; positions are compared on the same 23 two-frame steps, frames 2--47,
after averaging per-frame predictions over each pair of frames, and all models are scored by the same code. We report the
target's TDS (\cref{eq:tds} over the pairs of members of each group), cross-talk (the other objects' predicted separation
divided by the target's; zero in the simulator) and the mean position error over all objects. Scores are computed per
group, averaged over the seeds of the field arm and then over groups; contrasts within a model use paired bootstrap
intervals over groups (10{,}000 resamples). These numbers are not comparable with \cref{tab:multi} or \cref{sec:confirm},
which use other frames and other predictors, and the two models differ in identity information, encoder and adaptation, so
comparisons are made within each model only.

\paragraph{Results.}
Without the field, neither model tells the twins apart from a two-frame start (\cref{tab:transfer}): the plain models score
a target TDS of \tdsOjA{} (ObjectJEPA) and \tdsCjA{} (C-JEPA), close to the \tdsCV{} of continuing the first two frames at
constant velocity, and telling them the couplings changes nothing (coupling-only minus plain: \dOjEA{}~\dOjEAci{} and
\dCjEA{}~\dCjEAci{}). With the field read from probe videos with 24 probes per species, the same models score \tdsOjBf{} and
\tdsCjBf{}, \dOjBfE{}~\dOjBfEci{} and \dCjBfE{}~\dCjBfEci{} above the coupling-only arm, and their position error falls from
\peOjE{} to \peOjBf{} and from \peCjE{} to \peCjBf{}. The read maps come close to the true field, which scores
\dOjBtBf{}~\dOjBtBfci{} and \dCjBtBf{}~\dCjBtBfci{} higher. In ObjectJEPA, which receives object identity from the masks,
the predicted trajectories of the other objects barely change (cross-talk \xtOjBf{}). In C-JEPA, which must find and track the objects, they still change (\xtCjBf{}). Even the true field scores only \tdsCjBt{} there, so the read maps are not what limits it. We did not test whether object tracking does. With 6 probes per species, maps completed by the reader score \tdsOjBr{} and \tdsCjBr{}, against \tdsOjBs{} and
\tdsCjBs{} for the spline through the probes alone (differences \dOjBrBs{}~\dOjBrBsci{} and \dCjBrBs{}~\dCjBrBsci{};
position error \dpeOjBrBs{}~\dpeOjBrBsci{} and \dpeCjBrBs{}~\dpeCjBrBsci{}). The reader, trained once on probe
measurements of other fields, thus improves a predictor it was never trained with where it has sites to fill, clearly in
ObjectJEPA; in C-JEPA the interval of the gain in TDS includes zero, while position error falls. The three seeds of the field arm agree
closely in ObjectJEPA (24 probes: \tdsSeedsOjBf{}) and less so in C-JEPA (\tdsSeedsCjBf{}). At couplings outside the training values the field arm with 24-probe maps scores \utdsOjBf{} and \utdsCjBf{}
(true field \utdsOjBt{} and \utdsCjBt{}), against \utdsOjA{} and \utdsCjA{} for the plain models.

\begin{table}[t]
\centering\footnotesize
\caption{\textbf{Several objects: the probe-video field in object-centric world models} (development experiment;
coupling twins with two to four objects). Every model sees frames 0--1 and is scored on frames 2--47. Plain: the model as
published; coupling only: the interface without the field; field: couplings and the field, read from probe videos or
true. With 24 probes per species every lattice site is measured; with 6 the reader fills the other 18 sites of each
species, or a spline through the 6 probes is used instead. Plain and coupling only: one seed; field: three predictor
seeds, each with its own reader seed. Left: the 120 groups of \cref{sec:multi} (target couplings $+1,0,-1$); cross-talk
is the other objects' predicted separation over the target's (truth 0); position error in world units (disc radius
0.05). Right: target TDS at couplings outside the training values ($0$ against $-1.5$, $-0.5$ and $+1.5$, all pairs;
\etaextValid{} groups). Below: differences in target TDS, paired over groups, with 95\% bootstrap intervals. \cjnote}
\label{tab:transfer}
\begin{tabular}{llcccc}
\toprule
 & & \multicolumn{3}{c}{training couplings} & other couplings \\
\cmidrule(lr){3-5}\cmidrule(lr){6-6}
model & arm & target TDS & cross-talk & position error & target TDS \\
\midrule
ObjectJEPA & plain (as published) & \tdsOjA & \xtOjA & \peOjA & \utdsOjA \\
 & coupling only & \tdsOjE & \xtOjE & \peOjE & \utdsOjE \\
 & field: probe video, 24 probes & \tdsOjBf & \xtOjBf & \peOjBf & \utdsOjBf \\
 & field: probe video, 6 probes, reader & \tdsOjBr & \xtOjBr & \peOjBr & -- \\
 & field: probe video, 6 probes, spline only & \tdsOjBs & \xtOjBs & \peOjBs & -- \\
 & field: true & \tdsOjBt & \xtOjBt & \peOjBt & \utdsOjBt \\
\midrule
C-JEPA & plain (as published) & \tdsCjA & \xtCjA & \peCjA & \utdsCjA \\
 & coupling only & \tdsCjE & \xtCjE & \peCjE & \utdsCjE \\
 & field: probe video, 24 probes & \tdsCjBf & \xtCjBf & \peCjBf & \utdsCjBf \\
 & field: probe video, 6 probes, reader & \tdsCjBr & \xtCjBr & \peCjBr & -- \\
 & field: probe video, 6 probes, spline only & \tdsCjBs & \xtCjBs & \peCjBs & -- \\
 & field: true & \tdsCjBt & \xtCjBt & \peCjBt & \utdsCjBt \\
\midrule
reference & constant velocity from frames 0--1 & \tdsCV & \ensuremath{0.000} & \peCV & -- \\
\bottomrule
\end{tabular}

\vspace{6pt}
\setlength{\tabcolsep}{2.5pt}
\begin{tabular}{lcccc}
\toprule
 & \multicolumn{2}{c}{ObjectJEPA} & \multicolumn{2}{c}{C-JEPA} \\
\cmidrule(lr){2-3}\cmidrule(lr){4-5}
difference in target TDS & training & other & training & other \\
\midrule
field, 24 probes $-$ plain & \dOjBfA\ \dOjBfAci & \udOjBfA\ \udOjBfAci & \dCjBfA\ \dCjBfAci & \udCjBfA\ \udCjBfAci \\
field, 24 probes $-$ coupling only & \dOjBfE\ \dOjBfEci & \udOjBfE\ \udOjBfEci & \dCjBfE\ \dCjBfEci & \udCjBfE\ \udCjBfEci \\
coupling only $-$ plain & \dOjEA\ \dOjEAci & \udOjEA\ \udOjEAci & \dCjEA\ \dCjEAci & \udCjEA\ \udCjEAci \\
6 probes: reader $-$ spline & \dOjBrBs\ \dOjBrBsci & -- & \dCjBrBs\ \dCjBrBsci & -- \\
true field $-$ 24 probes & \dOjBtBf\ \dOjBtBfci & \udOjBtBf\ \udOjBtBfci & \dCjBtBf\ \dCjBtBfci & \udCjBtBf\ \udCjBtBfci \\
\bottomrule
\end{tabular}
\end{table}

\section{Confirmatory evaluation: protocol, deviations and complete results}
\label{app:confirm}

\paragraph{Freeze.}
An older sealed set of point-source queries at $-0.5$, from an earlier pilot that is not part of this paper, was not
opened. The protocol (revision 2) was first frozen on 3 December 2026 at 05:21 UTC together with the code and 31 checkpoints, data files and
configurations,
including the three predictors, the three augmented readers, the learned-composition predictors, the end-to-end models, the
reader ablations, the linear prior, the position head and the encoder. That freeze was voided at 05:27 UTC, before any
confirmatory data existed (deviation 1 below), and the protocol was frozen again with the corrected code. All other files were unchanged.

\paragraph{Methods.}
The main method \armD{} is the pipeline of \cref{sec:method}: the masked-probe reader with affine augmentation and the gate (not
applied to a species with fewer than four visible probes), the law, and the 20k-update predictor; reader and predictor seeds
1--3 are paired. Its controls form the two-by-two design of \cref{tab:twobytwo}. \armC{} uses \armD{}'s reader and gate with the
learned-composition predictor of \cref{sec:copy}. \armA{} and \armB{} are new: a reader and a predictor trained together from scratch
for 20k updates with the predictor's training losses only, with no probe-reconstruction term and no field labels; \armB{} composes
the reader's two maps by the law, \armA{} hands both maps and the coupling to the predictor. Their reader input in training is
simulated probe measurements, with tracker-level noise, of the fields of the 4,000 predictor-training groups; at evaluation
they read tracked measurements like every other arm. Because \armD{}'s reader was trained
on about thirteen times as many fields, \armDs{} retrains \armD{}'s reader with its own recipe on exactly the 4,929 non-zero fields
that \armA{} and \armB{} see. The protocol also fixed a fallback: if at least two of \armB{}'s three seeds scored below 0.2
TDS on the development set, P2 would use \armBp{} instead. \armBp{} starts from \armD{}'s reader and predictor of the same
seed and continues training both for 5,000 updates with the predictor's training losses alone (the \emph{query loss}; in the main text, the prediction loss), at a constant learning rate of
$3\times10^{-4}$ and without the gate. The remaining arms are \armD{}
without the gate, without affine augmentation and reading each species from its own probes only; the spline, the linear
prior and the Gaussian process with the hyperparameters chosen during development; the end-to-end baseline (three seeds);
and the predictor given true maps.

\begin{table}[h]
\centering\footnotesize\setlength{\tabcolsep}{4pt}
\caption{\textbf{The two-by-two design.} Rows: the reader is trained through the query loss only (\textsc{Joint}) or on
the probes' own measurements (\textsc{Probe}). Columns: the predictor learns the combination from input channels
(\textsc{Learned}) or the maps are composed by the law (\textsc{Law}). \armDs{} is \armD{} with a reader trained on the
fields of the \textsc{Joint} arms; \armBp{} is the protocol's fallback for \armB{} in P2.}
\label{tab:twobytwo}
\begin{tabular}{lcc}
\toprule
reader & combination learned & law \\
\midrule
\textsc{Joint} & \armA{} & \armB{}; fallback \armBp{} \\
\textsc{Probe} & \armC{} & \armD{} (main); \armDs{} \\
\bottomrule
\end{tabular}
\end{table}

\paragraph{Data.}
The three test sets of \cref{tab:sets}, \TestID{}, \TestFam{} and \TestCoup{}, 805 groups in all, were generated after the freeze, with the seeds
fixed in the protocol, and were rendered, tracked and evaluated by the frozen pipeline. The coupling $-0.5$ of \TestCoup{} lies
between the training couplings $-1$ and $0$; the protocol therefore moved it from the primary test of H1, which is about
couplings outside the training range, to the secondary analyses.

\paragraph{Primary tests and decision rules.}
\Cref{tab:primary} lists the four tests. TDS is the ratio of \cref{eq:tds}. For each group the numerator and the denominator
are first averaged over the three seeds; resamples draw parent fields, so that groups built on the same field are drawn
together (10,000 resamples). The four tests form one Holm family \citep{holm1979} at level 0.05. A test passes if its adjusted interval
lies above the null and, for P1--P3, at least two of the three same-seed differences have the predicted sign. P2 uses the
integrator's ADE and not physical closure, which is a ratio of means that a few fields can dominate. A
pre-specified physical-fidelity criterion calls maps physical only where the lower bound of their physical closure exceeds
0.5; the threshold is a choice of the protocol, not a general definition of physical validity.

\begin{table}[h]
\centering\footnotesize\setlength{\tabcolsep}{2.2pt}
\caption{\textbf{Primary tests of the confirmatory evaluation.} Intervals are 95\% parent-field bootstrap intervals and
their Holm step-down adjustments (10,000 resamples). Seeds are the three same-seed estimates. Every $p$-value is at the
bootstrap floor of $1/10{,}001$ ($4\times10^{-4}$ after adjustment). P2 compares integrator ADE, where larger is worse.}
\label{tab:primary}
\begin{tabular}{llllccl}
\toprule
test & data & statistic & estimate & 95\% interval & adjusted interval & seeds 1\,/\,2\,/\,3 \\
\midrule
P1 & \makecell[l]{\TestCoup{}, $\eta=\pm1.5$\\(150 groups), 24 probes} & \makecell[l]{TDS: \armD{} $-$\\\armC{}} & 0.418 & [0.362, 0.476] & [0.347, 0.494] & 0.421\,/\,0.415\,/\,0.417 \\
P2 & \makecell[l]{\TestID{} single-object\\(300 groups), 24 probes} & \makecell[l]{integrator ADE:\\\armBp{} $-$ \armD{}} & 4.34 & [3.85, 4.93] & [3.75, 5.07] & 1.12\,/\,2.65\,/\,9.26 \\
P3 & \makecell[l]{\TestID{} single-object\\(300 groups), 6 probes} & \makecell[l]{TDS: \armD{} $-$\\spline} & 0.368 & [0.310, 0.427] & [0.303, 0.437] & 0.372\,/\,0.386\,/\,0.347 \\
P4 & \makecell[l]{\TestID{} single-object\\(300 groups), true map} & $\TDS>0.4$ & 0.528 & [0.497, 0.556] & [0.497, 0.556] & 0.541\,/\,0.517\,/\,0.526 \\
\bottomrule
\end{tabular}

\end{table}

\paragraph{Choices made after seeing development results.}
The protocol records the following. The masked-probe reader, the gate, affine augmentation and the rule that disables the gate for a
species with fewer than four visible probes were chosen after seeing development results. \armA{}, \armB{}, \armBp{}, \armDs{} and the
gate's enabling rule had no results on real data at the freeze. The strong-field outlier of \cref{sec:sparse} was not fixed. The predictor neither uses the field along the path nor binds fields to objects, so that only single-object
claims are made. The reader is trained on simulated and evaluated on tracked measurements. Before the freeze, and
after seeing development results, the primary test of H1 was restricted to $\eta=\pm1.5$ (the coupling $-0.5$ lies inside
\armC{}'s training range and became a secondary analysis), and the calibration analysis of \armBp{} was added.
The protocol had gone through earlier drafts that were never frozen. The present main method, P4 and \armDs{} entered in
those revisions, also after development results had been seen.

\paragraph{Expectations recorded in the protocol.}
The protocol also recorded expectations, which were not tests. \armB{} was expected to train, to score close to \armD{} at the
training couplings and above \armC{} outside them, and to have a physical closure below 0.5 that the calibration would
raise, but not to \armD{}'s level. It did not train. \armD{}'s advantage over \armC{} was expected to be clearly smaller at
$-0.5$ than at $\pm1.5$. It was not.

\paragraph{Execution.}
The run used four RTX 4090 GPUs. Training \armA{} and \armB{} (three seeds each, 20k updates), \armDs{} (three seeds) and
\armBp{} (three seeds, 5,000 updates), and rendering and tracking the confirmatory data, took 15.2 GPU-hours, within the
protocol's cap of 60. On the development set \armB{}'s three seeds scored $-0.0011$, $0.0000$ and $-0.0006$ TDS with 24
probes per species, below the threshold of 0.2, so \armBp{} was trained and used in P2 and \armB{} was not part of the
confirmatory run. \armB{} was evaluated on \TestID{} and \TestCoup{} later (\cref{app:posthoc}). The evaluation was run once.

\subsection{Secondary analyses in full}
\label{sec:confirm-secondary}

The protocol lists secondary analyses to be reported without a pass or fail decision. We report them without correction for
multiplicity; \cref{tab:confirm} collects the main numbers and \cref{app:confirm} the complete tables.

\paragraph{Couplings: learned composition fails inside the training range too.}
On \TestCoup{} (\cref{fig:confirm}b), the advantage of \armD{} over \armC{} is as large at $-0.5$ as at $-1.5$ (0.472 $[0.391,0.555]$ and 0.475 $[0.393,0.561]$) and smaller at $+1.5$
(0.359 $[0.284,0.435]$). The coupling $-0.5$ is unseen but lies inside the range of \armC{}'s training couplings, so \armC{}'s failure is not
limited to training-range extrapolation: \armC{} scores 0.095 at $-0.5$. Even at its training couplings \armC{} is uneven: on \TestID{} it scores 0.038 at
$\eta=-1$, 0.322 at 0, 0.280 at 0.5 and 0.148 at 1, against 0.479, 0.570, 0.508 and 0.507 for \armD{} (\cref{app:confirm}). The
protocol had recorded the expectation that the gap would be clearly smaller at $-0.5$ than at $\pm1.5$; it was not.

\paragraph{Couplings and the design factor.}
The design factor is the same at $-0.5$ and $+1.5$ ($V=5$) and largest at $-1.5$ ($V=17$). With 24 probes per species, \armD{}'s maps
are close to the truth at all three couplings, and the differences between couplings are the predictor's: with true maps it
scores 0.474, 0.585 and 0.484 at $-1.5$, $-0.5$ and $+1.5$, close to \armD{}'s 0.439, 0.567 and 0.470. At $\pm1.5$ the composed field
is stronger than at $-0.5$ and the predictor responds less than proportionally to strong maps (\cref{sec:predictor}). With six
probes per species, where reading errors matter, \armD{} keeps 0.216, 0.439 and 0.321, and the physical closure of its maps, which
does not involve the predictor, is $-0.326$ $[-1.612,0.360]$, 0.638 $[0.549,0.712]$ and 0.542 $[0.455,0.616]$ (24 probes per
species: 0.794, 0.901 and 0.837; \cref{tab:conf-eta-phys}). The coupling with the largest design factor is the hardest, as
predicted. The two couplings with $V=5$ are not equal: $+1.5$ is somewhat worse than $-0.5$ (overlapping intervals), the
direction the full decomposition of \cref{eq:decomp} predicts when the charged map is harder to read than the neutral one, as
it was on development data (\cref{sec:design-wm}). The decomposition itself has not been computed on these data. At $-1.5$
with six probes per species the closure is dominated by a few fields and depends on the gate (0.147 without it).

\paragraph{Sparse reading and its ablations.}
On \TestID{} (new fields from the training families) the masked-probe reader keeps most of the control as probes are removed (\cref{fig:confirm}c; all densities in \cref{app:confirm}). With six probes per species it scores 0.407, against 0.039 for the spline, 0.200 for the linear prior and
0.103 for the Gaussian process. Physical closure separates the readers in the same way: with
six probes per species it is 0.535 $[0.432,0.617]$ for \armD{}, $-0.479$ for the spline, 0.189 for the linear prior and 0.110 for
the Gaussian process. By this criterion, \armD{}'s maps count as physical with 24 probes per species (0.893 $[0.871,0.912]$) but
not with six, whose lower bound is below 0.5; with two per species nothing is physical (\armD{}: 0.069 $[-0.057,0.176]$). The
ablations do not reproduce the development ordering everywhere. The gate changes little (0.407 against 0.415 TDS without it at
six per species; physical closure 0.535 in both). Affine augmentation, which helped on the development set, \emph{hurts} on
the training families of \TestID{} at sparse densities: without it the reader scores 0.425 and 0.218 at six and two per species,
with physical closures of 0.584 $[0.516,0.642]$ and 0.191, against 0.407, 0.165, 0.535 and 0.069 with it. Reading each species
from its own probes only is as good as reading both (0.413 at six per species), as on the development set.

\paragraph{Unseen field families.}
The advantage of P3 does not transfer to the three unseen families (\cref{tab:confirm}). Pooled over \TestFam{}, the gated reader scores
0.449, 0.306, 0.062 and $-0.085$ at 24, 12, 6 and 2 probes per species, against 0.447, 0.289, 0.087 and $-0.122$ for the
spline and 0.456, 0.293, 0.076 and 0.009 for the Gaussian process. On vortex and saddle fields the reader matches the spline
down to six probes per species and is ahead only at two (vortex 0.093 against $-0.071$; saddle 0.131 against 0.085). On
high-frequency smooth fields every reader fails once probes are sparser than 24 per species (\armD{}: $-0.046$, $-0.532$ and
$-0.437$ at 12, 6 and 2), and even with 24 the composed maps reach 0.318 against 0.451 with true maps. The learned prior helps
on fields like those it was trained on; on these three families it is no better than interpolation, as the
leave-one-family-out results of \cref{sec:sparse} anticipated. At no density do any reader's maps for these families meet
the physical-fidelity criterion (physical closure of \armD{}: 0.563 $[0.139,0.819]$ with 24 probes per species, $-0.488$ with
six), and the high-frequency smooth family remains hard even with true maps.

\paragraph{End-to-end conditioning.}
The end-to-end baseline responds to the probe video at the training couplings (0.105 $[0.062,0.146]$ on \TestID{} with 24 probes per
species; 0.195 at $\eta=0$ and 0.019 at $-1$) and is negative or near zero elsewhere: $-0.139$, $-0.021$ and $0.013$ at $-1.5$,
$-0.5$ and $+1.5$, and $-0.056$ with six probes per species on \TestID{}.

\paragraph{Several objects.}
The 100 multi-object coupling twins of \TestID{} confirm the failure of \cref{sec:multi}. Here TDS is computed over all objects, so
that motion of objects whose coupling did not change counts as error. With true maps in every slot the predictor scores $-0.324$ $[-0.408,-0.250]$, and 80\% of the non-target objects move between members by more than 0.05 scene units (one disc radius), where none should. \armD{} behaves the same ($-0.327$; 0.78), although its composed maps are physically valid in these scenes: the
integrator, which moves each object with its own map, gives a physical closure of 0.930 $[0.918,0.942]$. The failure is the
predictor's. \armC{} and the end-to-end baseline show little cross-talk (0.09 and 0.004)
because they barely respond to the coupling at all (TDS $-0.074$ and $-0.023$). The confirmatory data therefore support only
single-object claims, as stated in advance.

\paragraph{Tails.}
The worst tenth of the \TestID{} groups shows the same ordering as the means at 12 and six probes per species: the integrator's ADE
on them is 0.292 and 0.482 for \armD{}'s maps, against 0.797 and 1.553 for the spline (\cref{tab:conf-tails}). With two probes per
species the statistical priors have lighter tails than the reader (0.544 for the linear prior and 0.476 for the Gaussian
process, against 0.721), although \armD{}'s mean is better.

\subsection{The continuation arm of P2}
\label{app:continued}

\paragraph{What P2 tests.}
The protocol evaluated \armA{} and \armB{} on the development set only to choose between \armB{} and \armBp{} for P2. All six
runs show no field response, so P2 used \armBp{}. P2 therefore answers a narrower question than H2 as worded. It does not
ask whether a reader trained from scratch through the query loss reads physical maps. It asks whether the query loss
keeps maps physical once a reader produces them. Within 5,000 updates at a learning rate of $3\times10^{-4}$ it did not.
The maps became much worse than no field (physical closure $-17.6$). \armBp{} has no gate; against \armD{} without the gate,
the difference in integrator ADE is the same (4.34 $[3.85,4.93]$). \Cref{app:posthoc} repeats the continuation at a lower
learning rate and with the reader's probe loss.

\paragraph{The continued pipeline drifted as a whole.}
Within the 5,000 updates, reader and predictor changed together. The predictor of \armBp{} barely responds to true maps
any more: they lower the query's ADE from 0.290 with no field to 0.284, whereas \armD{}'s predictor goes from 0.291 to
0.168 with true maps and 0.172 with \armD{}'s maps. The maps of \armBp{} lower it to 0.276, more than true maps do (closure
inside the predictor 2.33 $[2.05,2.66]$), while moving objects far worse than no field under the integrator. The twin
difference score of the \armBp{} pipeline is 0.049 $[0.041,0.058]$, against 0.517 for \armD{}, and its predicted responses
are about a tenth of the true length (length ratio 0.12).

\paragraph{An affine change of units does not recover the maps.}
The query loss leaves the units of the maps free. The protocol therefore specifies a calibration. Per seed and species,
an affine map $x\mapsto Mx+c$ from the reader's maps to the true maps is fitted on \Dev{} (24 probes per species;
ordinary least squares with all grid points weighted equally). It is applied unchanged to the maps of \TestID{}, which
are then integrated again. \armD{}
and \armD{} without the gate are calibrated in the same way as controls (\cref{tab:conf-calib}). Most of the integrator
error of \armBp{} is affine: the calibration lowers its ADE from 4.38 to 0.420. What remains is still worse than
integrating no field (0.243; physical closure $-0.756$ $[-0.901,-0.630]$). It is also worse than the calibrated maps of
\armD{} by 0.368 $[0.345,0.394]$ and those of \armD{} without the gate by 0.316 $[0.294,0.341]$, in all three seeds. The
calibration is not neutral for maps that are already in physical units: it raises \armD{}'s ADE from 0.033 to 0.052 and
that of \armD{} without the gate from 0.038 to 0.105 (physical closures 0.813 and 0.590).

\begin{table}[h]
\centering\scriptsize\setlength{\tabcolsep}{3.5pt}
\caption{\textbf{Calibration of the continued arm} (protocol secondary analysis; \TestID{}, 300 single-object groups, 24
probes per species). Per seed and species, an affine map fitted on \Dev{} by least squares is applied to the \TestID{}
maps, which are then integrated. \emph{Archive}: the confirmatory evaluation; \emph{before} and \emph{after}: a CPU
re-run without and with the calibration. Physical-closure intervals are parent-field bootstrap intervals of the CPU runs
(10,000 resamples); the archive gives point estimates only. Paired differences are integrator ADE, positive when
\armBp{} is worse, with 95\% intervals and, after calibration, the three same-seed differences.}
\label{tab:conf-calib}
\begin{tabular}{lccccc}
\toprule
 & \multicolumn{3}{c}{integrator ADE} & \multicolumn{2}{c}{physical closure} \\
\cmidrule(lr){2-4}\cmidrule(lr){5-6}
method & archive & before & after & before & after \\
\midrule
\armBp{} & 4.377 & 4.376 & 0.420 & $-$17.618 [$-$20.170, $-$15.367] & $-$0.756 [$-$0.901, $-$0.630] \\
\armD{} (main) & 0.033 & 0.033 & 0.052 & 0.893 [0.871, 0.912] & 0.813 [0.783, 0.840] \\
\armD{}, no gate & 0.038 & 0.038 & 0.105 & 0.876 [0.821, 0.911] & 0.590 [0.526, 0.638] \\
\midrule
\multicolumn{6}{l}{\emph{no field: 0.243; true map: 0.008}} \\
\midrule
paired difference & \multicolumn{2}{c}{archive} & before & \multicolumn{2}{c}{after (seeds 1\,/\,2\,/\,3)} \\
\midrule
\armBp{} $-$ \armD{} & \multicolumn{2}{c}{4.34 [3.85, 4.93]} & 4.34 [3.85, 4.93] & \multicolumn{2}{c}{0.368 [0.345, 0.394]; 0.404\,/\,0.308\,/\,0.393} \\
\armBp{} $-$ \armD{}, no gate & \multicolumn{2}{c}{4.34 [3.85, 4.93]} & 4.34 [3.85, 4.93] & \multicolumn{2}{c}{0.316 [0.294, 0.341]; 0.355\,/\,0.261\,/\,0.332} \\
\bottomrule
\end{tabular}

\end{table}

\subsection{Deviations from the protocol}
\label{sec:confirm-deviations}
\begin{enumerate}[leftmargin=*]
  \item \emph{Voided first freeze.} \armB{}'s 300-step trial, the first step of the run, failed on the GPU: part of the reader's
  condition maps was on the GPU and part on the CPU, which the code's CPU tests could not detect. The fix moves every
  condition map to the training device before stacking (one line). \armA{}, \armB{}, \armBp{} and \armDs{} each passed a 300-step GPU trial, and the protocol, code and hashes were frozen again. No confirmatory data had been generated.
  \item \emph{Evaluation code made faster before any evaluation.} Profiling on the development set showed that the frozen
  evaluation code recomputed true-field diagnostics on every pass and would need more than a hundred hours in one process.
  As announced in the protocol, caching and parallel execution were changed: an unbounded shared
  cache of the diagnostics, computed in parallel, and evaluation of the arms in up to eight worker processes on four GPUs,
  merged in the original order. Training, data generation and rendering code were unchanged (checked with \texttt{git
  diff}). On small fixtures the patched code gives results identical to the frozen code in one process and within
  $1.1\times10^{-16}$ with three processes. A reproduction check on \Dev{} with the patched code, run before any other
  evaluation, gave TDS 0.5836, 0.5767, 0.5355 and 0.3388 and physical closures 0.9746, 0.9130, 0.7966 and 0.2576 at 24, 12,
  6 and 2 probes per species, against our earlier values of 0.584, 0.577, 0.535, 0.339 and 0.974, 0.912, 0.796, 0.257 (largest
  difference 0.0010; tolerance 0.005).
  \item \emph{Interrupted run.} The machine was shut down after the evaluation's main process had written its descriptive
  tables (per-arm summaries, paired comparisons and closures against the physical references) and before it wrote the table
  of primary tests and the physical-closure table. The primary tests had been computed on the same machine by the frozen
  test function on the same merged per-worker outputs, with the same seed (1) and number of resamples (10,000), in a
  separate process that skipped the descriptive tables. The physical-closure table was computed afterwards from the saved
  per-worker outputs with the frozen summary function, after recomputing its two integrator references (zero field and
  true map) with the frozen reference code. The recomputed reference summaries agree with those written by the main
  process to within $1.2\times10^{-7}$ over 5,982 numbers. The references' field diagnostics, which no closure uses, were
  not recomputed. Strata that the frozen tables do not separate (\TestID{}'s single-object groups by coupling and by cohort) were
  summarised with the same functions and seed.
  \item \emph{Secondary analysis computed afterwards.} The calibration of \armBp{} (\cref{tab:conf-calib}) was computed after the
  evaluation on a CPU with code written after the freeze, as the protocol anticipated. The tracked measurements of \Dev{}
  were not among the files copied back from the server, so \Dev{} was rendered and tracked again with the evaluation code. An identity check
  that we required before calibrating, but that the protocol does not specify, was relaxed after seeing its result, from
  exact reproduction of the archived P2 to agreement within 0.5\%.
  \item \emph{Secondary analyses not available.} The design-factor analysis with the full error decomposition on \TestCoup{} and the
  comparison of the gate with and without its enabling rule on \Dev{} are not reported. The interaction contrast (\armD{}$-$\armC{})$-$(\armB{}$-$\armA{})
  was not computed, because \armB{} was not part of the confirmatory run.
\end{enumerate}

\paragraph{Changes from version 1 of this preprint.}
Version 1 (arXiv:2612.07343v1) described the frozen protocol as having three primary tests. It has four. The missing test, P2
here, asks whether further training on the prediction loss alone keeps a reader's maps physical. It had passed, and it was
left out after the results were known. This version reports all four tests as one Holm family. The adjusted interval of P1
changes from $[0.350,0.491]$ to $[0.347,0.494]$. P2 and P3 of version 1 are P3 and P4 here. Version 1 also concluded that
the composition should be fixed by the law rather than learned. The control experiments of \cref{app:posthoc}, run after
version 1, show that it can be learned when the coupling multiplies the maps. The abstract and the conclusions have been
rewritten, and the trajectory-space study of version 1 is now in \cref{app:studyA}.

\subsection{Complete results}
\Cref{tab:conf-j2,tab:conf-coupling,tab:conf-eta-phys,tab:conf-u,tab:conf-multi,tab:conf-tails,tab:conf-secondary} give the confirmatory results by arm,
density, coupling and family. All are seed averages of the three paired seeds, with 95\% group-bootstrap intervals where
given; the paired comparisons resample parent fields. They are generated from the evaluation's output files by a script.

\begin{table}[p]
\centering\scriptsize\setlength{\tabcolsep}{3pt}
\caption{\textbf{\TestID{} single-object field twins} (300 groups) at 24, 12, 6 and 2 probes per species. The true map's TDS does not
depend on the density. Physical closure uses the parent-field bootstrap; values of magnitude above 10 are given without
intervals. \armC{}'s maps and integrator results are \armD{}'s.}
\label{tab:conf-j2}
\begin{tabular}{lcccc}
\toprule
method & 24 & 12 & 6 & 2 \\
\midrule
\multicolumn{5}{l}{\emph{TDS}} \\
true map & 0.528 [0.498, 0.556] & 0.528 [0.498, 0.556] & 0.528 [0.498, 0.556] & 0.528 [0.498, 0.556] \\
\armD{} (main) & 0.517 [0.487, 0.546] & 0.497 [0.462, 0.528] & 0.407 [0.364, 0.449] & 0.165 [0.113, 0.216] \\
\armDs{} & 0.514 [0.481, 0.544] & 0.489 [0.453, 0.522] & 0.396 [0.352, 0.438] & 0.156 [0.103, 0.207] \\
\armD{}, no gate & 0.513 [0.479, 0.544] & 0.496 [0.462, 0.528] & 0.415 [0.373, 0.455] & 0.165 [0.113, 0.216] \\
\armD{}, no affine aug. & 0.517 [0.486, 0.546] & 0.497 [0.463, 0.529] & 0.425 [0.385, 0.463] & 0.218 [0.170, 0.266] \\
\armD{}, own species only & 0.516 [0.484, 0.545] & 0.499 [0.466, 0.529] & 0.413 [0.372, 0.453] & 0.149 [0.096, 0.199] \\
\armC{} & 0.199 [0.160, 0.235] & 0.204 [0.166, 0.239] & 0.195 [0.158, 0.232] & 0.117 [0.078, 0.154] \\
\armA{} & $-$0.001 [$-$0.003, 0.001] & 0.000 [$-$0.002, 0.001] & $-$0.001 [$-$0.002, 0.001] & $-$0.002 [$-$0.003, 0.000] \\
spline & 0.514 [0.482, 0.544] & 0.405 [0.359, 0.448] & 0.039 [$-$0.031, 0.104] & $-$0.372 [$-$0.452, $-$0.296] \\
linear prior & 0.511 [0.477, 0.542] & 0.397 [0.356, 0.436] & 0.200 [0.154, 0.243] & 0.014 [$-$0.024, 0.049] \\
Gaussian process & 0.485 [0.449, 0.518] & 0.355 [0.312, 0.395] & 0.103 [0.060, 0.144] & $-$0.002 [$-$0.017, 0.011] \\
end-to-end & 0.105 [0.062, 0.146] & 0.024 [$-$0.013, 0.061] & $-$0.056 [$-$0.082, $-$0.030] & $-$0.041 [$-$0.054, $-$0.029] \\
\midrule
\multicolumn{5}{l}{\emph{integrator ADE (no field: 0.243; true map: 0.008)}} \\
\armD{} (main) & 0.033 & 0.062 & 0.118 & 0.227 \\
\armDs{} & 0.035 & 0.074 & 0.126 & 0.245 \\
\armD{}, no gate & 0.038 & 0.064 & 0.117 & 0.227 \\
\armD{}, no affine aug. & 0.036 & 0.059 & 0.106 & 0.198 \\
\armD{}, own species only & 0.033 & 0.065 & 0.111 & 0.238 \\
\armA{} & 33.49 & 32.08 & 21.93 & 23.61 \\
spline & 0.039 & 0.160 & 0.355 & 1.01 \\
linear prior & 0.039 & 0.123 & 0.199 & 0.261 \\
Gaussian process & 0.082 & 0.158 & 0.217 & 0.246 \\
\midrule
\multicolumn{5}{l}{\emph{physical closure $\Cphys$}} \\
\armD{} (main) & 0.893 [0.871, 0.912] & 0.771 [0.701, 0.826] & 0.535 [0.432, 0.617] & 0.069 [$-$0.057, 0.176] \\
\armDs{} & 0.887 [0.860, 0.909] & 0.720 [0.635, 0.786] & 0.497 [0.409, 0.570] & $-$0.009 [$-$0.182, 0.127] \\
\armD{}, no gate & 0.876 [0.821, 0.911] & 0.761 [0.698, 0.811] & 0.535 [0.432, 0.615] & 0.069 [$-$0.057, 0.176] \\
\armD{}, no affine aug. & 0.884 [0.847, 0.912] & 0.783 [0.719, 0.834] & 0.584 [0.516, 0.642] & 0.191 [0.106, 0.270] \\
\armD{}, own species only & 0.894 [0.873, 0.912] & 0.757 [0.669, 0.817] & 0.563 [0.494, 0.623] & 0.021 [$-$0.165, 0.180] \\
\armA{} & $-$141.7 & $-$135.7 & $-$92.4 & $-$99.6 \\
spline & 0.868 [0.796, 0.912] & 0.353 [0.138, 0.508] & $-$0.479 [$-$0.836, $-$0.206] & $-$3.254 [$-$4.443, $-$2.364] \\
linear prior & 0.868 [0.808, 0.905] & 0.513 [0.438, 0.572] & 0.189 [0.098, 0.264] & $-$0.075 [$-$0.158, $-$0.011] \\
Gaussian process & 0.686 [0.617, 0.743] & 0.363 [0.279, 0.437] & 0.110 [0.052, 0.164] & $-$0.013 [$-$0.040, 0.008] \\
\bottomrule
\end{tabular}

\end{table}

\begin{table}[t]
\centering\footnotesize\setlength{\tabcolsep}{4pt}
\caption{\textbf{TDS by coupling.} \TestID{}: the 75 single-object field twins at each training coupling; \TestCoup{}: 75 at each
untrained coupling. \armC{} was trained at $\eta\in\{-1,0,0.5,1\}$.}
\label{tab:conf-coupling}
\begin{tabular}{lccccccc}
\toprule
 & \multicolumn{4}{c}{\TestID{}, training couplings} & \multicolumn{3}{c}{\TestCoup{}, untrained couplings} \\
\cmidrule(lr){2-5}\cmidrule(lr){6-8}
method & $-1$ & $0$ & $+0.5$ & $+1$ & $-1.5$ & $-0.5$ & $+1.5$ \\
\midrule
\multicolumn{8}{l}{\emph{24 probes per species}} \\
true map & 0.505 & 0.583 & 0.508 & 0.511 & 0.474 & 0.585 & 0.484 \\
\armD{} (main) & 0.479 & 0.570 & 0.508 & 0.507 & 0.439 & 0.567 & 0.470 \\
\armC{} & 0.038 & 0.322 & 0.280 & 0.148 & $-$0.036 & 0.095 & 0.112 \\
\armA{} & 0.001 & $-$0.001 & $-$0.002 & $-$0.001 & 0.000 & 0.002 & $-$0.002 \\
spline & 0.477 & 0.561 & 0.507 & 0.507 & 0.439 & 0.567 & 0.472 \\
linear prior & 0.458 & 0.568 & 0.505 & 0.507 & 0.439 & 0.568 & 0.470 \\
Gaussian process & 0.405 & 0.551 & 0.479 & 0.498 & 0.349 & 0.511 & 0.448 \\
end-to-end & 0.019 & 0.195 & 0.113 & 0.083 & $-$0.139 & $-$0.021 & 0.013 \\
\multicolumn{8}{l}{\emph{6 probes per species}} \\
\armD{} (main) & 0.369 & 0.454 & 0.386 & 0.416 & 0.216 & 0.439 & 0.321 \\
\armC{} & 0.054 & 0.297 & 0.255 & 0.169 & $-$0.036 & 0.097 & 0.091 \\
spline & $-$0.176 & $-$0.058 & 0.167 & 0.242 & $-$0.106 & $-$0.006 & 0.105 \\
linear prior & 0.090 & 0.201 & 0.195 & 0.317 & $-$0.081 & 0.172 & 0.215 \\
Gaussian process & $-$0.054 & 0.113 & 0.120 & 0.236 & $-$0.088 & 0.052 & 0.177 \\
end-to-end & $-$0.100 & $-$0.025 & $-$0.055 & $-$0.044 & $-$0.122 & $-$0.110 & $-$0.064 \\
\bottomrule
\end{tabular}

\end{table}

\begin{table}[t]
\centering\scriptsize\setlength{\tabcolsep}{4pt}
\caption{\textbf{Unseen field families} (\TestFam{}, TDS at 24, 12, 6 and 2 probes per species).}
\label{tab:conf-u}
\begin{tabular}{lcccc}
\toprule
method & 24 & 12 & 6 & 2 \\
\midrule
\multicolumn{5}{l}{\emph{vortex (60 groups)}} \\
true map & 0.543 & 0.543 & 0.543 & 0.543 \\
\armD{} (main) & 0.538 & 0.505 & 0.417 & 0.093 \\
\armDs{} & 0.538 & 0.487 & 0.377 & 0.112 \\
\armD{}, no gate & 0.538 & 0.485 & 0.387 & 0.093 \\
\armD{}, no affine aug. & 0.538 & 0.506 & 0.411 & $-$0.048 \\
\armC{} & 0.252 & 0.243 & 0.211 & 0.076 \\
spline & 0.538 & 0.506 & 0.416 & $-$0.071 \\
linear prior & 0.538 & 0.381 & 0.138 & 0.015 \\
Gaussian process & 0.534 & 0.409 & 0.185 & 0.011 \\
end-to-end & $-$0.019 & $-$0.109 & $-$0.183 & $-$0.085 \\
\multicolumn{5}{l}{\emph{saddle (60 groups)}} \\
true map & 0.509 & 0.509 & 0.509 & 0.509 \\
\armD{} (main) & 0.512 & 0.506 & 0.383 & 0.131 \\
\armDs{} & 0.512 & 0.499 & 0.353 & 0.138 \\
\armD{}, no gate & 0.512 & 0.506 & 0.350 & 0.131 \\
\armD{}, no affine aug. & 0.512 & 0.509 & 0.380 & $-$0.032 \\
\armC{} & 0.256 & 0.256 & 0.209 & 0.115 \\
spline & 0.512 & 0.509 & 0.391 & 0.085 \\
linear prior & 0.512 & 0.465 & 0.239 & 0.066 \\
Gaussian process & 0.504 & 0.458 & 0.236 & 0.025 \\
end-to-end & 0.091 & $-$0.062 & $-$0.120 & $-$0.058 \\
\multicolumn{5}{l}{\emph{high-frequency smooth (60 groups)}} \\
true map & 0.451 & 0.451 & 0.451 & 0.451 \\
\armD{} (main) & 0.318 & $-$0.046 & $-$0.532 & $-$0.437 \\
\armDs{} & 0.322 & $-$0.086 & $-$0.568 & $-$0.532 \\
\armD{}, no gate & 0.314 & $-$0.064 & $-$0.582 & $-$0.437 \\
\armD{}, no affine aug. & 0.318 & $-$0.081 & $-$0.523 & $-$0.509 \\
\armC{} & 0.202 & 0.037 & $-$0.278 & $-$0.271 \\
spline & 0.313 & $-$0.098 & $-$0.471 & $-$0.365 \\
linear prior & 0.320 & $-$0.101 & $-$0.454 & $-$0.304 \\
Gaussian process & 0.348 & 0.038 & $-$0.168 & $-$0.008 \\
end-to-end & $-$0.066 & $-$0.100 & $-$0.111 & $-$0.062 \\
\bottomrule
\end{tabular}

\end{table}

\begin{table}[t]
\centering\footnotesize\setlength{\tabcolsep}{4pt}
\caption{\textbf{Several objects} (\TestID{}, 100 coupling twins with two to four objects, 24 probes per species). TDS is computed
over all objects, so motion of objects whose coupling did not change counts as error. The cross-talk rate is the share of
non-target objects whose predicted trajectories differ between members by more than 0.05 scene units at some frame (0 in the truth). Coupling cosine: the cosine between the predicted and the true change.}
\label{tab:conf-multi}
\begin{tabular}{lccc}
\toprule
method & TDS (all objects) & cross-talk rate & coupling cosine \\
\midrule
true map & $-$0.324 [$-$0.408, $-$0.250] & 0.799 [0.737, 0.855] & 0.397 [0.362, 0.432] \\
\armD{} (main) & $-$0.327 [$-$0.411, $-$0.251] & 0.781 [0.718, 0.840] & 0.403 [0.368, 0.437] \\
spline & $-$0.327 [$-$0.411, $-$0.251] & 0.781 [0.718, 0.840] & 0.403 [0.368, 0.437] \\
\armC{} & $-$0.074 [$-$0.090, $-$0.061] & 0.092 [0.056, 0.134] & 0.015 [$-$0.013, 0.042] \\
\armA{} & $-$0.035 [$-$0.044, $-$0.029] & 0.020 [0.006, 0.036] & $-$0.015 [$-$0.047, 0.016] \\
end-to-end & $-$0.023 [$-$0.030, $-$0.018] & 0.004 [0.000, 0.010] & $-$0.002 [$-$0.008, 0.005] \\
\bottomrule
\end{tabular}

\end{table}

\begin{table}[t]
\centering\footnotesize\setlength{\tabcolsep}{4pt}
\caption{\textbf{Secondary paired comparisons} (parent-field bootstrap, 10,000 resamples, no multiplicity correction).}
\label{tab:conf-secondary}
\begin{tabular}{llccl}
\toprule
comparison & data (groups) & estimate & 95\% interval & seeds 1\,/\,2\,/\,3 \\
\midrule
\armD{} $-$ \armC{} & \TestCoup{}, $\eta=-1.5$ (75), 24 & 0.475 & [0.393, 0.561] & 0.471\,/\,0.487\,/\,0.467 \\
\armD{} $-$ \armC{} & \TestCoup{}, $\eta=-0.5$ (75), 24 & 0.472 & [0.391, 0.555] & 0.450\,/\,0.496\,/\,0.471 \\
\armD{} $-$ \armC{} & \TestCoup{}, $\eta=+1.5$ (75), 24 & 0.359 & [0.284, 0.435] & 0.369\,/\,0.342\,/\,0.365 \\
\bottomrule
\end{tabular}

\end{table}

\begin{table}[t]
\centering\footnotesize\setlength{\tabcolsep}{4pt}
\caption{\textbf{Physical closure by untrained coupling} (\TestCoup{}, 75 groups per coupling; parent-field bootstrap). It uses the
independent integrator and does not involve the predictor. Values of magnitude above 10 are rounded to one decimal.}
\label{tab:conf-eta-phys}
\begin{tabular}{lcccccc}
\toprule
 & \multicolumn{3}{c}{24 probes per species} & \multicolumn{3}{c}{6 probes per species} \\
\cmidrule(lr){2-4}\cmidrule(lr){5-7}
method & $-1.5$ & $-0.5$ & $+1.5$ & $-1.5$ & $-0.5$ & $+1.5$ \\
\midrule
\armD{} (main) & 0.794 & 0.901 & 0.837 & $-$0.326 & 0.638 & 0.542 \\
\armDs{} & 0.794 & 0.898 & 0.810 & 0.122 & 0.575 & 0.520 \\
\armD{}, no gate & 0.794 & 0.899 & 0.822 & 0.147 & 0.626 & 0.547 \\
\armD{}, no affine aug. & 0.794 & 0.902 & 0.837 & $-$0.057 & 0.641 & 0.569 \\
spline & 0.794 & 0.897 & 0.854 & $-$5.028 & $-$0.512 & $-$0.271 \\
linear prior & 0.794 & 0.891 & 0.837 & $-$0.611 & 0.128 & 0.373 \\
Gaussian process & 0.421 & 0.716 & 0.714 & $-$0.484 & 0.021 & 0.229 \\
\armA{} & $-$139.4 & $-$117.9 & $-$119.3 & $-$84.0 & $-$72.2 & $-$73.8 \\
\bottomrule
\end{tabular}

\end{table}

\begin{table}[t]
\centering\footnotesize\setlength{\tabcolsep}{4pt}
\caption{\textbf{Tails:} mean integrator ADE over the worst 10\% of single-object groups, at 24, 12, 6 and 2 probes per
species. Integrating no field gives a mean (not tail) ADE of 0.243 on \TestID{}.}
\label{tab:conf-tails}
\begin{tabular}{lcccc}
\toprule
method & 24 & 12 & 6 & 2 \\
\midrule
\multicolumn{5}{l}{\emph{\TestID{} single-object (300)}} \\
\armD{} (main) & 0.134 & 0.292 & 0.482 & 0.721 \\
\armDs{} & 0.145 & 0.358 & 0.479 & 0.830 \\
\armD{}, no gate & 0.175 & 0.293 & 0.473 & 0.721 \\
\armD{}, no affine aug. & 0.155 & 0.274 & 0.406 & 0.587 \\
\armD{}, own species only & 0.130 & 0.295 & 0.409 & 0.865 \\
spline & 0.193 & 0.797 & 1.55 & 4.85 \\
linear prior & 0.186 & 0.404 & 0.549 & 0.544 \\
Gaussian process & 0.352 & 0.526 & 0.496 & 0.476 \\
\armA{} & 56.72 & 55.42 & 45.40 & 50.36 \\
\multicolumn{5}{l}{\emph{\TestCoup{} (225)}} \\
\armD{} (main) & 0.189 & 0.233 & 0.864 & 0.808 \\
\armDs{} & 0.212 & 0.263 & 0.492 & 0.934 \\
\armD{}, no gate & 0.200 & 0.234 & 0.503 & 0.808 \\
\armD{}, no affine aug. & 0.188 & 0.233 & 0.723 & 0.917 \\
\armD{}, own species only & 0.197 & 0.300 & 0.552 & 1.02 \\
spline & 0.177 & 0.857 & 4.34 & 5.34 \\
linear prior & 0.192 & 0.551 & 0.818 & 0.518 \\
Gaussian process & 0.415 & 0.694 & 0.806 & 0.495 \\
\armA{} & 52.22 & 49.77 & 41.19 & 41.96 \\
\multicolumn{5}{l}{\emph{\TestFam{} (180)}} \\
\armD{} (main) & 0.728 & 1.39 & 1.48 & 0.749 \\
\armDs{} & 0.670 & 1.14 & 1.41 & 0.882 \\
\armD{}, no gate & 0.814 & 1.30 & 1.36 & 0.749 \\
\armD{}, no affine aug. & 0.728 & 1.49 & 1.65 & 0.828 \\
\armD{}, own species only & 0.756 & 1.56 & 1.86 & 0.840 \\
spline & 0.805 & 2.42 & 3.02 & 2.32 \\
linear prior & 0.731 & 1.24 & 1.13 & 0.504 \\
Gaussian process & 0.880 & 0.947 & 0.698 & 0.396 \\
\armA{} & 52.33 & 49.81 & 38.28 & 48.35 \\
\bottomrule
\end{tabular}

\end{table}

\section{Experiments added after the confirmatory evaluation}
\label{app:posthoc}

All experiments in this section were run after the confirmatory evaluation, when \TestID{} and \TestCoup{} had already been
evaluated. None of them is a test. For each experiment we wrote down, before running it, which claim it bears on and how
its result would be read; where such a reading rule was not met, we say so. Several experiments were designed in response
to results of others in this section. \NewSingle{} (120 single-object field twins)
and \NewMulti{} (120 coupling twins with two to four objects) were generated for this section with the generator settings
of \Dev{} and \DevMulti{} and new random seeds. Unless stated otherwise, predictors use the data (4,000 twin groups),
losses, optimiser, learning-rate schedule and weight averaging of \armD{}'s predictor, with three seeds. They are
evaluated with the maps of \armD{}'s reader and 24 probes per species. Intervals are 95\% bootstrap intervals from 10,000
resamples, of parent fields on \TestID{} and \TestCoup{} and of groups elsewhere. The experiments ran on a machine with four RTX
4090 GPUs, where one 20k-update predictor trains in about 1.1 hours on one GPU. The exception is \cref{app:order}, which ran on
the CPU of a laptop (14 cores, 24 GB) in 7 h 41 min.

\subsection{\armB{} on the confirmatory sets}
The three archived \armB{} models were evaluated with the frozen evaluation code on \TestID{} (300 single-object groups)
and \TestCoup{} (225 groups) with 24 probes per species. They score $-0.001$ $[-0.002,0.000]$ and $0.000$
$[-0.002,0.001]$, like \armA{} (\cref{tab:confirm}). A TDS near zero does not by itself show that a model does not respond:
a response of twice the true size in the right direction also scores zero. The length ratio of \cref{app:impl}, the
median over twins of the predicted response's length over the true one, is 0.054, 0.0003 and 0.038 for the three seeds
of \armB{} on \TestID{} and 0.054, 0.0003 and 0.042 on \TestCoup{}. For \armA{} in the confirmatory run it is 0.055
$[0.048,0.061]$ and 0.052 $[0.048,0.061]$, with direction cosines of 0.016 and 0.044. For \armD{} the length ratio is
0.831 and 0.837, and for true maps 0.834 and 0.833. The features of the test sets were generated again for this
evaluation; with them \armD{} reproduces its archived per-group scores on the first 20 groups of \TestID{} exactly.

\subsection{How the coupling enters the predictor}
\label{app:posthoc-forms}
Five predictors differ only in how the two maps and the coupling enter (\cref{tab:posthoc-compose}). All are trained with
true maps $\Hz$ and $\Ho$ for 20k updates. Where maps are combined by weights, they are combined in physical units and
the result is compressed as in \cref{sec:method}.
\begin{itemize}[leftmargin=*,itemsep=1pt,topsep=2pt]
  \item \emph{Input channels.} The network of \armC{}: both maps and each object's coupling, as a constant channel, are
  projected linearly and added at the input. \armC{} itself was trained on maps measured from simulated probes.
  \item \emph{Feature-wise modulation} \citep{arxiv170907871}. The same inputs, with two additions. Each object's two maps
  are projected to the predictor's width, then scaled and shifted channel by channel by a code of that object's coupling
  (a two-layer network). The mixing layer of every residual block is scaled and shifted by the sum of the objects' codes.
  All modulation layers start at zero.
  \item \emph{One weight per map, network of $\eta$.} The predictor receives the single map
  $w_0(\eta)\Hz+w_1(\eta)\Ho$, where a network with one hidden layer of 32 units gives both weights. Its last layer
  starts with zero weights and biases of 0.5, so that training starts at the plain average of the two maps.
  \item \emph{One weight per map, affine in $\eta$.} The same with $w_0=a_0+a_1\eta$ and $w_1=b_0+b_1\eta$, started at
  $a_0=b_0=0.5$ and $a_1=b_1=0$. The law is $a_0=1$, $a_1=-1$, $b_0=0$, $b_1=1$.
  \item \emph{Law.} The predictor of \armD{}, which receives $\He$ of \cref{eq:compose}.
\end{itemize}

\begin{table}[h]
\centering\scriptsize\setlength{\tabcolsep}{3.5pt}
\caption{\textbf{How the coupling enters the predictor: TDS by the query's coupling $\eta$} (24 probes per species, read
maps of \armD{}, three seeds). Column heads are values of $\eta$. \TestID{}: 300 groups, 75 per training coupling;
\TestCoup{}: 75 groups per coupling; $\pm1.5$ pools the 150 groups of the primary test P1, with 95\% intervals.}
\label{tab:posthoc-compose}
\begin{tabular}{lccccc@{\hskip 10pt}cccc}
\toprule
 & \multicolumn{5}{c}{\TestID{}} & \multicolumn{4}{c}{\TestCoup{}} \\
\cmidrule(lr){2-6}\cmidrule(lr){7-10}
how the coupling enters & all & $-1$ & $0$ & $0.5$ & $1$ & $-1.5$ & $-0.5$ & $+1.5$ & $\pm1.5$ \\
\midrule
input channels, trained on measured maps (\armC{}) & 0.199 & 0.038 & 0.322 & 0.280 & 0.148 & $-$0.036 & 0.095 & 0.112 & 0.037 [$-$0.024, 0.092] \\
input channels, trained on true maps & 0.210 & 0.053 & 0.335 & 0.290 & 0.152 & $-$0.037 & 0.099 & 0.115 & 0.038 [$-$0.024, 0.094] \\
\midrule
feature-wise modulation & 0.496 & 0.421 & 0.578 & 0.504 & 0.476 & 0.330 & 0.503 & 0.390 & 0.360 [0.305, 0.409] \\
one weight per map, network of $\eta$ & 0.524 & 0.477 & 0.575 & 0.514 & 0.523 & 0.436 & 0.584 & 0.473 & 0.454 [0.404, 0.500] \\
one weight per map, affine in $\eta$ & 0.527 & 0.478 & 0.575 & 0.519 & 0.533 & 0.451 & 0.582 & 0.479 & 0.465 [0.415, 0.510] \\
law (\armD{}) & 0.517 & 0.479 & 0.570 & 0.508 & 0.507 & 0.439 & 0.567 & 0.470 & 0.454 [0.403, 0.500] \\
\bottomrule
\end{tabular}

\end{table}

\begin{table}[h]
\centering\scriptsize\setlength{\tabcolsep}{3.5pt}
\caption{\textbf{Paired differences between the forms of \cref{tab:posthoc-compose}} (TDS, 95\% parent-field bootstrap
intervals).}
\label{tab:posthoc-compose-diff}
\begin{tabular}{lccc}
\toprule
difference in TDS & \TestID{} & $\eta=-0.5$ & $\eta=\pm1.5$ \\
\midrule
input channels: true maps $-$ measured maps & 0.011 [0.005, 0.016] & 0.004 [$-$0.014, 0.021] & 0.001 [$-$0.006, 0.009] \\
input channels (true maps) $-$ law & $-$0.307 [$-$0.340, $-$0.276] & $-$0.468 [$-$0.554, $-$0.385] & $-$0.417 [$-$0.475, $-$0.360] \\
feature-wise modulation $-$ law & $-$0.021 [$-$0.038, $-$0.004] & $-$0.064 [$-$0.097, $-$0.033] & $-$0.094 [$-$0.127, $-$0.062] \\
weights from a network $-$ law & 0.006 [$-$0.001, 0.014] & 0.017 [0.005, 0.031] & 0.000 [$-$0.013, 0.011] \\
affine weights $-$ law & 0.010 [0.004, 0.016] & 0.014 [0.003, 0.026] & 0.010 [0.004, 0.017] \\
feature-wise modulation $-$ input channels & 0.287 [0.257, 0.316] & 0.404 [0.331, 0.480] & 0.322 [0.272, 0.373] \\
feature-wise modulation $-$ affine weights & $-$0.031 [$-$0.049, $-$0.014] & $-$0.078 [$-$0.111, $-$0.047] & $-$0.105 [$-$0.139, $-$0.072] \\
\bottomrule
\end{tabular}

\end{table}

\begin{table}[h]
\centering\footnotesize\setlength{\tabcolsep}{5pt}
\caption{\textbf{Coefficients learned by the affine form}, $w_0=a_0+a_1\eta$ and $w_1=b_0+b_1\eta$, at the end of training,
divided by a common factor per seed (the least-squares multiple of the law's coefficients).}
\label{tab:posthoc-coef}
\begin{tabular}{lccccc}
\toprule
seed & $a_0$ & $a_1$ & $b_0$ & $b_1$ & common factor \\
\midrule
law & 1 & $-1$ & 0 & 1 & 1 \\
1 & 1.011 & $-$0.991 & 0.000 & 0.999 & 1.95 \\
2 & 1.016 & $-$0.990 & 0.002 & 0.994 & 2.10 \\
3 & 1.017 & $-$0.983 & $-$0.003 & 0.999 & 1.98 \\
\bottomrule
\end{tabular}

\end{table}

\paragraph{Results.}
The network of \armC{} scores the same whether it is trained on measured or on true maps (0.037 and 0.038 at $\pm1.5$;
\cref{tab:posthoc-compose-diff}). Before the run we wrote how to read this comparison. If the difference between this form and the affine form at
$\pm1.5$ had an interval below zero, \armC{}'s failure would come from the form of the combination and not from noise in
its training maps. The difference is $-0.427$ $[-0.485,-0.372]$. Feature-wise modulation is close to the law at the training couplings and
lower outside them, the second of the three outcomes that we had listed for it. Both forms with one weight
per map match the law. The affine coefficients are trained with ten times the network's learning rate. We had set in
advance that they count as converged if none changes by more than 0.05 over the last 2,000 updates; the largest change
is 0.016. They recover the law's values up to a common factor in every seed
(\cref{tab:posthoc-coef}); the largest deviation is 0.017. A common factor $c$ is equivalent to compressing the
law-composed map with $f_0/c$ in place of $f_0$, and the predictor, which is trained together with the coefficients,
adapts to that scale. The prediction loss therefore fixes the relative coefficients and not the factor. We did not
integrate the learned combinations with the independent integrator. On \Dev{} re-integrated at $\eta=-1.25$ and $+1.25$, the three seeds with input channels score $-0.109$ to $-0.090$ and
0.141 to 0.148. With feature-wise modulation they score 0.362 to 0.408 and 0.437 to 0.488. With weights from a network
they score 0.529 to 0.554 and 0.551 to 0.569, and with affine weights 0.543 to 0.566 and 0.551 to 0.572.

\subsection{Predictors given the tracked measurements}
These predictors receive what \armD{}'s reader receives: the launch measurements of the tracked probes. The measurements
are rasterised onto the predictor's grid and enter as input channels together with each object's coupling; there is no
reader and no law. One variant adds the feature-wise modulation of \cref{app:posthoc-forms}. \Cref{tab:posthoc-e2e} gives
the results. Before the runs we wrote how to read them. A score below half of \armD{}'s would support the claim that these models
do not learn to combine; a score above it would limit the claim to equal training budgets, or to input channels and
cross-attention. The comparison was fixed on the couplings that require combination for the 120k run and on \TestID{}
as a whole for the variant with feature-wise modulation. Both are below half. From 40k to 120k updates the model with input channels changes by
$0.019$ $[-0.006,0.043]$ on \TestID{} and by $-0.053$ $[-0.090,-0.019]$ at $\eta=\pm1.5$; its development score was flat
from about 70k updates. The development score of the variant with feature-wise modulation was still rising at 40k
updates, by 0.01 to 0.02 over the last 4,000 updates in each seed. Its row is therefore a result at twice the budget of
\armD{}'s predictor and not a converged one.

\begin{table}[h]
\centering\scriptsize\setlength{\tabcolsep}{3.5pt}
\caption{\textbf{Predictors given the tracked probe measurements as input}, without reader or law (TDS, three seeds, 95\%
intervals). Updates: length of training. $\eta=0$ and $\eta=-1$ are training couplings; a probe species demonstrates
the first and not the second. The columns under \TestCoup{} are values of $\eta$.}
\label{tab:posthoc-e2e}
\begin{tabular}{lccccccc}
\toprule
 & & \multicolumn{4}{c}{\TestID{}} & \multicolumn{2}{c}{\TestCoup{}} \\
\cmidrule(lr){3-6}\cmidrule(lr){7-8}
conditioning & updates & 24 probes & 6 probes & $\eta=0$ & $\eta=-1$ & $-0.5$ & $\pm1.5$ \\
\midrule
input channels & 40k & 0.155 [0.121, 0.186] & 0.089 & 0.267 & 0.073 & 0.087 & 0.018 [$-$0.041, 0.073] \\
input channels & 120k & 0.174 [0.130, 0.215] & -- & 0.361 & 0.018 & 0.096 & $-$0.035 [$-$0.110, 0.034] \\
feature-wise modulation & 40k & 0.228 [0.190, 0.264] & 0.132 & 0.346 & 0.104 & 0.140 & 0.044 [$-$0.004, 0.091] \\
\midrule
\armD{} (reader and law) & 20k & 0.517 [0.485, 0.546] & 0.407 & 0.570 & 0.479 & 0.567 & 0.454 [0.403, 0.500] \\
\bottomrule
\end{tabular}

\end{table}

\subsection{Continuing \armD{} with different losses}
\armBp{} continues the reader and the predictor of \armD{} for 5,000 updates on the query loss (\cref{app:continued}).
\Cref{tab:posthoc-continue} varies which losses reach the reader and the learning rate. The probe loss is the
masked-probe loss with which the reader was trained, on simulated measurements with tracker-level noise. When both
losses are used, the probe loss has a fixed weight of 2.35, the ratio of the two losses that we had measured before the
runs, or ten times that weight. No row uses
the gate, so the reference for physical closure is the first row and not the 0.945 $[0.868,0.997]$ of \armD{} with its
gate.

At $3\times10^{-4}$, the maps collapse only when the query loss reaches the reader alone. Adding the query loss to the
probe loss changes physical closure by $0.028$ $[-0.015,0.068]$. The continuation harms the reader even with the probe
loss alone (0.837 to 0.539) and the predictor even with the reader fixed (TDS 0.584 to 0.319). At $3\times10^{-5}$ the
prediction scores stay near 0.565. Against the probe loss, the query loss alone then lowers physical closure by 0.388
$[0.257,0.515]$ and raises closure inside the predictor by 0.107 $[0.064,0.156]$. We had required all three probe-loss
seeds to keep a physical closure of at least 0.77 for this comparison to be interpreted. Two did not (0.67 and 0.74), so
we report the numbers and draw no conclusion about joint against separate training.

\begin{table}[h]
\centering\scriptsize\setlength{\tabcolsep}{3.5pt}
\caption{\textbf{Continuing \armD{} for 5,000 updates} (three seeds; no gate). Query: the predictor's training losses.
Probe: the reader's masked-probe loss. $\Cpred$ and $\Cphys$ are the two closures of \cref{sec:setting}; a $\Cpred$ above 1
means that the maps lower the predictor's error more than true maps do.}
\label{tab:posthoc-continue}
\begin{tabular}{llccccccc}
\toprule
 & & \multicolumn{4}{c}{\Dev{}, 24 probes} & \multicolumn{2}{c}{\TestID{}, TDS} \\
\cmidrule(lr){3-6}\cmidrule(lr){7-8}
learning rate & losses that reach the reader & TDS & $\Cpred$ & $\Cphys$ & $\Cphys$, seeds 1\,/\,2\,/\,3 & 24 probes & 6 probes \\
\midrule
$3\times10^{-4}$ & none (reader fixed) & 0.319 & 0.99 & 0.837 [0.740, 0.902] & 0.87\,/\,0.82\,/\,0.83 & 0.343 & 0.290 \\
 & query (\armBp{}) & 0.060 & 2.92 & $-$18.3 [$-$22.2, $-$15.1] & $-$4.3\,/\,$-$10.6\,/\,$-$40.0 & 0.049 & 0.025 \\
 & probe & 0.193 & 0.88 & 0.539 [0.479, 0.593] & 0.53\,/\,0.51\,/\,0.58 & 0.210 & 0.104 \\
 & query and probe & 0.207 & 0.91 & 0.567 [0.499, 0.626] & 0.55\,/\,0.57\,/\,0.58 & 0.226 & 0.123 \\
 & query and probe, probe weight $\times10$ & 0.191 & 0.89 & 0.491 [0.361, 0.590] & 0.39\,/\,0.51\,/\,0.57 & 0.210 & 0.108 \\
\midrule
$3\times10^{-5}$ & query & 0.565 & 1.08 & 0.356 [0.221, 0.469] & 0.29\,/\,0.45\,/\,0.33 & 0.503 & 0.357 \\
 & probe & 0.566 & 0.97 & 0.744 [0.593, 0.846] & 0.82\,/\,0.67\,/\,0.74 & 0.496 & 0.407 \\
 & query and probe & 0.567 & 0.98 & 0.742 [0.588, 0.848] & 0.81\,/\,0.68\,/\,0.74 & 0.502 & 0.407 \\
\bottomrule
\end{tabular}

\end{table}

\paragraph{The reader's error at its own probes.}
The last column of \cref{tab:continue-main} compares the reader's output at the probes that it was given with their tracked
measurements. It is the sum of squared differences divided by the sum of squared measurements, in the compressed units of
\cref{sec:method}, over the 240 non-zero fields of \Dev{} with 24 probes per species. No field label enters. We added this check
last and had set no rule for reading it. The error is 0.004 $[0.004,0.005]$ before the continuation. After it the error is
0.052 $[0.047,0.058]$ with the query loss alone, 0.010 $[0.009,0.012]$ with the probe loss alone and 0.010
$[0.008,0.011]$ with both. In each seed the query loss leaves the larger error in at least 97.5\% of the fields. The
drift away from the field is thus visible here without any field label.

\subsection{Inverse readers on new data}
The three inverse readers of \cref{tab:inverse}, each with the predictor of its seed, were evaluated on \NewSingle{}
(\cref{tab:posthoc-inverse}). We had written that the development result would count as reproduced if the physical
closure of all three seeds stayed below zero. Seed 2 is at 0.022, so the rule was not met: the maps are no better than
no field, and not reliably worse.

\begin{table}[h]
\centering\footnotesize\setlength{\tabcolsep}{5pt}
\caption{\textbf{Inverse readers on \NewSingle{}} (120 groups, dense probe video, per seed, 95\% group bootstrap
intervals). The spline row differs between seeds only through the predictor.}
\label{tab:posthoc-inverse}
\begin{tabular}{lccc}
\toprule
source of the map (seed) & TDS & $\Cpred$ & $\Cphys$ \\
\midrule
inverse reader (1) & 0.264 & 0.576 [0.494, 0.650] & $-$0.065 [$-$0.311, 0.106] \\
inverse reader (2) & 0.268 & 0.582 [0.502, 0.656] & 0.022 [$-$0.079, 0.111] \\
inverse reader (3) & 0.305 & 0.668 [0.592, 0.744] & $-$0.286 [$-$0.543, $-$0.091] \\
\midrule
\armD{} (1) & 0.533 & 0.973 [0.929, 0.998] & 0.959 [0.934, 0.985] \\
\armD{} (2) & 0.520 & 0.980 [0.956, 0.997] & 0.961 [0.940, 0.986] \\
\armD{} (3) & 0.498 & 0.979 [0.939, 1.001] & 0.960 [0.936, 0.985] \\
\midrule
tracked probes and spline (1) & 0.546 & 0.989 [0.977, 1.000] & 0.938 [0.874, 0.980] \\
tracked probes and spline (2) & 0.525 & 0.987 [0.974, 0.997] & 0.938 [0.874, 0.980] \\
tracked probes and spline (3) & 0.503 & 0.985 [0.961, 1.001] & 0.938 [0.874, 0.980] \\
\bottomrule
\end{tabular}

\end{table}

\subsection{The order of training, in a version without video}
\label{app:order}
In the joint arms the reader and the predictor start together. The predictor first receives maps that say nothing about the
field and may learn to ignore them. The reader then gets no useful gradient. A similar problem is known from variational
autoencoders, whose decoder can learn to ignore the latent while the encoder lags behind \citep{arxiv190105534}. This
experiment asks whether the prediction loss teaches reading when the predictor already uses the field. It is a small version
of the task in which positions replace the video features. Its design follows a short pilot on part of the data.

\paragraph{Setup.}
The training data are 2,465 single-object field twins drawn at random from the training split, with 4,930 non-zero fields,
about as many as the joint arms see. None of these fields occurs in \Dev{}. The probes are simulated, 24 per species, and their
launch measurements receive tracker-level noise. The reader has the architecture and size of \armD{}'s (2.75M parameters). It
starts from random weights and has neither the gate nor the affine augmentation. A small convolutional network (0.29M
parameters) takes the predictor's place. It receives the law-composed map, the query's start and its initial velocity, and
predicts the query's positions in the 48 later frames. The prediction loss is the mean distance to the true positions, and the
predictor's map is set to zero in 10\% of the scenes. All runs use batches of 16 scenes, AdamW with a weight decay of 0.01, a
learning rate of $3\times10^{-4}$ after a warm-up of 200 updates, and three seeds.
\begin{itemize}[leftmargin=*,itemsep=1pt,topsep=2pt]
  \item \emph{Together from scratch.} Reader and predictor train together for 45,000 updates. In all other arms the reader
  trains for 40,000 updates.
  \item \emph{Predictor first.} The predictor is trained for 5,000 updates on true maps, after which it scores a TDS of 0.81 to
  0.82 with true maps. The reader is then trained through it. The predictor is either fixed or continues to train, at the
  reader's learning rate or at a tenth of it. In one arm with a fixed predictor, random probes are hidden from the reader, as in
  \armD{}'s training. In all other arms with a prediction loss the reader receives all 24 probes per species.
  \item \emph{Integrator in place of the predictor.} The integrator turns the composed map into positions, so that the prediction loss contains the known physics.
  \item \emph{Probe loss, no predictor.} The reader trains alone on its masked-probe loss.
\end{itemize}
Evaluation is on the 120 groups of \Dev{}, with simulated probe measurements and the same noise. $\Cphys$ uses the independent
integrator, as everywhere in this paper. Intervals come from 10,000 resamples of the groups.

\paragraph{Reading rule.}
The rule was written before the runs and refined while the first ones were training, before any result was seen. It
distinguishes four levels by the lower bounds of the 95\% intervals of a run. There is no response if TDS is not above zero. The run responds with wrong maps if TDS is above zero and $\Cphys$ is not. It reads part of the field if $\Cphys$ is
above zero but not above 0.5, and its maps are physical if $\Cphys$ is above 0.5, the criterion of the protocol. The order of
training would explain the result of the joint arms if every seed with a fixed predictor read at least part of the field and
every seed trained together from scratch showed no response.

\begin{table}[h]
\centering\scriptsize\setlength{\tabcolsep}{3.5pt}
\caption{\textbf{The order of training, in a version without video} (\Dev{}, 24 probes per species unless noted; seeds
1\,/\,2\,/\,3). TDS: of the positions that the predictor, or in the last two rows the integrator, gives for the reader's maps.
TDS, true maps: of the same predictor when it receives true maps. Probe error: as in \cref{tab:continue-main}; an output of
zero has an error of 1.}
\label{tab:order}
\begin{tabular}{lccccc}
\toprule
training of the reader & TDS & TDS, true maps & $\Cphys$ & $\Cphys$, 6 probes & probe error \\
\midrule
together from scratch & 0.07\,/\,0.07\,/\,0.06 & 0.02\,/\,$-$0.01\,/\,$-$0.02 & $-$5.63\,/\,$-$8.01\,/\,$-$8.31 & $-$5.71\,/\,$-$7.18\,/\,$-$8.55 & 3.15\,/\,4.06\,/\,3.67 \\
predictor first, both continue & 0.25\,/\,0.29\,/\,0.14 & 0.04\,/\,0.14\,/\,$-$0.05 & $-$2.74\,/\,$-$2.38\,/\,$-$6.50 & $-$1.50\,/\,$-$1.33\,/\,$-$11.3 & 1.98\,/\,1.83\,/\,3.19 \\
predictor first, both continue (a tenth of the rate) & 0.29\,/\,0.26\,/\,0.40 & 0.34\,/\,0.25\,/\,0.43 & $-$0.78\,/\,$-$0.82\,/\,$-$1.07 & $-$0.54\,/\,$-$1.70\,/\,$-$2.14 & 1.29\,/\,1.32\,/\,1.25 \\
\midrule
predictor first, then fixed & 0.22\,/\,0.18\,/\,0.22 & 0.81\,/\,0.82\,/\,0.81 & 0.21\,/\,0.20\,/\,0.24 & 0.09\,/\,0.02\,/\,0.08 & 0.96\,/\,0.95\,/\,0.98 \\
predictor first, then fixed; probes hidden at random & 0.22\,/\,0.18\,/\,0.19 & 0.81\,/\,0.82\,/\,0.81 & 0.20\,/\,0.18\,/\,0.18 & 0.18\,/\,0.11\,/\,0.15 & 0.99\,/\,0.98\,/\,0.98 \\
\midrule
integrator in place of the predictor & 0.24\,/\,0.27\,/\,0.19 & -- & 0.25\,/\,0.31\,/\,0.22 & 0.11\,/\,$-$0.07\,/\,0.03 & 0.90\,/\,0.92\,/\,0.95 \\
probe loss, no predictor & 0.54\,/\,0.67\,/\,0.60 & -- & 0.60\,/\,0.70\,/\,0.64 & 0.42\,/\,0.47\,/\,0.44 & 0.024\,/\,0.020\,/\,0.023 \\
\bottomrule
\end{tabular}

\end{table}

\begin{figure}[h]
\centering
\includegraphics[width=0.98\textwidth]{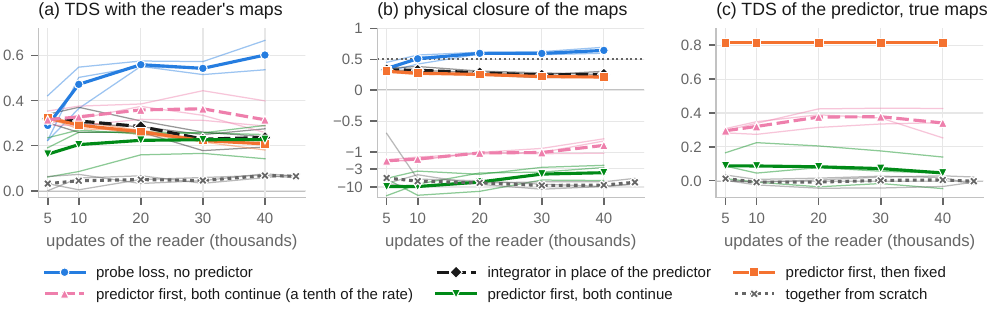}
\caption{\textbf{Learning curves of the experiment without video} (\Dev{}, 24 probes per species; thin: seeds, thick: their
mean). (a) TDS as in \cref{tab:order}. (b) Physical closure, on an axis that is logarithmic below $-1$; dotted: 0.5. (c) TDS of
the predictor when it receives true maps. The curves show averaged weights and start at 5,000 updates, because the averages of
five arms lag behind the training before that.}
\label{fig:order}
\end{figure}

\paragraph{Results.}
The first condition was met and the second was not (\cref{tab:order}). The pairs trained together from scratch respond weakly
(TDS 0.057 to 0.071, lower bounds 0.010 to 0.018), and their maps are far worse than no field. With a fixed predictor every seed
reads part of the field, but only a small part: $\Cphys$ is 0.201 to 0.235, with upper bounds of at most 0.307. Hiding random
probes does not help (0.175 to 0.205). The integrator in place of the predictor gives 0.218 to 0.307 (upper bounds at most
0.374). With the probe loss $\Cphys$ is 0.599 to 0.695, and one
of the three seeds meets the criterion of the protocol. The reader's error at its own probes agrees. It is 0.90 to 0.99 when the
prediction loss trains the reader through a fixed predictor or the integrator, close to that of an output of zero, and 0.02 with
the probe loss. Longer training does not close the gap (\cref{fig:order}b). With a fixed predictor and with the integrator,
$\Cphys$ is highest within the first 10,000 updates (0.29 to 0.38) and lower at the end. With the probe loss it is highest at the
end.

If the predictor continues to train, it loses most of its response to true maps (\cref{fig:order}c), and the maps end up worse
than no field in every seed. The predictions do not show this. At a tenth of the reader's learning rate their TDS is higher than
that of the fixed predictor in every seed. The two networks then adapt to each other rather than to the field. An affine
calibration as in \cref{app:continued} does not recover the maps either. Fitted on one half of the groups and applied to the
other, it leaves $\Cphys$ at 0.011 or below in every run without the probe loss, against 0.415 to 0.529 with it. This version has one
object per scene, no video features and a much smaller predictor, so it tests the order of training and not the world model.

\subsection{Object-centric world models}
\Cref{tab:posthoc-objects} repeats the main comparison of \cref{tab:transfer-main} on \NewMulti{} with the same frozen
models, one seed per arm. The field read from the probe video raises target TDS by 0.732 $[0.694,0.767]$ in ObjectJEPA
and by 0.317 $[0.286,0.350]$ in C-JEPA. Over the three seeds of ObjectJEPA's field arm the score is 0.767.

\begin{table}[h]
\centering\footnotesize\setlength{\tabcolsep}{5pt}
\caption{\textbf{Object-centric world models on \NewMulti{}} (120 coupling twins; one seed per arm). Cross-talk: the other
objects' predicted separation over the target's (truth 0).}
\label{tab:posthoc-objects}
\begin{tabular}{lcccc}
\toprule
 & \multicolumn{2}{c}{ObjectJEPA} & \multicolumn{2}{c}{C-JEPA} \\
\cmidrule(lr){2-3}\cmidrule(lr){4-5}
arm & target TDS & cross-talk & target TDS & cross-talk \\
\midrule
plain (as published) & 0.033 & 0.942 & $-$0.025 & 2.190 \\
couplings only & 0.035 & 0.960 & $-$0.026 & 1.371 \\
field read from probe video, 24 probes & 0.764 & 0.099 & 0.292 & 0.418 \\
true field & 0.768 & 0.098 & 0.296 & 0.424 \\
\bottomrule
\end{tabular}

\end{table}

\paragraph{The field along the path in C-JEPA.}
C-JEPA reads the field at its predicted positions after every roll-out step. In this check each object keeps the field value
of its starting position for the whole roll-out. Target TDS on \DevMulti{} does not fall (three seeds). With read maps
0.271 becomes 0.288, a difference of 0.017 $[0.006,0.027]$. With true maps 0.275 becomes 0.289, a difference of 0.014
$[0.003,0.025]$.

\paragraph{Learned combination in ObjectJEPA.}
In the field arm of \cref{sec:transfer} every token of an object receives its coupling and the law-composed
acceleration at its position. Two retrained arms replace the composed acceleration by the values of both maps at that
position, without and with the two products of the coupling with these values (\cref{tab:posthoc-objects-compose}; three
seeds each). The training clips were generated again for these runs, and a retrained law arm scores 0.771 on \DevMulti{},
against 0.777 for the archived model of the same seed. We had written that a paired interval below zero at untrained
couplings would show that the law's advantage is not specific to our predictor. With both maps the combination is
learned at the training couplings, at a cost of 0.028, and loses 0.115 at untrained couplings; with the products most of
this loss is recovered.

\begin{table}[h]
\centering\scriptsize\setlength{\tabcolsep}{3.5pt}
\caption{\textbf{Learned combination in ObjectJEPA} (target TDS with read maps, three seeds; differences with 95\% group
bootstrap intervals). Untrained couplings: the 74 re-simulated groups of \cref{tab:transfer-main}.}
\label{tab:posthoc-objects-compose}
\begin{tabular}{lcccccc}
\toprule
 & \multicolumn{2}{c}{training couplings} & \multicolumn{4}{c}{untrained couplings (74 groups)} \\
\cmidrule(lr){2-3}\cmidrule(lr){4-7}
condition on each object token & \DevMulti{} & \NewMulti{} & $-1.5$ & $-0.5$ & $+1.5$ & all pairs \\
\midrule
coupling and law-composed field & 0.773 & 0.767 & 0.643 & 0.561 & 0.559 & 0.620 \\
coupling and both maps & 0.746 & 0.739 & 0.491 & 0.413 & 0.451 & 0.505 \\
coupling, both maps and their products & 0.758 & 0.749 & 0.576 & 0.535 & 0.554 & 0.589 \\
\midrule
both maps $-$ law & \makecell{$-$0.028\\{}[$-$0.042, $-$0.014]} & \makecell{$-$0.028\\{}[$-$0.042, $-$0.015]} & \makecell{$-$0.153\\{}[$-$0.222, $-$0.094]} & \makecell{$-$0.148\\{}[$-$0.238, $-$0.071]} & \makecell{$-$0.108\\{}[$-$0.206, 0.020]} & \makecell{$-$0.115\\{}[$-$0.184, $-$0.037]} \\
with products $-$ law & \makecell{$-$0.015\\{}[$-$0.025, $-$0.006]} & \makecell{$-$0.018\\{}[$-$0.030, $-$0.007]} & \makecell{$-$0.067\\{}[$-$0.099, $-$0.038]} & \makecell{$-$0.026\\{}[$-$0.061, 0.005]} & \makecell{$-$0.005\\{}[$-$0.039, 0.026]} & \makecell{$-$0.031\\{}[$-$0.058, $-$0.007]} \\
with products $-$ both maps & \makecell{0.012\\{}[$-$0.002, 0.028]} & \makecell{0.010\\{}[$-$0.001, 0.021]} & \makecell{0.086\\{}[0.024, 0.156]} & \makecell{0.122\\{}[0.046, 0.208]} & \makecell{0.103\\{}[$-$0.017, 0.198]} & \makecell{0.084\\{}[0.010, 0.151]} \\
\bottomrule
\end{tabular}

\end{table}

\subsection{A general point tracker}
We replaced the hand-built tracker by CoTracker3 \citep{arxiv241011831} with its published offline weights, without
tuning and without retraining any part of the pipeline. The colour detector still gives the disc centres in the first
frame, which serve as query points; CoTracker3 follows them over the 12 frames of the launch fit. \Cref{tab:posthoc-tracker}
compares the two trackers on \Dev{} with 24 probes per species. CoTracker3 loses fewer probes, and the error of its
launch measurements is more than seven times larger. With them \armD{}'s TDS changes by $-0.022$ $[-0.038,-0.009]$, its closure
inside the predictor by $-0.029$ $[-0.053,-0.010]$ and its physical closure by $-0.136$ $[-0.258,-0.032]$. We had set a
drop in TDS of less than 0.05 as the condition for saying that prediction does not depend on the hand-built tracker.
With ideal tracking the spline maps have a physical closure of 0.978.

\begin{table}[h]
\centering\footnotesize\setlength{\tabcolsep}{5pt}
\caption{\textbf{Hand-built colour tracker and CoTracker3} (\Dev{}, 240 fields, 24 probes per species). A lost probe
gives no launch measurement. The launch-fit error is the difference between the fitted and the simulated launch
acceleration, in the compressed units of \cref{sec:method}.}
\label{tab:posthoc-tracker}
\begin{tabular}{lcc}
\toprule
 & colour tracker & CoTracker3 \\
\midrule
probes lost (of 11,520) & 61 & 13 \\
of the 61 probes lost by the colour tracker, recovered & -- & 48 \\
launch-fit error, standard deviation (compressed units) & 0.050 & 0.378 \\
$\Cphys$ of the spline maps & 0.976 & 0.814 \\
\midrule
\armD{}: TDS & 0.584 & 0.562 \\
\armD{}: $\Cpred$ & 0.995 & 0.966 \\
\armD{}: $\Cphys$ & 0.945 & 0.808 \\
\bottomrule
\end{tabular}

\end{table}

\subsection{The reader against the statistical priors}
The primary test P3 compares the reader with the spline. From the same confirmatory outputs, with six probes per species
on \TestID{}, \armD{} is 0.207 $[0.170,0.245]$ above the linear prior and 0.305 $[0.260,0.347]$ above the Gaussian
process.

\section{External models and code}
\label{app:assets}
\Cref{tab:assets} lists the models and code of others that this study used. The licences are those shown on each project's own
page between 30 September and 23 December 2026. We do not redistribute any of them.

\begin{table}[t]
\centering\footnotesize\setlength{\tabcolsep}{4pt}
\caption{\textbf{External models and code.}}
\label{tab:assets}
\begin{tabularx}{\linewidth}{@{}>{\raggedright\arraybackslash}p{0.3\linewidth}>{\raggedright\arraybackslash}p{0.17\linewidth}>{\raggedright\arraybackslash}p{0.29\linewidth}>{\raggedright\arraybackslash}X@{}}
\toprule
component and version & used for & source & licence shown \\
\midrule
V-JEPA 2.1 ViT-L \citep{arxiv260314482}, code \texttt{45d025f}, weights \texttt{vjepa2\_1\_vitl\_dist\_vitG\_384} & frozen video features of our predictors & github.com/facebookresearch/vjepa2 & code: MIT, three utility files Apache-2.0; weights: none shown separately \\[2pt]
V-JEPA 2 ViT-L \citep{arxiv250609985}, \texttt{vjepa2-vitl-fpc64-256} & object features of ObjectJEPA & huggingface.co/facebook & MIT \\[2pt]
C-JEPA \citep{nam2026cjepa}, code \texttt{412337d}, unmodified & object-centric model (\cref{sec:transfer}) & github.com/galilai-group/cjepa & none shown \\[2pt]
C-JEPA's slot-encoder checkpoint \texttt{clevrer\_videosaur\_model} & starting point of the slot encoder that we fine-tuned & huggingface.co/HazelNam/CJEPA & Apache-2.0 \\[2pt]
VideoSAUR \citep{zadaianchuk2023videosaur}, the copy in the C-JEPA repository & slot encoder of C-JEPA & github.com/martius-lab/videosaur & MIT \\[2pt]
DINOv2 ViT-S/14 \citep{oquab2024dinov2}, through VideoSAUR & image features of the slot encoder & github.com/facebookresearch/dinov2 & Apache-2.0 \\[2pt]
ObjectJEPA \citeyearpar{objectjepa2026}, code \texttt{a5bea35}, unmodified & object-centric model (\cref{sec:transfer}) & github.com/idrissa-gif/ObjectJEPA & code: MIT \\[2pt]
CoTracker3 \citep{arxiv241011831}, code \texttt{82e02e8}, weights \texttt{scaled\_offline} & general point tracker (\cref{app:posthoc}) & github.com/facebookresearch/co-tracker & code: mostly CC-BY-NC, parts MIT and Apache-2.0; weights: CC-BY-NC-4.0 \\
\bottomrule
\end{tabularx}
\end{table}

\clearpage
\pdfbookmark[0]{ICWM Paper Checklist}{checklist}
\section*{ICWM Paper Checklist}

\begin{enumerate}[leftmargin=*]

\item {\bf Claims}
    \item[] Question: Do the main claims made in the abstract and introduction accurately reflect the paper's contributions and scope?
    \item[] Answer: \answerYes{}
    \item[] Justification: The abstract and \cref{sec:intro} say which results are pre-registered and which are post hoc, and limit the claims to the synthetic setting and to the training schemes we tested.

\item {\bf Limitations}
    \item[] Question: Does the paper discuss the limitations of the work performed by the authors?
    \item[] Answer: \answerYes{}
    \item[] Justification: \Cref{sec:discussion} has a paragraph on limitations. It names the synthetic two-dimensional scenes, the static fields, the known law, the hand-built tracker and the missing advantage on unseen field families.

\item {\bf Theory assumptions and proofs}
    \item[] Question: For each theoretical result, does the paper provide the full set of assumptions and a complete (and correct) proof?
    \item[] Answer: \answerYes{}
    \item[] Justification: The derivations of the design factor and of the error of a composed map are in \cref{app:design}, and the proposition on read maps with its proof is in \cref{app:oracle}. Each states its assumptions.

    \item {\bf Experimental result reproducibility}
    \item[] Question: Does the paper fully disclose all the information needed to reproduce the main experimental results of the paper to the extent that it affects the main claims and/or conclusions of the paper (regardless of whether the code and data are provided or not)?
    \item[] Answer: \answerYes{}
    \item[] Justification: \Cref{app:impl} gives the generator, the architectures, the losses and the training settings, \cref{app:confirm} the protocol and its decision rules, and \cref{app:posthoc} the experiments added later.
    \item[] Guidelines:
    \begin{itemize}
        \item The answer NA means that the paper does not include experiments.
        \item If the paper includes experiments, a No answer to this question will not be perceived well by the reviewers: Making the paper reproducible is important, regardless of whether the code and data are provided or not.
        \item If the contribution is a dataset and/or model, the authors should describe the steps taken to make their results reproducible or verifiable.
        \item Depending on the contribution, reproducibility can be accomplished in various ways. For example, if the contribution is a novel architecture, describing the architecture fully might suffice, or if the contribution is a specific model and empirical evaluation, it may be necessary to either make it possible for others to replicate the model with the same dataset, or provide access to the model. In general. releasing code and data is often one good way to accomplish this, but reproducibility can also be provided via detailed instructions for how to replicate the results, access to a hosted model (e.g., in the case of a large language model), releasing of a model checkpoint, or other means that are appropriate to the research performed.
        \item While ICWM does not require releasing code, the conference does require all submissions to provide some reasonable avenue for reproducibility, which may depend on the nature of the contribution. For example
        \begin{enumerate}
            \item If the contribution is primarily a new algorithm, the paper should make it clear how to reproduce that algorithm.
            \item If the contribution is primarily a new model architecture, the paper should describe the architecture clearly and fully.
            \item If the contribution is a new model (e.g., a large language model), then there should either be a way to access this model for reproducing the results or a way to reproduce the model (e.g., with an open-source dataset or instructions for how to construct the dataset).
            \item We recognize that reproducibility may be tricky in some cases, in which case authors are welcome to describe the particular way they provide for reproducibility. In the case of closed-source models, it may be that access to the model is limited in some way (e.g., to registered users), but it should be possible for other researchers to have some path to reproducing or verifying the results.
        \end{enumerate}
    \end{itemize}

\item {\bf Open access to data and code}
    \item[] Question: Does the paper provide open access to the data and code, with sufficient instructions to faithfully reproduce the main experimental results, as described in supplemental material?
    \item[] Answer: \answerYes{}
    \item[] Justification: The code, the protocol and the result files are at \codeurl. The README gives the commands that rebuild the result tables, and the code generates the data and trains the models. Checkpoints, rendered videos and the code of Study A are not included.
    \item[] Guidelines:
    \begin{itemize}
        \item The answer NA means that paper does not include experiments requiring code.
        \item Please see the ICWM code and data submission guidelines (as published by the ICWM organizers) for more details.
        \item While we encourage the release of code and data, we understand that this might not be possible, so ``No'' is an acceptable answer. Papers cannot be rejected simply for not including code, unless this is central to the contribution (e.g., for a new open-source benchmark).
        \item The instructions should contain the exact command and environment needed to run to reproduce the results. See the ICWM code and data submission guidelines for more details.
        \item The authors should provide instructions on data access and preparation, including how to access the raw data, preprocessed data, intermediate data, and generated data, etc.
        \item The authors should provide scripts to reproduce all experimental results for the new proposed method and baselines. If only a subset of experiments are reproducible, they should state which ones are omitted from the script and why.
        \item Providing as much information as possible in supplemental material (appended to the paper) is recommended, but including URLs to data and code is permitted.
    \end{itemize}

\item {\bf Experimental setting/details}
    \item[] Question: Does the paper specify all the training and test details (e.g., data splits, hyperparameters, how they were chosen, type of optimizer, etc.) necessary to understand the results?
    \item[] Answer: \answerYes{}
    \item[] Justification: Data splits and training settings are in \cref{app:impl}. How the reader, the safeguards and the training lengths were chosen on development data is in \cref{app:dev}.

\item {\bf Experiment statistical significance}
    \item[] Question: Does the paper report error bars suitably and correctly defined or other appropriate information about the statistical significance of the experiments?
    \item[] Answer: \answerYes{}
    \item[] Justification: The main results have 95\% bootstrap intervals from 10,000 resamples of parent fields or groups. They use three training seeds unless the table or text says one. The four primary tests are adjusted together by Holm's method (\cref{sec:confirm}).

\item {\bf Experiments compute resources}
    \item[] Question: For each experiment, does the paper provide sufficient information on the computer resources (type of compute workers, memory, time of execution) needed to reproduce the experiments?
    \item[] Answer: \answerYes{}
    \item[] Justification: \Cref{app:confirm,app:posthoc} name the machines and give the measured times of the confirmatory run, of one predictor training and of the experiment without video. We do not report the total compute of development.

\item {\bf Code of ethics}
    \item[] Question: Does the research conducted in the paper conform, in every respect, with the ICWM Code of Ethics (as published by the ICWM organizers)?
    \item[] Answer: \answerNA{}
    \item[] Justification: On 3 January 2027 neither the ICWM website nor its LaTeX template linked to a Code of Ethics, so there was none for us to review. The study uses only simulated scenes and involves no people and no personal data.
    \item[] Guidelines:
    \begin{itemize}
        \item The answer NA means that the authors have not reviewed the ICWM Code of Ethics.
        \item If the authors answer No, they should explain the special circumstances that require a deviation from the Code of Ethics.
    \end{itemize}

\item {\bf Broader impacts}
    \item[] Question: Does the paper discuss both potential positive societal impacts and negative societal impacts of the work performed?
    \item[] Answer: \answerNA{}
    \item[] Justification: This is foundational work on synthetic two-dimensional scenes with simulated physics. We see no direct path to an application or to misuse.

\item {\bf Safeguards}
    \item[] Question: Does the paper describe safeguards that have been put in place for responsible release of data or models that have a high risk for misuse (e.g., pretrained language models, image generators, or scraped datasets)?
    \item[] Answer: \answerNA{}
    \item[] Justification: We release no model or dataset with a high risk of misuse.

\item {\bf Licenses for existing assets}
    \item[] Question: Are the creators or original owners of assets (e.g., code, data, models), used in the paper, properly credited and are the license and terms of use explicitly mentioned and properly respected?
    \item[] Answer: \answerYes{}
    \item[] Justification: \Cref{app:assets} lists the external models and code with version, source and licence. The C-JEPA code repository shows no licence; we used it unmodified and do not redistribute it.

\item {\bf New assets}
    \item[] Question: Are new assets introduced in the paper well documented and is the documentation provided alongside the assets?
    \item[] Answer: \answerYes{}
    \item[] Justification: The released code has an MIT licence and a README that describes its contents, the environment and what is missing.
    \item[] Guidelines:
    \begin{itemize}
        \item The answer NA means that the paper does not release new assets.
        \item Researchers should communicate the details of the dataset/code/model as part of their submissions via structured templates. This includes details about training, license, limitations, etc.
        \item The paper should discuss whether and how consent was obtained from people whose asset is used.
    \end{itemize}

\item {\bf Crowdsourcing and research with human subjects}
    \item[] Question: For crowdsourcing experiments and research with human subjects, does the paper include the full text of instructions given to participants and screenshots, if applicable, as well as details about compensation (if any)?
    \item[] Answer: \answerNA{}
    \item[] Justification: The study involves no crowdsourcing and no human subjects.
    \item[] Guidelines:
    \begin{itemize}
        \item The answer NA means that the paper does not involve crowdsourcing nor research with human subjects.
        \item Including this information in the supplemental material is fine, but if the main contribution of the paper involves human subjects, then as much detail as possible should be included in the main paper.
        \item According to the ICWM Code of Ethics, workers involved in data collection, curation, or other labor should be paid at least the minimum wage in the country of the data collector.
    \end{itemize}

\item {\bf Institutional review board (IRB) approvals or equivalent for research with human subjects}
    \item[] Question: Does the paper describe potential risks incurred by study participants, whether such risks were disclosed to the subjects, and whether Institutional Review Board (IRB) approvals (or an equivalent approval/review based on the requirements of your country or institution) were obtained?
    \item[] Answer: \answerNA{}
    \item[] Justification: The study involves no crowdsourcing and no human subjects.
    \item[] Guidelines:
    \begin{itemize}
        \item The answer NA means that the paper does not involve crowdsourcing nor research with human subjects.
        \item Depending on the country in which research is conducted, IRB approval (or equivalent) may be required for any human subjects research. If you obtained IRB approval, you should clearly state this in the paper.
        \item We recognize that the procedures for this may vary significantly between institutions and locations, and we expect authors to adhere to the ICWM Code of Ethics and the guidelines for their institution.
    \end{itemize}

\end{enumerate}

\end{document}